\ifdefined\pdftexversion\pdfoutput=1\fi
\ifdefined\pdftexversion\pdfminorversion=7\fi
\documentclass[11pt]{article}

\usepackage[preprint]{acl}

\usepackage{times}
\usepackage{latexsym}
\usepackage[T1]{fontenc}
\usepackage[utf8]{inputenc}
\usepackage{microtype}
\usepackage{inconsolata}
\usepackage{graphicx}

\usepackage{amsmath}
\usepackage{amssymb}
\usepackage{amsthm}
\usepackage{bm}

\usepackage{booktabs}
\usepackage{multirow}
\usepackage{tabularx}
\usepackage{makecell}
\usepackage{colortbl}

\definecolor{shBlue}{HTML}{1E3A8A}
\definecolor{shSky}{HTML}{60A5FA}
\definecolor{shOrange}{HTML}{C27D38}
\definecolor{shVerm}{HTML}{B85450}
\definecolor{shGreen}{HTML}{2A8C82}
\definecolor{shPurple}{HTML}{7C5C8C}
\definecolor{shGray}{HTML}{6B7280}
\definecolor{shLight}{HTML}{F2F5F9}
\definecolor{shRow}{HTML}{EDF5FF}

\newlength{\shMainNameW}
\newlength{\shMainNumW}
\newcolumntype{M}{W{c}{\shMainNumW}}

\newlength{\shNameW}
\newlength{\shNumW}
\newlength{\shPoolW}
\newlength{\shWideW}
\newcolumntype{E}{W{c}{\shNumW}}
\newcolumntype{P}{W{c}{\shPoolW}}
\newcolumntype{Y}{>{\centering\arraybackslash}X}
\newcolumntype{R}{>{\raggedleft\arraybackslash}X}
\newcolumntype{L}{>{\raggedright\arraybackslash}X}

\usepackage{algorithm}
\usepackage[noend]{algpseudocode}

\usepackage{xspace}

\newcommand{\method}{\textsc{Shore}\xspace}
\newcommand{\llada}{LLaDA\xspace}
\newcommand{\dream}{Dream\xspace}
\newcommand{\semiar}{Semi-AR\xspace}

\newcommand{\NFE}{\textsc{nfe}\xspace}
\newcommand{\Vstop}{\mathcal{V}_{\mathrm{stop}}}
\newcommand{\Mset}{\mathcal{M}}
\newcommand{\Dpool}{\mathcal{D}}
\newcommand{\Ppool}{\mathcal{P}}
\newcommand{\Cand}{\mathcal{C}}
\newcommand{\Nrem}{N_{\mathrm{rem}}}

\newcommand{\qs}[1]{q_{\mathrm{self},#1}}

\newcommand{\ind}{\mathbf{1}}
\newcommand{\BC}{\mathrm{BC}}
\newcommand{\Htil}{\tilde{H}}

\newcommand{\sci}[2]{\ensuremath{#1{\times}10^{#2}}}

\newtheorem{proposition}{Proposition}
\newtheorem{lemma}{Lemma}

\usepackage[capitalise,noabbrev]{cleveref}
\crefname{algorithm}{Algorithm}{Algorithms}
\crefname{proposition}{Proposition}{Propositions}
\crefname{lemma}{Lemma}{Lemmas}
\crefname{corollary}{Corollary}{Corollaries}

\title{SHORE: Parallel Decoding of Masked Diffusion LLMs \\ under Spatial Uncertainty}

\author{\textbf{Junzhao Huang\textsuperscript{1}}\textsuperscript{\relax}\quad
\textbf{Tai Yu\textsuperscript{2}}\quad
\textbf{Yiming Zhou\textsuperscript{2}}\quad
\textbf{Ziyi Guo\textsuperscript{3}}\quad
\textbf{Zhenhua Xu\textsuperscript{4}}\rule[-7.1pt]{0pt}{0pt}\\
\textbf{Fengqi Yu\textsuperscript{5}}\quad
\textbf{Yunyang Lu\textsuperscript{6}}\quad
\textbf{Ziqian Gao\textsuperscript{7}}\quad
\textbf{Changchun Zhou\textsuperscript{8,$\dagger$}}\quad
\textbf{Liang Xie\textsuperscript{9}}\rule[-11.1pt]{0pt}{0pt}\\
\normalsize\normalfont\textsuperscript{1}Northeastern University\quad
\textsuperscript{2}Xi'an Jiaotong University\quad
\textsuperscript{3}National University of Singapore\rule[-5.0pt]{0pt}{0pt}\\
\normalsize\normalfont\textsuperscript{4}Duke University\quad
\textsuperscript{5}Southeast University\quad
\textsuperscript{6}Columbia University\quad
\textsuperscript{7}Imperial College London\rule[-5.0pt]{0pt}{0pt}\\
\normalsize\normalfont\textsuperscript{8}Peking University\quad
\textsuperscript{9}Guangdong University of Technology\rule[-8.0pt]{0pt}{0pt}\\
\small\normalfont\textsuperscript{\relax}\texttt{huangjunzhao@mails.neu.edu.cn}\qquad
\textsuperscript{$\dagger$}Corresponding author}
\hypersetup{
  pdftitle={SHORE: Parallel Decoding of Masked Diffusion LLMs under Spatial Uncertainty},
  pdfauthor={Junzhao Huang, Tai Yu, Yiming Zhou, Ziyi Guo, Zhenhua Xu, Fengqi Yu, Yunyang Lu, Ziqian Gao, Changchun Zhou, Liang Xie}
}

\begin{document}
\maketitle

\begin{abstract}
Masked diffusion large language models (dLLMs) generate tokens in parallel by iteratively unmasking a response canvas within a fixed forward-pass budget. Abandoning left-to-right order introduces spatial uncertainty over where a response ends and which masked slots can be committed together. Ranking slots independently can cause premature truncation and same-pass repetition, whereas fixed blocks restrict lookahead and static positional schedules remain sensitive to canvas length. We propose \textbf{\method}, a training-free decoder that addresses both global boundary and local positional uncertainty without extra forward passes. Globally, change-point horizon pacing separates active content from tail padding, scales per-pass quotas by entropy, and reopens premature stops within budget. Locally, readout-aligned footprint repulsion spaces out uncertain near-duplicates without delaying confident adjacent tokens. At 64 passes, \method improves mean accuracy over the strongest baseline across four math and code benchmarks by 14.77 percentage points on \llada-8B and 17.54 on \dream-7B. It remains robust across the tested canvas lengths, transfers directly to Chinese math, and adapts to base models through a structural stopping rule. On a matched timing panel, 32-pass \method with horizon-guided dual KV caching achieves lower latency and higher pooled accuracy than 64-pass cached semi-autoregressive decoding. Our code is available at \url{https://github.com/sugarblock233/SHORE}.
\end{abstract}

\section{Introduction}
\label{sec:intro}

\begin{figure*}[t]
\centering
\includegraphics[width=\textwidth]{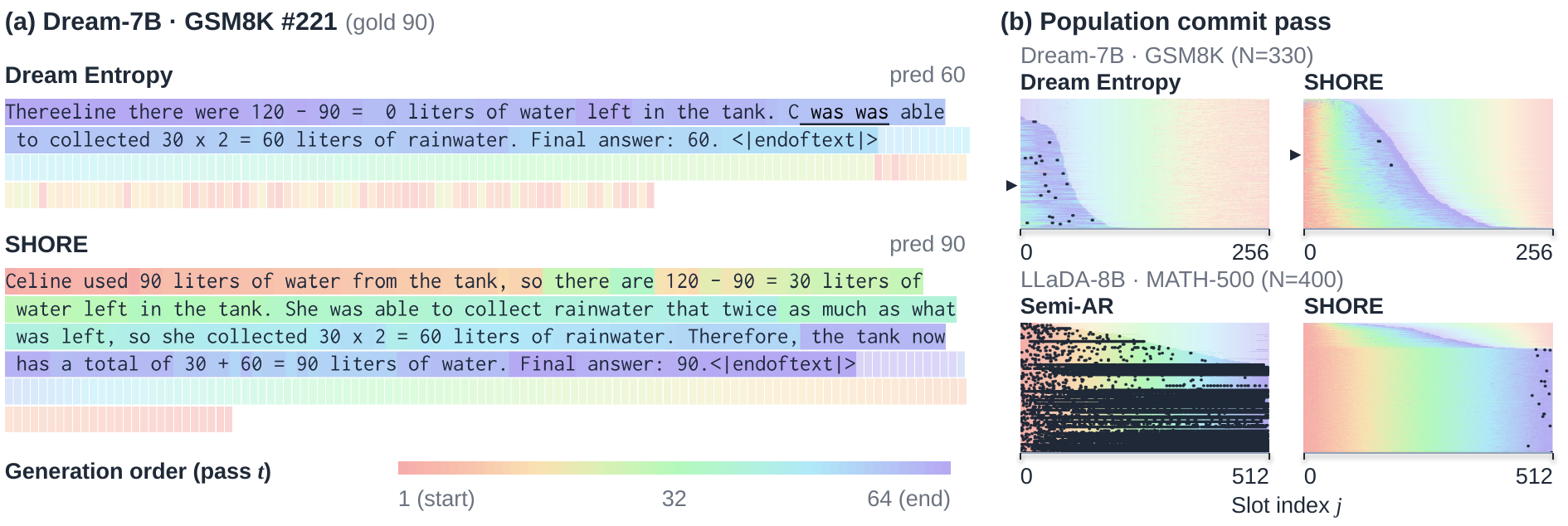}
\caption{\textbf{Trajectory and population rasters (\dream-7B, \llada-8B, $B{=}64$).} \textbf{(a)}~GSM8K \#221 decoding order (underlines: same-pass duplicates and revisions). \textbf{(b)}~Length-sorted rasters across samples (dots: same-pass duplicates; faded: padding; $\blacktriangleright$: \#221; full traces in \cref{app:case_studies}).}
\label{fig:case_study}
\end{figure*}

Unlike autoregressive language models that generate tokens sequentially from left to right, masked diffusion large language models (dLLMs) enable parallel generation \citep{austin2021d3pm,lou2024sedd,sahoo2024mdlm,shi2024md4}. Starting from a pre-allocated masked canvas, dLLMs iteratively reveal tokens under bidirectional context \citep{ye2025beyond,gong2025diffucoder}, scaling to 7--8B open-weight backbones such as \llada \citep{nie2025llada} and \dream \citep{ye2025dream}. Whereas input-adaptive samplers vary pass counts per prompt \citep{wu2025fastdllm,benhamu2025ebsampler,kim2025klass}, fixed-budget decoding caps function evaluations (\NFE) and commits multiple tokens per pass. Departing from sequential order, however, exposes parallel decoding to global uncertainty over where valid content ends and local uncertainty over which masked slots can be committed together.

Existing training-free decoders rank slots by pointwise confidence, margin, or entropy \citep{ghazvininejad2019maskpredict,chang2022maskgit,kim2025train,ye2025dream} or decode fixed left-to-right blocks \citep{nie2025llada}, leaving spatial uncertainty largely unmodeled (\cref{fig:case_study}). Globally, open-canvas ranking can commit high-confidence end-of-sequence (EOS) predictions at unused tail positions, causing premature truncation (\cref{fig:case_study}a,b). Fixed blocks restrict cross-block lookahead (\cref{fig:method_grounding}a,b), whereas positional priors in UNCODE \citep{huang2026uncode} and dilated schedules in DUS \citep{luxembourg2026dus} remain sensitive to pre-allocated canvas length (\cref{fig:scaling_invariance}). Locally, before a token settles into an exact slot, its probability mass spreads across adjacent masks and triggers same-pass duplicates (\cref{fig:case_study}a,b and \cref{fig:app_trace_pathologies}). Among local remedies, remasking \citep{peng2025p2,wang2025remdm} spends passes repairing collisions, whereas static dilations delay confident adjacent tokens. Attention-discounted scoring \citep{sahin2026adas} likewise leaks past EOS, mismatches shifted readouts in \dream, and overlooks overlapping slot distributions.

\begin{figure*}[t]
\centering
\includegraphics[width=\textwidth]{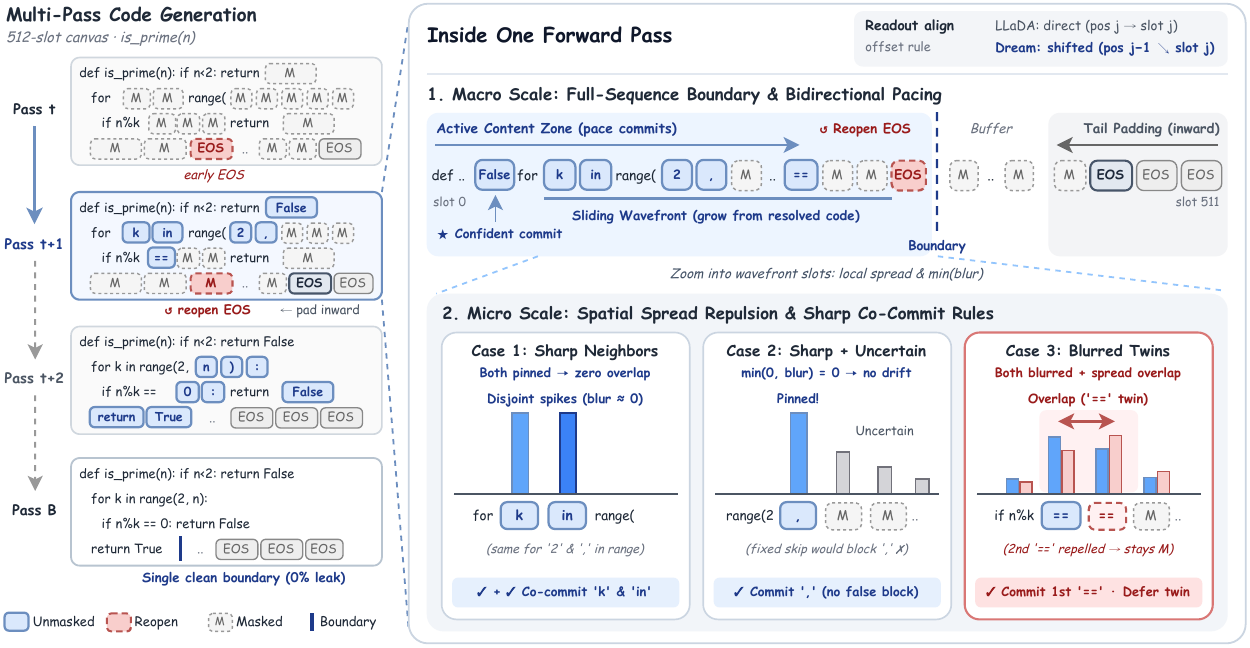}
\caption{\textbf{Two-scale \method decoding.} \textbf{Left:} Multi-pass evolution of active content, tail padding, and stop reopening. \textbf{Right:} Readout-aligned ($j{-}\delta$) macro horizon ($H$), wavefront ordering ($O$), and micro repulsion ($R$).}
\label{fig:overview}
\end{figure*}

We introduce \method (\textbf{S}patial \textbf{H}orizon, \textbf{O}rdering, and \textbf{RE}pulsion), a training-free decoder that resolves global boundary and local positional uncertainty without extra forward passes (\cref{fig:overview}). At the sequence level, \method infers an online change-point horizon from slot-wise stop probabilities to separate active content from tail padding, pace per-pass quotas by active entropy, and reopen premature stops within budget. Within this active horizon, \method advances a sliding wavefront, aligns windowed probability footprints to each backbone's readout coordinate, and combines distance, duplicate-token penalties, and optional attention guards to separate blurred near-duplicates without delaying confident adjacent tokens.

At 64 passes on \llada-8B and \dream-7B, \method averages 47.84\% and 51.26\% accuracy, outperforming the strongest baseline by 14.77 and 17.54 points. Our main contributions are threefold.
\begin{itemize}
    \item We formulate parallel dLLM decoding under spatial uncertainty and propose \method, a training-free decoder unifying online horizon pacing, wavefront ordering, and readout-aligned repulsion.
    \item Under one frozen hyperparameter setup across \llada-8B and \dream-7B, \method outperforms prior training-free decoders across math and code benchmarks, remains robust across the tested canvas lengths, and generalizes without retuning to Chinese math and base models.
    \item We verify \method's mechanisms via ablations and spatial interventions, and pair its horizon with dual KV caching so half-budget \method surpasses full-budget cached semi-autoregressive decoding in both speed and overall accuracy.
\end{itemize}

\section{Related Work}
\label{sec:related}

\paragraph{Masked dLLMs and parallel selection.}
Masked diffusion models iteratively unmask tokens \citep{austin2021d3pm,lou2024sedd,sahoo2024mdlm,shi2024md4}, using direct slot readouts in \llada and shifted readouts in \dream \citep{nie2025llada,ye2025dream}. Parallel samplers rank slots by confidence \citep{ghazvininejad2019maskpredict,chang2022maskgit}, margin \citep{kim2025train}, or entropy \citep{ye2025dream}, while extensions add positional priors, dilation, information gain, or attention discounts \citep{huang2026uncode,luxembourg2026dus,yang2026infogain,sahin2026adas}, or gate stable predictions by upstream entropy in RPD \citep{he2026rpd}. Unlike static schedules or readout-agnostic scores, \method aligns local probability footprints to each readout and penalizes within-pass overlap (\cref{tab:prior_comparison}).

\paragraph{Length control and termination.}
Prior length-control methods crop the canvas before generation \citep{rossi2026length}, predict length from EOS survival probabilities \citep{kobyzev2026survival}, or resize the canvas as EOS density evolves \citep{yang2026rhoeos}, whereas Suppress-Release Decoding downweights distant positions early and releases them later \citep{fan2026canvas}. Instead, \method infers an online change-point posterior on a fixed canvas each pass to pace quotas and reopen premature stops.

\paragraph{Revision and caching.}
ReMDM, P2, WINO, and ASRD revisit earlier commitments \citep{wang2025remdm,peng2025p2,hong2026wino,yao2026asrd}, whereas Fast-dLLM, EB-Sampler, and KLASS adapt pass counts per prompt \citep{wu2025fastdllm,benhamu2025ebsampler,kim2025klass}, with Fast-dLLM also caching fixed blocks. Under a fixed budget, \method confines revision to in-budget boundary updates and uses its horizon to guide dual KV cache refreshes (\cref{sec:kvcache}).

\section{Method: \texorpdfstring{\method}{SHORE}}
\label{sec:method}

Given a prompt and an $L$-slot masked canvas $j\in\{0,\dots,L{-}1\}$, \method decodes a response over $B$ passes (\cref{fig:overview,alg:shore}). On pass $t\in\{1,\dots,B\}$ ($r=B-t+1$ passes remaining) with masked slot set $\Mset$, one frozen forward pass yields non-mask token distributions $p_j$ across canvas slots from readout position $j-\delta$ ($\delta=0$ for direct prediction in \llada and $\delta=1$ for shifted prediction in \dream). When optional attention repulsion is active ($\gamma>0$), it also reads head-averaged last-layer attention weights $A_{ji}$ from readout position $j-\delta$ to slot $i$. From $p_j$, slot $j$ defines top token $v_j=\arg\max_v p_j(v)$, confidence $p_{1,j}=p_j(v_j)$, entropy $H_j$ (nats), and stop probability $z_j=\sum_{v\in\Vstop}p_j(v)$ over stop set $\Vstop$, driving macro horizon control (\cref{sec:boundary}) and micro selection (\cref{sec:geometry}).

\subsection{Macro: Change Point Horizon}
\label{sec:boundary}

\begin{figure}[t]
\centering
\includegraphics[width=\columnwidth]{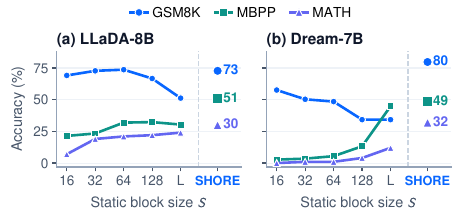}
\caption{\textbf{Block-size sweep ($B{=}64$).} Chunks $S\in\{16,32,64,128,L\}$ vs.\ \method (math pilot, MBPP; \cref{app:sweeps}) on \textbf{(a)}~\llada (confidence) and \textbf{(b)}~\dream (entropy).}
\label{fig:method_grounding}
\end{figure}

Estimating an online generation horizon separates active content from tail padding while preserving full-canvas lookahead (\cref{fig:method_grounding}).

\paragraph{Change-point horizon posterior.}
Completed responses occupy a contiguous content prefix followed by inactive padding, which we model via an unknown termination change point $h\in\{\ell_c{+}1,\dots,L\}$ splitting $[0,h)$ from $[h,L)$ past the rightmost committed content $\ell_c$ ($\ell_c=-1$ if none). To keep early stops revisable, \method scores cuts over $\mathcal{O}=\Mset\cup\{j : x_j\in\Vstop\}$. Splitting $\mathcal{O}$ into $\mathcal{O}_{<h}$ and $\mathcal{O}_{\ge h}$ with $z_j$ clipped away from $\{0,1\}$, each cut $h>\ell_c$ combines non-stop log-evidence ahead of $h$ with stop log-evidence at or past $h$ via
\begin{equation}
\log\tilde\pi(h) = \tau\Big(\sum_{j\in\mathcal{O}_{<h}}\log(1{-}z_j) + \sum_{j\in\mathcal{O}_{\ge h}}\log z_j\Big).
\label{eq:open}
\end{equation}
Because shared bidirectional context correlates nearby $z_j$, tempering by $\tau=1/W$ over local correlation width $W$ reduces the weight of redundant neighborhood evidence. Two prefix sums evaluate all cuts in $O(L)$ time, and normalizing $\pi(h)\propto\tilde\pi(h)$ over $h>\ell_c$ yields the stop CDF $F_j=\Pr(h\le j)$, slot survival $1-F_j=\Pr(h>j)$, and expected remaining content $\Nrem=\sum_{j\in\Mset}(1-F_j)$.

\paragraph{Active pools and single-cut invariant.}
On intermediate passes ($r>1$), let $s$ be the leftmost committed stop ($s=L$ if none) and $h^{\mathrm{hi}}=\max(\ell_c+1,s)$. Masked slots ahead of $h^{\mathrm{hi}}$ with non-stop top predictions and survival $1-F_j>\theta_{\mathrm{act}}$ form the active content pool $\Dpool=\{j\in\Mset : v_j\notin\Vstop,\, 1-F_j>\theta_{\mathrm{act}},\, j<h^{\mathrm{hi}}\}$, while right-tail stop-top-1 slots passing high-posterior gates on $F_j$ and $z_j$ beyond a safety offset (\cref{tab:hparams,app:rules}) enter the inward padding pool $\Ppool$. On the final pass ($r=1$), the MAP cut $\hat h=\arg\max_{\ell_c<h\le h^{\mathrm{hi}}}\log\pi(h)$ commits each remaining mask's best non-stop token on $j<\hat h$ and a stop token on $j\ge\hat h$. Together with restricting intermediate content picks to $j<s$, this split guarantees the \emph{single-cut invariant}, clearing all masks in $B$ passes with zero content tokens past the first stop (\cref{prop:singlecut,fig:app_trace_pathologies}).

\begin{figure*}[t]
\centering
\includegraphics[width=\textwidth]{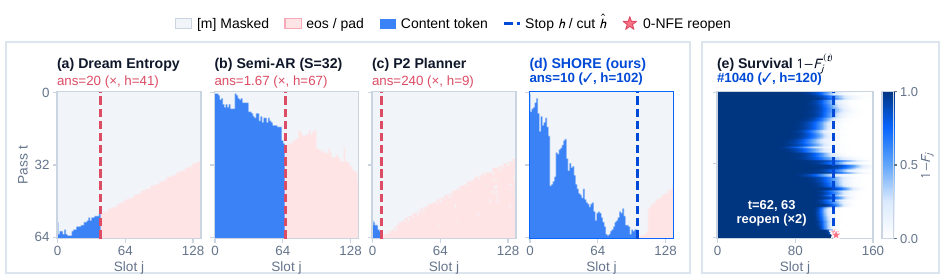}
\caption{\textbf{Pass-by-slot states (\dream-7B, $B{=}64$, $L{=}256$).} \textbf{(a--d)}~GSM8K \#607 states with observed stops $h$ (a--c) and cut $\hat h$ (d). \textbf{(e)}~Survival $1{-}F_j^{(t)}$ on \#1040; stars mark stop releases at slots $121,122$ right of $\hat h{=}120$.}
\label{fig:trajectory_2d}
\end{figure*}

\paragraph{Quotas, backfill, and in-budget revision.}
When active content remains ($\Nrem>\theta_{\mathrm{act}}$ and $|\Dpool|>0$, with $\bar k_c=k_c=0$ otherwise), a uniform schedule over $r$ remaining passes commits $\bar k_c=\lceil\Nrem/r\rceil$ content tokens. To take larger steps on confident stretches while slowing at multi-way branches, \method scales $\bar k_c$ by $g(\bar H)=\mathrm{clip}(g_{\max}-\kappa_H\bar H,\,g_{\min},g_{\max})$ using mean entropy $\bar H$ over the leading wavefront of $\Dpool$ ($g_{\min}<1<g_{\max}$, $\kappa_H>0$). The nominal step $\bar k=\lceil|\Mset|/r\rceil\ind[|\Mset|\ge r]$ can exceed $\bar k_c$. When it does, \method allocates the gap to inward padding up to the available pool size $|\Ppool|$ (\cref{app:rules}). The resulting quotas are
\begin{equation}
\begin{aligned}
k_c &= \min\!\big(|\Dpool|,\; \max\{\mathrm{round}(g(\bar H)\bar k_c),\; k_{\mathrm{dl}}\}\big),\\
k &= \min\!\big(|\Mset|,\; \max\{k_{\min},\; k_c + k_{\mathrm{pad}}\}\big),
\end{aligned}
\label{eq:quota}
\end{equation}
where budget-completion floors $k_{\mathrm{dl}},k_{\min}$ ensure all $L$ masks clear in $B$ passes (\cref{app:rules}), giving content quota $k_s=\min(k_c,k)$. After selecting $\mathcal{S}\subseteq\Dpool$ ($|\mathcal{S}|\le k_s$) and writing up to $k-|\mathcal{S}|$ stops from the right edge inward on $\Ppool$ past $\mathcal{S}$, \emph{quota backfill} closes any shortfall to $k$ by maximizing \cref{eq:open} to fill left masks with best non-stop tokens and right masks with inward stops. Finally, on pass $t<B$, \method reuses current predictions for zero-extra-pass boundary revision (\cref{fig:trajectory_2d}), first releasing overtaken or low-$F_j$ stops and otherwise re-masking up to two high-entropy seam tokens when budget permits (\cref{app:rules}).

\subsection{Micro: Aligned Footprint Repulsion}
\label{sec:geometry}

\paragraph{Sliding wavefront and front attraction.}
To commit $k_s$ content tokens when $|\Dpool|>k_s$ without scattered distant errors, \method forms a candidate set $\Cand$ pairing the leftmost wavefront of $\Dpool$ with high-certainty escape slots elsewhere in $\Dpool$ ($\Cand=\Dpool$ if $|\Dpool|\le k_s$). Anchoring commits to resolved context while letting confident escape slots bypass frontier ambiguity yields base priority
\begin{equation}
u_j = (1 - \omega)\,\mathrm{rk}(p_{1,j}) + \omega\,\mathrm{rk}(-H_j) + \alpha\, b_j,
\label{eq:base}
\end{equation}
with midrank $\mathrm{rk}(\cdot)\in[0,1]$ over $\Cand$ (lowest-index ties), mix $\omega=1-1/k_s$, and front weight $\alpha$. Here $b_j=\max_{f\in\mathcal{F}} a_f\exp(-d_\delta(j,f)/\ell)$ scores proximity to active fronts $f\in\mathcal{F}$ (the unit-weight prompt boundary and confidence-weighted commits $a_f$) at scale $\ell=W$ under readout-averaged distance $d_\delta(j,f)=\tfrac12(|j-f|+|j-\delta-f|)$.

\paragraph{Core spatial repulsion and optional attention.}
Pointwise entropy captures within-slot uncertainty, yet misses spatial blur when adjacent masks contend to emit the same word. Candidate $j$ measures local spread via a normalized width-$W$ ($W=2w{+}1$) window footprint
\begin{equation}
q_j(u) \propto p_u(v_j)\,\ind\big[|u - j| \le w,\; u \in \Mset\big],
\label{eq:footprint}
\end{equation}
where sharp tokens concentrate at $j$ ($\qs{j}=q_j(j)\approx 1$) while spatially blurred tokens leak mass onto neighbors. Because backbones like \dream predict slot $u$ from state $u-\delta$, \method aligns footprints to readout coordinates via
\begin{equation}
\phi_j(u) = \tfrac12\big[q_j(u) + q_j(u + \delta)\big],
\label{eq:phi}
\end{equation}
scoring overlap on $u\in\{-\delta,\dots,L{-}1\}$ via the Bhattacharyya coefficient $\BC(\phi_i,\phi_j)=\sum_u\sqrt{\phi_i(u)\phi_j(u)}$.
\begin{proposition}
\label{prop:dpi}
For any integer $\delta\ge0$ and zero-extended footprints $q_i,q_j$, $\BC(\phi_i,\phi_j)\ge\BC(q_i,q_j)$, with equality when $\delta=0$.
\end{proposition}
\noindent Since $\phi=Kq$ applies a column-stochastic kernel $K$, the data-processing inequality ensures alignment never underestimates overlap (\cref{app:proofs}).

To separate mutually blurred twins while letting sharp adjacent words commit together, \method combines clipped entropy $\Htil_j$ and off-slot spread $1-\qs{j}$ into dual-axis uncertainty
\begin{equation}
\rho_j = \max\big(\Htil_j,\; 1 - \qs{j}\big), \quad \Htil_j = \min(H_j, 1).
\label{eq:rho}
\end{equation}
When $1<k_s<|\Cand|$, picking slot $i$ penalizes every remaining candidate $j\in\Cand$ by
\begin{equation}
\psi_{ij} = \underbrace{\beta\min(\rho_i,\rho_j)\,\Omega_{ij}}_{\text{core spatial}} + \underbrace{\gamma\,\Htil_j(1 - p_{1,i})\,\tilde A_{ji}}_{\text{optional attention}}.
\label{eq:pen}
\end{equation}
This separates local selection into a logit-only core and an optional attention enhancement.
(1)~\emph{Core repulsion} (\textsc{Shore-Fast}, $\gamma=0$) operates purely on logits without attention extraction, weighting $\Omega_{ij}=\max\{\kappa_\delta(|i-j|),\,\BC(\phi_i,\phi_j)\}$ (distance decay $\kappa_\delta$ at rate $\eta$) by $\min(\rho_i,\rho_j)$ to repel uncertain neighbors while sparing sharp ones, alongside a two-slot lexical stutter guard that skips non-whitespace, non-bracket duplicates unless all are blocked.
(2)~\emph{Optional attention} (Full \method, $\gamma>0$) adds $\tilde A_{ji}=\min(1,\lambda\bar A_{ji})$ from symmetric readout-aligned attention $\bar A=\tfrac12(A+A^\top)$, extending ADAS \citep{sahin2026adas} when last-layer attention is exposed. Core repulsion suffices for \method's gains (\cref{sec:ablation}), and both modes share scale $W=2w{+}1$ ($\ell=W$, $\tau=1/W$, \cref{alg:shore,app:hparams,app:rules}).

\begin{algorithm}[t]
\caption{\textbf{\method decoding over budget $B$}}
\label{alg:shore}
\footnotesize
\begin{algorithmic}[1]
\Require Prompt, $L$, $B$, $\delta$, $\gamma\ge 0$ ($\gamma{=}0$: \textsc{Shore-Fast})
\For{$t=1,\dots,B$} \Comment{$r \gets B - t + 1$ passes left}
  \State Run frozen pass for $p_j$ (and $A_{ji}$ if $\gamma>0$)
  \State Compute $F_j$ and $\Nrem$ over $\mathcal{O}$ via \cref{eq:open}
  \If{$r = 1$}
    \State Commit MAP cut $\hat h\in(\ell_c,h^{\mathrm{hi}}]$ (\cref{eq:open}); \textbf{break}
  \EndIf
  \State Form $\Dpool,\Ppool$ and quotas $k_c,k$ (\cref{eq:quota}); set $k_s\gets\min(k_c,k)$ and $\mathcal{S}\gets\emptyset$
  \If{$k_s > 0$}
    \State Build $\Cand\subseteq\Dpool$, scores $u_j$ (\cref{eq:base}); $\Psi_j\gets 0$
    \For{$m = 1,\dots,k_s$}
      \State $i\gets\arg\max_{j\in\Cand\setminus\mathcal{S}}(u_j-\Psi_j)$ (stutter guard)
      \State $\mathcal{S}\gets\mathcal{S}\cup\{i\}$; if $1{<}k_s{<}|\Cand|$, $\Psi_j\gets\Psi_j+\psi_{ij}$
    \EndFor
  \EndIf
  \State Commit $v_j$ on $\mathcal{S}$, write $\le k{-}|\mathcal{S}|$ stops inward on $\Ppool$, and backfill any shortfall to $k$
  \State Release overtaken/low-$F_j$ stops; else re-mask $\le 2$ seams
\EndFor
\end{algorithmic}
\end{algorithm}

\section{Experiments}
\label{sec:experiments}

\subsection{Experimental Setup}
\label{sec:setup}

\noindent\textbf{Models and benchmarks.}
We evaluate frozen \llada-8B-Instruct and \dream-v0-Instruct-7B with greedy BF16 decoding. Our primary comparison uses 64 passes without caching on GSM8K \citep{cobbe2021gsm8k}, MATH-500 \citep{hendrycks2021math,lightman2024verify}, sanitized MBPP \citep{austin2021mbpp}, and HumanEval \citep{chen2021codex}. We rescore the same programs with the extended tests in EvalPlus \citep{liu2023evalplus}. We separately study KV caching, zero-tuning transfer to MGSM-zh \citep{shi2023language} and CMATH \citep{wei2023cmath}, and transfer to base checkpoints (\cref{sec:kvcache}).

\noindent\textbf{Baselines and protocol.}
We compare against full-canvas scoring (Confidence on \llada and Entropy on \dream, \citealp{ye2025dream}), 32-slot \semiar \citep{nie2025llada}, UNCODE \citep{huang2026uncode}, P2 \citep{peng2025p2}, ReMDM \citep{wang2025remdm}, DUS \citep{luxembourg2026dus}, ADAS \citep{sahin2026adas}, and EOS-guarded controls (\cref{app:eval,app:ablation_detail}). All runs execute exact fixed-pass loops on one RTX A5000 GPU and score code in a unified isolated sandbox (\cref{app:evalplus}), with \method using one frozen pilot-selected configuration ($W{=}9$) across all tasks and backbones (\cref{app:hparams,tab:compl_evalplus}). Paired tests use 10,000-draw bootstrap intervals and Holm-adjusted exact McNemar tests \citep{mcnemar1947} (\cref{tab:main_ci,app:eval}).

\begin{table*}[t]
\centering
\small
\setlength{\tabcolsep}{3.2pt}
\begin{tabularx}{\textwidth}{@{}X ccccc ccccc@{}}
\toprule
& \multicolumn{5}{c}{\llada-8B-Instruct} & \multicolumn{5}{c}{\dream-v0-Instruct-7B} \\
\cmidrule(lr){2-6}\cmidrule(lr){7-11}
Decoder & GSM8K & MATH-500 & MBPP & HumanEval & \textbf{Avg.} & GSM8K & MATH-500 & MBPP & HumanEval & \textbf{Avg.} \\
\midrule
Full-Canvas$^\dagger$ & 48.75 & 19.20 & 30.35 & 18.90 & 29.30 & 34.12 & 12.60 & \underline{44.75} & 20.12 & 27.90 \\
\semiar (32-slot) & 69.98 & 16.40 & 23.35 & 10.37 & 30.02 & 60.35 & 2.20 & 7.78 & 9.76 & 20.02 \\
\midrule
UNCODE & 64.59 & 9.40 & 20.62 & 7.32 & 25.48 & 57.70 & 1.80 & 3.11 & 6.71 & 17.33 \\
P2 (Self-Planning) & 56.71 & 19.60 & 32.30 & 19.51 & 32.03 & 43.59 & 12.40 & 41.63 & \underline{27.44} & 31.27 \\
ReMDM$^\S$ & 70.13 & 15.80 & 23.35 & 9.76 & 29.76 & 43.52 & 10.80 & 22.18 & 18.29 & 23.70 \\
DUS & \textbf{75.97} & 23.20 & 15.56 & 10.98 & 31.43 & \underline{62.55} & 14.20 & 11.28 & 9.15 & 24.29 \\
ADAS & 54.06 & \underline{23.80} & \underline{33.07} & \underline{21.34} & \underline{33.07} & 53.22 & \underline{23.00} & 38.52 & 20.12 & \underline{33.72} \\
\rowcolor{shRow}
\method (ours) & \underline{73.77} & \textbf{28.80} & \textbf{50.97} & \textbf{37.80} & \textbf{47.84} & \textbf{78.17} & \textbf{27.00} & \textbf{48.64} & \textbf{51.22} & \textbf{51.26} \\
\bottomrule
\end{tabularx}
\caption{\textbf{Primary math and code accuracy (\%) at $B{=}64$.} GSM8K ($1{,}319$ items, $L{=}256$), MATH-500 ($500$, $L{=}512$), MBPP-sanitized ($257$, $L{=}512$), and HumanEval ($164$, $L{=}512$). $^\dagger$Confidence (\llada) / Entropy (\dream); $^\S$32-slot (\llada) / full-canvas (\dream). \textbf{Bold}/\underline{underline}: best/second.}
\label{tab:main}
\end{table*}

\begin{figure*}[t]
\centering
\includegraphics[width=\textwidth]{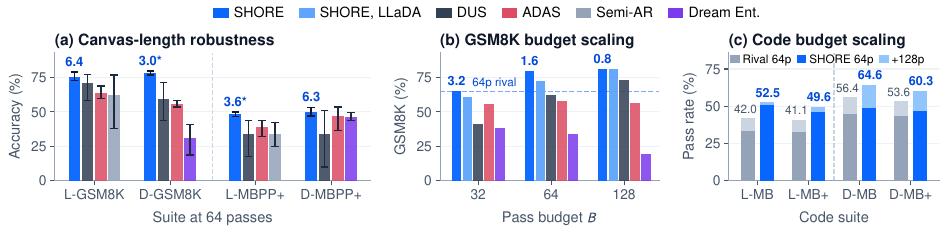}
\caption{\textbf{Canvas-length robustness and budget scaling (\cref{app:sweeps}).} \textbf{(a)}~Mean/min--max accuracy over $L\in\{128,256,512\}$ at $B{=}64$ (GSM8K pilot, MBPP+; labels: \method span; $^{\ast}p{<}0.05$ vs.\ rival best $L$). \textbf{(b)}~GSM8K pilot at $B\in\{32,64,128\}$ (labels: \dream tokens/pass). \textbf{(c)}~MBPP/MBPP+ at $B\in\{64,128\}$ vs.\ top rival.}
\label{fig:scaling_invariance}
\end{figure*}

\subsection{Main Math and Code Results}
\label{sec:main}

Under the 64-pass budget, \method ranks first in seven of eight task--backbone evaluations (\cref{tab:main}), lifting the equal-weight four-task average over the strongest baseline (ADAS) by $14.77$ percentage points on \llada (paired bootstrap 95\% CI $[12.25,17.35]$) and $17.54$ points on \dream ($[14.70,20.35]$) while winning $48$ of $56$ primary paired comparisons at Holm-adjusted $p<0.05$ (\cref{tab:main_ci}). The sole exception is \llada GSM8K, where DUS holds a small, non-significant edge ($75.97\%$ vs.\ $73.77\%$). The same seven wins hold on the disjoint math complement and extended EvalPlus suites (\cref{tab:compl_evalplus}).

\Cref{tab:main} exposes a structural split across prior schedules. Block and dilated decoders (\semiar, block ReMDM, UNCODE, and DUS) handle short left-to-right GSM8K chains yet trail \method by over $25$ points on code and drop on long MATH-500 derivations, as fixed boundaries restrict lookahead and static dilation delays confident adjacent tokens (\cref{fig:method_grounding,app:sweeps}). Conversely, open-canvas decoders (Full-Canvas, P2, and ADAS) preserve global program lookahead, yet truncate early or commit content past the first stop on open-ended math (\cref{fig:app_trace_pathologies}). Estimating an online horizon on an open canvas retains global lookahead while enforcing a single boundary between active content and padding.
\subsection{Length Sensitivity and Budget Scaling}
\label{sec:invariance}

At 64 passes, we vary $L$ over $\{128,256,512\}$ on the GSM8K pilot and MBPP+ (\cref{fig:scaling_invariance}a). Across the four task--backbone pairs, \method accuracy varies by 3.0--6.4 percentage points, compared with up to 41 points for fixed-block and dilated schedules. This robustness is consistent with pacing content commits by expected remaining content (\cref{prop:length_invariance}). Accuracy rises with the pass budget on the GSM8K pilot (32, 64, 128 passes) and MBPP/MBPP+ (64, 128 passes). On the \dream GSM8K pilot, \method at 32 passes already exceeds every baseline tested at 64 passes, while open-canvas entropy drops at 128 passes (\cref{fig:scaling_invariance}b,c).

At $L{=}1{,}024$ on HumanEval+ and longest-solution MATH-500 (\cref{tab:l1024_stress}), ADAS suffers up to $62.0\%$ post-stop leakage and \semiar reaches $89.0\%$ adjacent repetition, whereas \method maintains $0.0\%$ leaks and wide HumanEval+ leads on \llada and \dream ($34.1\%$ and $48.8\%$ vs.\ $15.9\%$ and $12.2\%$ for ADAS, rising to $39.0\%$ and $54.9\%$ at 128 passes). Of the 376 failures at 64 passes, 41 recover at 128 passes, 19 meet our saturation criterion, 12 fail only the extended tests, and 31 exhibit syntax errors or duplication. The remaining 273 ($72.6\%$) are unclassified, including 94 that also fail a clean-output check (\cref{app:sweeps}).

\subsection{Ablations and Calibration}
\label{sec:ablation}

\begin{table}[!t]
\centering
\small
\setlength{\tabcolsep}{1.7pt}
\begin{tabularx}{\columnwidth}{@{}>{\raggedright\arraybackslash}X rrrr rr@{}}
\toprule
& \multicolumn{4}{c}{Accuracy (\%)} & \multicolumn{2}{c}{Dups} \\
\cmidrule(lr){2-5}\cmidrule(lr){6-7}
Variant (64p) & L-M & D-M & M-Pool & C-Pool & Math & Code \\
\midrule
Linear base & 28.0 & 28.9 & 28.4 & 10.8 & 262.6 & 316.6 \\
+ Ordering & 32.7 & 23.8 & 28.3 & 10.8 & 588.5 & 347.4 \\
+ Horizon & 34.0 & 42.7 & 38.4 & \textbf{49.2} & 117.4 & 9.4 \\
+ Repulsion & 30.5 & 40.4 & 35.5 & 15.2 & 22.1 & 23.8 \\
Horizon + Order. & 40.1 & 41.6 & 40.9 & 47.9 & 320.7 & 12.1 \\
Horizon + Repul. & 33.2 & \textbf{50.5} & 41.8 & 46.9 & \textbf{13.3} & \textbf{2.1} \\
Order.\ + Repul. & 48.1 & 33.6 & 40.8 & 10.1 & 43.3 & 29.5 \\
\rowcolor{shRow}
Full \method & \textbf{49.6} & 50.4 & \textbf{50.0} & 47.7 & 17.8 & \textbf{2.1} \\
\bottomrule
\end{tabularx}
\caption{\textbf{Module factorial ablations ($B{=}64$).} $\{H,O,R\}$ accuracy (\%) on math (1,460 pairs; \emph{L-M}/\emph{D-M}: \llada/\dream) and code (842), with bracket-exempt \emph{Dups} (MATH-400, code; \cref{app:ablation_detail}).}
\label{tab:ablation_main}
\end{table}

\begin{table}[!t]
\centering
\small
\setlength{\tabcolsep}{3.4pt}
\begin{tabularx}{\columnwidth}{@{}>{\raggedright\arraybackslash}X rrr r@{}}
\toprule
& \multicolumn{3}{c}{MATH-400 (\%)} & \\
\cmidrule(lr){2-4}
Repulsion variant (64p) & \llada & \dream & Pool & Dups$^\ast$ \\
\midrule
No repulsion ($H{+}O$) & 18.5 & 13.3 & 15.9 & 327.0 \\
+ Stutter filter & 23.8 & 18.3 & 21.0 & 57.3 \\
+ Attention & 25.0 & 21.0 & 23.0 & 67.4 \\
+ Local kernel & 26.0 & 21.5 & 23.8 & 31.5 \\
+ Aligned footprint & 26.3 & 26.3 & 26.3 & 27.0 \\
\textsc{Shore-Fast} ($\gamma{=}0$) & 28.3 & 27.5 & 27.9 & \textbf{15.0} \\
\rowcolor{shRow}
Full \method & \textbf{28.5} & 25.8 & 27.1 & 17.8 \\
\bottomrule
\end{tabularx}
\caption{\textbf{Repulsion sub-terms on MATH-400 ($B{=}64$).} Single-term additions onto $H{+}O$ (800 pairs) and all-token duplicates/item (\emph{Dups$^\ast$}; \cref{app:subterm_dissection}).}
\label{tab:subterm_main}
\end{table}

Dropping any module from Full \method lowers pooled math accuracy from $50.0\%$ to $40.8$--$41.8\%$, while adding repulsion to horizon pacing and ordering cuts mean pre-stop duplicates from $320.7$ to $17.8$ on MATH-400 and from $12.1$ to $2.1$ on code (\cref{tab:ablation_main}). Shapley attribution (\cref{tab:ablation,tab:code_ablation}) reflects task structure and pretraining priors. On 512-slot code canvases, horizon pacing drives nearly all accuracy gain ($10.8\%$ to $49.2\%$ alone) and removes ordering--repulsion interference by preventing early truncation. On math, ordering leads Shapley gains on bidirectionally pretrained \llada whereas horizon pacing leads on autoregressively initialized \dream, matching \dream's over twofold higher native commit-position correlation without ordering on MATH-400 ($0.496$ vs.\ $0.216$, \cref{app:subterm_dissection}). Grafting \method's horizon onto ADAS mirrors this split (\cref{fig:app_counterfactual_base}a), lifting \dream math from $36.4\%$ to $51.1\%$ and MBPP+ from $34.4\%$ to $45.8\%$ while leaving \llada math flat ($37.4\%$ vs.\ $36.2\%$) without wavefront clamping and footprint guards.

On MATH-400, readout-aligned footprint overlap yields the largest single-term repulsion gain ahead of the distance kernel, attention penalty, and stutter guard (\cref{tab:subterm_main}). While Full \method keeps pilot-frozen $\gamma{>}0$ to subsume attention discounting, logit-only \textsc{Shore-Fast} ($\gamma{=}0$) matches it across the $2{\times}3$ grid ($50.7\%$ vs.\ $50.0\%$ pooled; $50.3\%$ vs.\ $50.0\%$ math) and lifts MBPP+ ($48.7\%$ vs.\ $46.7\%$) without attention reads, sufficing for cached deployment. Minimal \textsc{Shore-Core} (online $F_j$, wavefront, aligned $\BC$ only) still retains $49.0\%$ vs.\ $50.0\%$ pooled math accuracy (\cref{fig:app_counterfactual_base}a), with reopening and auxiliary guards adding further GSM8K and MBPP gains.

\begin{figure}[!t]
\centering
\includegraphics[width=\columnwidth]{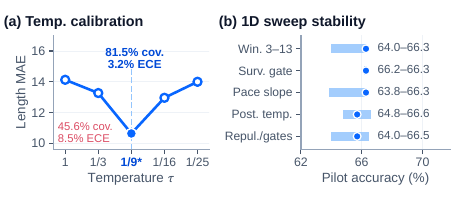}
\caption{\textbf{Horizon calibration and sensitivity ($B{=}64$).} \textbf{(a)}~Length MAE, cut coverage, and ECE on the solved-cut proxy across temperatures $\tau$ ($W{=}9$). \textbf{(b)}~Pilot accuracy across 1D hyperparameter sweeps.}
\label{fig:horizon_calibration}
\end{figure}

Finally, posterior tempering at $\tau=1/9$ ($W{=}9$) yields the lowest remaining-length MAE and Brier score on the default solved-cut proxy (\cref{fig:horizon_calibration}a, \cref{tab:tau_calibration}), while pilot accuracy remains within a 2.5-point band across all 1D hyperparameter sweeps (\cref{fig:horizon_calibration}b, \cref{app:hparams}).

\section{Mechanism and Systems}
\label{sec:analysis}

\subsection{Boundary Triggers and Interventions}
\label{sec:causal}

\paragraph{Task-adaptive reopening and active selection.}
In-budget revision adapts to task structure (\cref{tab:mechanism}). Stop release fires mainly on open-ended math (up to $42.0\%$) as derivations expand past tentative cuts, whereas surplus revision concentrates on code (up to $87.2\%$) to refine high-entropy syntax seams after masks clear. On filled-canvas pairs where neither decoder truncates early, \method still leads by up to $+26.4$ points on GSM8K and $+13.0$ on MATH-500 (\cref{tab:mechanism}), suggesting that stop placement alone does not explain the gains.

\begin{table}[!t]
\centering
\small
\setlength{\tabcolsep}{1.9pt}
\begin{tabularx}{\columnwidth}{@{}>{\raggedright\arraybackslash}X rrr@{}}
\toprule
Intervention contrast & $\Delta$Acc. & 95\% CI & $\Delta$Adj.\ dup \\
\midrule
Core: True vs.\ Permute & \textbf{+2.73} & [+0.5, +4.9] & $-$9.4 \\
Core: True vs.\ No FP & \textbf{+5.40} & [+3.2, +7.6] & $-$67.4 \\
Full: True vs.\ Permute & +0.13 & [$-$1.8, +2.1] & $-$0.04 \\
Full: True vs.\ No repul. & \textbf{+2.86} & [+0.8, +5.0] & $-$49.0 \\
\midrule
Guard \& alignment & Acc. & Adj.\ dup & Fin.\ dup \\
\midrule
Full (intact, 914 pairs) & \textbf{42.1} & \textbf{0.38} & \textbf{6.5} \\
Full (shuf.\ footprint) & 41.7 & 0.44 & 9.0 \\
Full (shuf.\ geometry) & 40.3 & 0.47 & 9.1 \\
Full (no stutter guard) & 40.2 & 4.39 & 17.5 \\
Full (no repulsion) & 37.1 & 83.03 & 122.8 \\
\midrule
\dream Core (align./raw) & 33.5/30.5 & -- & \textbf{53.7}/79.2 \\
\bottomrule
\end{tabularx}
\caption{\textbf{Intervention and alignment analysis ($B{=}64$).} \emph{Top:} Paired accuracy (pp) and changes in same-pass adjacent duplicates (1,574 pairs). \emph{Bottom:} Guard removal on Full \method (914) and aligned vs.\ raw \dream Core (\cref{app:causal}).}
\label{tab:causal_main}
\end{table}

\paragraph{Coordinate-permutation and guard-stripping interventions.}
Across a six-cell intervention grid (\cref{tab:causal_main}, top), permuting slot coordinates within matched uncertainty strata in \textsc{Shore-Core} weakens next-pass entropy sharpening ($+0.050$\,nats under true coordinates), adds $9.4$ same-pass adjacent duplicates per item, and drops accuracy by $2.73$ points ($5.40$ points without footprints). With local guards active in Full \method, true coordinates change accuracy by $+0.13$ points and adjacent duplicate commits by $-0.04$ per item relative to permutation. Removing those local guards step by step inflates duplicates and cuts accuracy by $5.0$ points (\cref{tab:causal_main}, bottom). Readout-alignment ablations on \dream follow the same pattern (\cref{tab:causal_main}, bottom), where raw footprints raise MATH-200 duplicates from $53.7$ to $79.2$ in \textsc{Shore-Core} ($33.5\%$ vs.\ $30.5\%$ accuracy) while local guards keep Full \method stable ($57.6\%$ vs.\ $57.3\%$ pooled, \cref{tab:offset_guard}).

\begin{table}[!t]
\centering
\small
\setlength{\tabcolsep}{2.5pt}
\begin{tabularx}{\columnwidth}{@{}X rrr r cc@{}}
\toprule
& \multicolumn{3}{c}{Latency (s)} & & \multicolumn{2}{c}{Solved / 64} \\
\cmidrule(lr){2-4}\cmidrule(lr){6-7}
Suite & Unc. & Dual & S-AR & Spd. & Dual & S-AR \\
\midrule
L-GSM8K & 7.35 & 4.38 & 2.93 & \textbf{1.68\texttimes} & 46 & 44 \\
L-MATH & 11.16 & 6.94 & 4.29 & \textbf{1.61\texttimes} & 20 & 7 \\
L-MBPP & 11.85 & 7.08 & 4.50 & \textbf{1.67\texttimes} & 34 & 17 \\
\midrule
D-GSM8K & 6.26 & 3.94 & 2.38 & \textbf{1.59\texttimes} & 54 & 44 \\
D-MATH & 10.08 & 6.29 & 3.67 & \textbf{1.60\texttimes} & 21 & 0 \\
D-MBPP & 10.85 & 6.72 & 3.89 & \textbf{1.62\texttimes} & 32 & 3 \\
\midrule
Pooled (/192) & 9.59 & 5.89 & 3.61 & \textbf{1.63\texttimes} & \textbf{100/107} & 68/47 \\
\bottomrule
\end{tabularx}
\caption{\textbf{Horizon-guided dual KV caching ($B{=}64$, 64/suite).} Latency (s/item) of uncached (\emph{Unc.}) and dual (\emph{Dual}) \method vs.\ cached \semiar (\emph{S-AR}), speedup (\emph{Spd.}), and solved (\llada/\dream, $/192$).}
\label{tab:kv_main}
\end{table}

\begin{figure}[!t]
\centering
\includegraphics[width=\columnwidth]{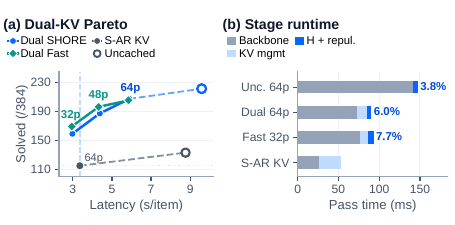}
\caption{\textbf{Dual-KV Pareto frontier and per-pass runtime.} \textbf{(a)}~Solved items ($/384$) versus latency at $B\in\{32,48,64\}$. \textbf{(b)}~Five-stage CUDA runtime per pass (labels: horizon-plus-repulsion share).}
\label{fig:kv_pareto}
\end{figure}

\begin{table}[!t]
\centering
\small
\setlength{\tabcolsep}{2.2pt}
\begin{tabularx}{\columnwidth}{@{}X rrr rr@{}}
\toprule
& \multicolumn{3}{c}{Chinese Math (\%)} & \multicolumn{2}{c}{Base Avg-3} \\
\cmidrule(lr){2-4}\cmidrule(lr){5-6}
Decoder (64p) & \llada & \dream & Pool & \llada & \dream \\
\midrule
Full / Raw-EOS$^\dagger$ & 54.2 & 27.6 & 40.9 & 25.0 & 25.1 \\
\semiar\ / Ent.$^\ddagger$ & 58.4 & 34.9 & 46.6 & 21.7 & 17.5 \\
ADAS & 61.6 & 50.7 & 56.2 & 28.1 & 31.0 \\
DUS & \textbf{73.1} & 59.8 & 66.5 & 23.4 & 25.2 \\
\textsc{Shore-Fast} & 68.9 & \textbf{68.0} & \textbf{68.5} & \underline{38.7} & \underline{41.1} \\
\rowcolor{shRow}
\method & \underline{69.1} & \underline{67.5} & \underline{68.3} & \textbf{39.9} & \textbf{41.4} \\
\midrule
\method no-stop/leak & \textbf{0.0} & \textbf{0.0} & \textbf{0.0} & \textbf{0.0} & \textbf{0.0} \\
\bottomrule
\end{tabularx}
\caption{\textbf{Chinese math and base transfer ($B{=}64$).} MGSM-zh and CMATH accuracy (550/backbone) and 3-task macro mean (\emph{Base Avg-3}: 4-shot GSM8K, MATH-500, 0-shot HumanEval). $^\dagger$Full-Canvas (zh) / Raw-EOS \method (Base); $^\ddagger$32-slot \semiar (Ent.\ on \dream-Base).}
\label{tab:transfer_main}
\end{table}

\subsection{Dual KV Caching and Generalization}
\label{sec:kvcache}

\paragraph{Horizon-guided dual KV caching and runtime profile.}
Unlike block-bound dual caching \citep{wu2025fastdllm}, horizon pacing pads tail stops inward as content advances so block-free dual caching freezes committed prefix and padded tail KV states, recomputing only the active band between refreshes. At 64 passes, dual caching roughly halves recomputed query rows and speeds up \method by $1.63\times$ over uncached decoding (\cref{tab:kv_main,tab:kv_app}), with no significant accuracy change in five of six suites ($p\ge 0.289$) and refresh drift only on \llada GSM8K ($46/64$ vs.\ $56/64$, $p=0.0129$). At equal 64-pass budgets, dual \method runs slower than cached \semiar because its wider active band spans roughly twice the query rows, whereas five-stage CUDA profiling shows horizon pacing and repulsion together take only $3.75\%$ of uncached runtime (\cref{fig:kv_pareto}b, \cref{app:kv}). Across the 384-item RTX A5000 timing panel, 32-pass dual \method solves 159 items in 2.98\,s/item versus 115 in 3.36\,s/item for 64-pass cached \semiar ($1.13\times$ speedup, 95\% CI $[1.12,1.14]$, $+11.46$ percentage points), and 32-pass \textsc{Shore-Fast} reaches 169 solved in 2.95\,s/item (\cref{fig:kv_pareto}a, \cref{tab:kv_pareto_profile}).

\paragraph{Cross-lingual and base-model transfer.}
With all English constants frozen, \method and \textsc{Shore-Fast} achieve $68.27\%$ and $68.45\%$ pooled accuracy across 1,100 MGSM-zh and CMATH decodes (\cref{tab:transfer_main,app:chinese}), leading overall while matching the English backbone split against DUS with $0.0\%$ unstopped or post-stop-leak outputs versus $6.4\%$ ($70/1{,}100$) leakage under Full-Canvas. On unaligned \llada-8B-Base and \dream-v0-Base-7B, chat stop IDs leave all $1{,}188$ decodes unstopped, whereas adding newline and example-boundary cues to the unchanged horizon stop evidence terminates all $1{,}188$ decodes and places \method and \textsc{Shore-Fast} in the top two positions across all six primary base evaluations (\cref{tab:transfer_main,app:base}).

\section{Conclusion}
\label{sec:conclusion}

Parallel decoding on a masked canvas introduces spatial uncertainty over where a response ends and which nearby slots can be committed together. \method addresses both decisions within each frozen forward pass through change-point horizon pacing and readout-aligned footprint repulsion. Across \llada and \dream, \method improves mean math and code accuracy without extra forward passes, remains robust across the tested canvas lengths, and supports horizon-guided dual KV caching.

\section*{Limitations}

We evaluate frozen 7B--8B text diffusion backbones (\llada-8B and \dream-7B) on mathematical reasoning and program synthesis, leaving larger checkpoints, multimodal discrete diffusion, and human-evaluated open-ended generation to future work. On 1,024-slot canvases at 64 passes, step compression still limits some long derivations that recover at 128 passes ($41$ of $376$ failures), and a small fraction saturate the canvas at both budgets. On unaligned base checkpoints, structural stopping relies on prompt-level delimiter cues that could also appear inside valid open-ended outputs. Finally, runtime comparisons come from six 64-item panels on a single RTX A5000 GPU, where approximate dual caching introduces refresh drift on \llada GSM8K and recomputes more query rows per pass than two-sided cached \semiar at equal pass counts (\cref{app:kv}), so exact latency crossovers at 32 passes may shift across hardware and implementations. Pairing spatial selection with learned length priors or lightweight fine-tuning is a natural next step.

\section*{Ethical Considerations}

\method reorders inference-time token selection on frozen public checkpoints without training or fine-tuning, and therefore inherits the factual, social-bias, and safety characteristics of the underlying models. All experiments use public mathematical and programming benchmarks containing no personally identifiable information, and generated code was executed inside resource-capped sandboxes. AI assistants were used for code tooling and prose polishing, with all implementations and claims verified by the authors.

\bibliography{refs}

@inproceedings{nie2025llada,
  title     = {Large Language Diffusion Models},
  author    = {Nie, Shen and Zhu, Fengqi and You, Zebin and Zhang, Xiaolu and Ou, Jingyang and Hu, Jun and Zhou, Jun and Lin, Yankai and Wen, Ji-Rong and Li, Chongxuan},
  booktitle = {Advances in Neural Information Processing Systems},
  year      = {2025},
  url       = {https://arxiv.org/abs/2502.09992}
}

@article{ye2025dream,
  title   = {{Dream 7B}: Diffusion Large Language Models},
  author  = {Ye, Jiacheng and Xie, Zhihui and Zheng, Lin and Gao, Jiahui and Wu, Zirui and Jiang, Xin and Li, Zhenguo and Kong, Lingpeng},
  journal = {arXiv preprint arXiv:2508.15487},
  year    = {2025},
  url     = {https://arxiv.org/abs/2508.15487}
}

@inproceedings{sahoo2024mdlm,
  title     = {Simple and Effective Masked Diffusion Language Models},
  author    = {Sahoo, Subham Sekhar and Arriola, Marianne and Schiff, Yair and Gokaslan, Aaron and Marroquin, Edgar and Chiu, Justin T. and Rush, Alexander and Kuleshov, Volodymyr},
  booktitle = {Advances in Neural Information Processing Systems},
  year      = {2024},
  url       = {https://arxiv.org/abs/2406.07524}
}

@inproceedings{shi2024md4,
  title     = {Simplified and Generalized Masked Diffusion for Discrete Data},
  author    = {Shi, Jiaxin and Han, Kehang and Wang, Zhe and Doucet, Arnaud and Titsias, Michalis K.},
  booktitle = {Advances in Neural Information Processing Systems},
  year      = {2024},
  url       = {https://arxiv.org/abs/2406.04329}
}

@inproceedings{lou2024sedd,
  title     = {Discrete Diffusion Modeling by Estimating the Ratios of the Data Distribution},
  author    = {Lou, Aaron and Meng, Chenlin and Ermon, Stefano},
  booktitle = {International Conference on Machine Learning},
  year      = {2024},
  url       = {https://arxiv.org/abs/2310.16834}
}

@inproceedings{austin2021d3pm,
  title     = {Structured Denoising Diffusion Models in Discrete State-Spaces},
  author    = {Austin, Jacob and Johnson, Daniel D. and Ho, Jonathan and Tarlow, Daniel and van den Berg, Rianne},
  booktitle = {Advances in Neural Information Processing Systems},
  volume    = {34},
  pages     = {17981--17993},
  year      = {2021},
  url       = {https://proceedings.neurips.cc/paper/2021/hash/958c530554f78bcd8e97125b70e6973d-Abstract.html}
}

@inproceedings{ye2025beyond,
  title     = {Beyond Autoregression: Discrete Diffusion for Complex Reasoning and Planning},
  author    = {Ye, Jiacheng and Gao, Jiahui and Gong, Shansan and Zheng, Lin and Jiang, Xin and Li, Zhenguo and Kong, Lingpeng},
  booktitle = {International Conference on Learning Representations},
  year      = {2025},
  url       = {https://arxiv.org/abs/2410.14157}
}

@inproceedings{ghazvininejad2019maskpredict,
  title     = {{Mask-Predict}: Parallel Decoding of Conditional Masked Language Models},
  author    = {Ghazvininejad, Marjan and Levy, Omer and Liu, Yinhan and Zettlemoyer, Luke},
  booktitle = {Proceedings of the 2019 Conference on Empirical Methods in Natural Language Processing and the 9th International Joint Conference on Natural Language Processing (EMNLP-IJCNLP)},
  pages     = {6111--6120},
  year      = {2019},
  publisher = {Association for Computational Linguistics},
  doi       = {10.18653/v1/D19-1633}
}

@inproceedings{chang2022maskgit,
  title     = {{MaskGIT}: Masked Generative Image Transformer},
  author    = {Chang, Huiwen and Zhang, Han and Jiang, Lu and Liu, Ce and Freeman, William T.},
  booktitle = {Proceedings of the IEEE/CVF Conference on Computer Vision and Pattern Recognition (CVPR)},
  pages     = {11315--11325},
  year      = {2022},
  url       = {https://openaccess.thecvf.com/content/CVPR2022/html/Chang_MaskGIT_Masked_Generative_Image_Transformer_CVPR_2022_paper.html}
}

@inproceedings{kim2025train,
  title     = {Train for the Worst, Plan for the Best: Understanding Token Ordering in Masked Diffusions},
  author    = {Kim, Jaeyeon and Shah, Kulin and Kontonis, Vasilis and Kakade, Sham M. and Chen, Sitan},
  booktitle = {Proceedings of the 42nd International Conference on Machine Learning},
  series    = {Proceedings of Machine Learning Research},
  volume    = {267},
  pages     = {30749--30768},
  publisher = {PMLR},
  year      = {2025},
  url       = {https://proceedings.mlr.press/v267/kim25ah.html}
}

@inproceedings{wu2025fastdllm,
  title     = {{Fast-dLLM}: Training-free Acceleration of Diffusion {LLM} by Enabling {KV} Cache and Parallel Decoding},
  author    = {Wu, Chengyue and Zhang, Hao and Xue, Shuchen and Liu, Zhijian and Diao, Shizhe and Zhu, Ligeng and Luo, Ping and Han, Song and Xie, Enze},
  booktitle = {International Conference on Learning Representations},
  year      = {2026},
  url       = {https://openreview.net/pdf?id=3Z3Is6hnOT}
}

@inproceedings{benhamu2025ebsampler,
  title     = {Accelerated Sampling from Masked Diffusion Models via Entropy Bounded Unmasking},
  author    = {Ben-Hamu, Heli and Gat, Itai and Severo, Daniel and Nolte, Niklas S. and Karrer, Brian},
  booktitle = {Advances in Neural Information Processing Systems},
  volume    = {38},
  year      = {2025},
  doi       = {10.52202/085713-1874}
}

@inproceedings{kim2025klass,
  title     = {{KLASS}: {KL}-Guided Fast Inference in Masked Diffusion Models},
  author    = {Kim, Seo Hyun and Hong, Sunwoo and Jung, Hojung and Park, Youngrok and Yun, Se-Young},
  booktitle = {Advances in Neural Information Processing Systems},
  year      = {2025},
  url       = {https://arxiv.org/abs/2511.05664}
}

@inproceedings{sahin2026adas,
  title     = {Attention-Discounted Adaptive Sampler for Masked Diffusion Language Models},
  author    = {Sahin, Yusuf and Saikia, Ahmed Rockey and Cevher, Volkan and Favaro, Paolo},
  booktitle = {Advances in Neural Information Processing Systems},
  year      = {2026},
  url       = {https://arxiv.org/abs/2606.10829}
}

@inproceedings{luxembourg2026dus,
  title     = {Plan for Speed: Dilated Scheduling for Masked Diffusion Language Models},
  author    = {Luxembourg, Omer and Permuter, Haim and Nachmani, Eliya},
  booktitle = {International Conference on Machine Learning},
  year      = {2026},
  url       = {https://arxiv.org/abs/2506.19037}
}

@article{peng2025p2,
  title   = {Path Planning for Diffusion Language Model Sampling},
  author  = {Peng, Fred Zhangzhi and Bezemek, Zachary and Patel, Sawan and Rector-Brooks, Jarrid and Yao, Sherwood and Bose, Avishek Joey and Tong, Alexander and Chatterjee, Pranam},
  journal = {arXiv preprint arXiv:2502.03540},
  year    = {2025},
  url     = {https://arxiv.org/abs/2502.03540}
}

@inproceedings{wang2025remdm,
  title     = {Remasking Discrete Diffusion Models with Inference-Time Scaling},
  author    = {Wang, Guanghan and Schiff, Yair and Sahoo, Subham Sekhar and Kuleshov, Volodymyr},
  booktitle = {Advances in Neural Information Processing Systems},
  year      = {2025},
  url       = {https://arxiv.org/abs/2503.00307}
}

@inproceedings{hong2026wino,
  title     = {{Wide-In, Narrow-Out}: Revokable Decoding for Efficient and Effective {DLLMs}},
  author    = {Hong, Feng and Yu, Geng and Ye, Yushi and Huang, Haicheng and Zheng, Huangjie and Zhang, Ya and Wang, Yanfeng and Yao, Jiangchao},
  booktitle = {International Conference on Learning Representations},
  year      = {2026},
  url       = {https://arxiv.org/abs/2507.18578}
}

@inproceedings{huang2026uncode,
  title     = {Empirical Analysis of Decoding Biases in Masked Diffusion Models},
  author    = {Huang, Pengcheng and Liu, Tianming and Liu, Zhenghao and Yan, Yukun and Wang, Shuo and Xiao, Tong and Chen, Zulong and Sun, Maosong},
  booktitle = {Proceedings of the 64th Annual Meeting of the Association for Computational Linguistics (Volume 1: Long Papers)},
  pages     = {6853--6876},
  year      = {2026},
  publisher = {Association for Computational Linguistics},
  doi       = {10.18653/v1/2026.acl-long.311}
}

@inproceedings{yang2026infogain,
  title     = {Improving Sampling for Masked Diffusion Models via Information Gain},
  author    = {Yang, Kaisen and Teoh, Jayden and Yang, Kaicheng and Zhang, Yitong and Lamb, Alex},
  booktitle = {International Conference on Machine Learning},
  year      = {2026},
  url       = {https://arxiv.org/abs/2602.18176}
}

@inproceedings{yao2026asrd,
  title     = {Follow the Latent Roadmap: Navigating Revocable Decoding for Diffusion {LLMs} with Anchor Tokens},
  author    = {Yao, Yizhen and Zhu, Qinglin and Zhao, Runcong and Dai, Xiangxiang and Xiang, Yanzheng and He, Yulan and Gui, Lin},
  booktitle = {Proceedings of the 2026 Conference on Empirical Methods in Natural Language Processing},
  pages     = {28615--28634},
  year      = {2026},
  publisher = {Association for Computational Linguistics},
  doi       = {10.18653/2026.emnlp-main.1256},
  url       = {https://aclanthology.org/2026.emnlp-main.1256/}
}

@article{cobbe2021gsm8k,
  title   = {Training Verifiers to Solve Math Word Problems},
  author  = {Cobbe, Karl and Kosaraju, Vineet and Bavarian, Mohammad and Chen, Mark and Jun, Heewoo and Kaiser, Lukasz and Plappert, Matthias and Tworek, Jerry and Hilton, Jacob and Nakano, Reiichiro and Hesse, Christopher and Schulman, John},
  journal = {arXiv preprint arXiv:2110.14168},
  year    = {2021},
  url     = {https://arxiv.org/abs/2110.14168}
}

@inproceedings{hendrycks2021math,
  title     = {Measuring Mathematical Problem Solving With the {MATH} Dataset},
  author    = {Hendrycks, Dan and Burns, Collin and Kadavath, Saurav and Arora, Akul and Basart, Steven and Tang, Eric and Song, Dawn and Steinhardt, Jacob},
  booktitle = {Proceedings of the Neural Information Processing Systems Track on Datasets and Benchmarks},
  year      = {2021},
  url       = {https://arxiv.org/abs/2103.03874}
}

@inproceedings{lightman2024verify,
  title     = {Let's Verify Step by Step},
  author    = {Lightman, Hunter and Kosaraju, Vineet and Burda, Yura and Edwards, Harri and Baker, Bowen and Lee, Teddy and Leike, Jan and Schulman, John and Sutskever, Ilya and Cobbe, Karl},
  booktitle = {International Conference on Learning Representations},
  year      = {2024},
  url       = {https://arxiv.org/abs/2305.20050}
}

@article{austin2021mbpp,
  title   = {Program Synthesis with Large Language Models},
  author  = {Austin, Jacob and Odena, Augustus and Nye, Maxwell and Bosma, Maarten and Michalewski, Henryk and Dohan, David and Jiang, Ellen and Cai, Carrie and Terry, Michael and Le, Quoc and Sutton, Charles},
  journal = {arXiv preprint arXiv:2108.07732},
  year    = {2021},
  url     = {https://arxiv.org/abs/2108.07732}
}

@article{chen2021codex,
  title   = {Evaluating Large Language Models Trained on Code},
  author  = {Chen, Mark and Tworek, Jerry and Jun, Heewoo and Yuan, Qiming and Pinto, Henrique Ponde de Oliveira and Kaplan, Jared and Edwards, Harri and Burda, Yuri and Joseph, Nicholas and Brockman, Greg and Ray, Alex and Puri, Raul and Krueger, Gretchen and Petrov, Michael and Khlaaf, Heidy and Sastry, Girish and Mishkin, Pamela and Chan, Brooke and Gray, Scott and Ryder, Nick and Pavlov, Mikhail and Power, Alethea and Kaiser, Lukasz and Bavarian, Mohammad and Winter, Clemens and Tillet, Philippe and Such, Felipe Petroski and Cummings, Dave and Plappert, Matthias and Chantzis, Fotios and Barnes, Elizabeth and Herbert-Voss, Ariel and Guss, William Hebgen and Nichol, Alex and Paino, Alex and Tezak, Nikolas and Tang, Jie and Babuschkin, Igor and Balaji, Suchir and Jain, Shantanu and Saunders, William and Hesse, Christopher and Carr, Andrew N. and Leike, Jan and Achiam, Josh and Misra, Vedant and Morikawa, Evan and Radford, Alec and Knight, Matthew and Brundage, Miles and Murati, Mira and Mayer, Katie and Welinder, Peter and McGrew, Bob and Amodei, Dario and McCandlish, Sam and Sutskever, Ilya and Zaremba, Wojciech},
  journal = {arXiv preprint arXiv:2107.03374},
  year    = {2021},
  url     = {https://arxiv.org/abs/2107.03374}
}

@inproceedings{liu2023evalplus,
  title     = {Is Your Code Generated by {ChatGPT} Really Correct? {R}igorous Evaluation of Large Language Models for Code Generation},
  author    = {Liu, Jiawei and Xia, Chunqiu Steven and Wang, Yuyao and Zhang, Lingming},
  booktitle = {Advances in Neural Information Processing Systems},
  year      = {2023},
  url       = {https://arxiv.org/abs/2305.01210}
}

@article{mcnemar1947,
  title     = {Note on the Sampling Error of the Difference Between Correlated Proportions or Percentages},
  author    = {McNemar, Quinn},
  journal   = {Psychometrika},
  volume    = {12},
  number    = {2},
  pages     = {153--157},
  year      = {1947},
  doi       = {10.1007/BF02295996}
}

@article{gong2025diffucoder,
  title   = {{DiffuCoder}: Understanding and Improving Masked Diffusion Models for Code Generation},
  author  = {Gong, Shansan and Zhang, Ruixiang and Zheng, Huangjie and Gu, Jiatao and Jaitly, Navdeep and Kong, Lingpeng and Zhang, Yizhe},
  journal = {arXiv preprint arXiv:2506.20639},
  year    = {2025},
  url     = {https://arxiv.org/abs/2506.20639}
}

@inproceedings{shi2023language,
  title     = {Language Models are Multilingual Chain-of-Thought Reasoners},
  author    = {Shi, Freda and Suzgun, Mirac and Freitag, Markus and Wang, Xuezhi and Srivats, Suraj and Vosoughi, Soroush and Chung, Hyung Won and Tay, Yi and Ruder, Sebastian and Zhou, Denny and Das, Dipanjan and Wei, Jason},
  booktitle = {International Conference on Learning Representations},
  year      = {2023},
  url       = {https://openreview.net/forum?id=fR3wGCk-IXp}
}

@article{wei2023cmath,
  title   = {{CMATH}: Can Your Language Model Pass {C}hinese Elementary School Math Test?},
  author  = {Wei, Tianwen and Luan, Jian and Liu, Wei and Dong, Shuang and Wang, Bin},
  journal = {arXiv preprint arXiv:2306.16636},
  year    = {2023},
  url     = {https://arxiv.org/abs/2306.16636}
}

@inproceedings{kobyzev2026survival,
  title   = {Survival-Guided Length Control for Efficient Diffusion Language Models},
  author  = {Kobyzev, Ivan and Ghaddar, Abbas and Cui, Yufei},
  booktitle = {Proceedings of the 2026 Conference on Empirical Methods in Natural Language Processing},
  pages   = {391--399},
  doi     = {10.18653/2026.emnlp-main.17},
  year    = {2026},
  url     = {https://aclanthology.org/2026.emnlp-main.17/}
}

@article{yang2026rhoeos,
  title   = {{$\rho$-EOS}: Training-free Bidirectional Variable-Length Control for Masked Diffusion {LLMs}},
  author  = {Yang, Jingyi and Jiang, Yuxian and Shao, Jing},
  journal = {arXiv preprint arXiv:2601.22527},
  year    = {2026},
  url     = {https://arxiv.org/abs/2601.22527}
}

@article{rossi2026length,
  title   = {Diffusion Language Models Are Natively Length-Aware},
  author  = {Rossi, Vittorio and Cir{\`o}, Giacomo and Beltrame, Davide and Gandolfi, Luca and R{\"o}ttger, Paul and Hovy, Dirk},
  journal = {arXiv preprint arXiv:2603.06123},
  year    = {2026},
  url     = {https://arxiv.org/abs/2603.06123}
}

@article{fan2026canvas,
  title   = {Lost in the Canvas: Suppress-Release Decoding Against Length-Induced Degeneration in Diffusion Language Models},
  author  = {Fan, Yumo and Jiang, Zhiyun and Lan, Zhenzhong},
  journal = {arXiv preprint arXiv:2612.16437},
  year    = {2026},
  url     = {https://arxiv.org/abs/2612.16437}
}

@article{he2026rpd,
  title   = {Reliable Parallel Decoding in Masked Diffusion Language Models},
  author  = {He, Zhenghao and Liu, Bohan and Xiong, Guangzhi and Zhang, Aidong},
  journal = {arXiv preprint arXiv:2609.36452},
  year    = {2026},
  url     = {https://arxiv.org/abs/2609.36452}
}

\appendix
\raggedbottom
\crefalias{section}{appendix}
\crefalias{subsection}{appendix}
\crefalias{subsubsection}{appendix}

\section*{Appendix Overview}
The supplementary material is organized into eight self-contained appendices aligned with \cref{sec:method,sec:experiments,sec:analysis}:
\begin{itemize}
\item \textbf{\Cref{app:hparams}} lists all frozen decision constants (\cref{tab:hparams}), empirical pilot diagnostics, 1D hyperparameter sweeps (\cref{tab:hparam_sweeps}), and posterior temperature calibration (\cref{tab:tau_calibration}).
\item \textbf{\Cref{app:rules}} specifies the exact quota floors, padding gates, backfill rules, and in-budget boundary revision predicates of \cref{alg:shore}.
\item \textbf{\Cref{app:proofs}} provides theoretical derivations and formal proofs for expected remaining content (\cref{lem:nrem}), composite-likelihood tempering (\cref{lem:tempering}), $B$-pass termination and single-cut topology (\cref{prop:singlecut}), sensitivity of the content quota to tail padding (\cref{prop:length_invariance}), readout-aligned overlap bounds (\cref{prop:dpi,prop:shift_blindness}), dual-axis uncertainty (\cref{prop:dual_uncertainty}), and quadratic dispersion selection (\cref{prop:dispersion}).
\item \textbf{\Cref{app:eval}} documents archive completeness, bootstrap confidence intervals (\cref{tab:main_ci}), EvalPlus sandboxing (\cref{tab:compl_evalplus}), $L{=}1{,}024$ stress tests (\cref{tab:l1024_stress}), Chinese math transfer (\cref{tab:chinese_heldout}), and artifact licenses.
\item \textbf{\Cref{app:ablation_detail}} reports full $2^3$ $\{H,O,R\}$ math and code lattices (\cref{tab:ablation,tab:code_ablation}), repulsion and ordering sub-term dissections (\cref{tab:subterm_dissection}), counterfactuals (\cref{fig:app_counterfactual_base}), and unaligned base-model evaluations (\cref{tab:base_a5000}).
\item \textbf{\Cref{app:causal}} details boundary-reopening rates (\cref{tab:mechanism}), two-regime coordinate-permutation interventions (\cref{tab:causal,tab:exposure}), and local guard and readout-alignment ablations (\cref{tab:offset_guard}).
\item \textbf{\Cref{app:kv}} provides per-suite dual KV-cache benchmarks (\cref{tab:kv_app}) and five-stage CUDA runtime profiles (\cref{tab:kv_pareto_profile}).
\item \textbf{\Cref{app:case_studies}} displays token-level generation-order trajectories across competing decoders.
\end{itemize}

\section{Frozen Hyperparameters}
\label{app:hparams}

\Cref{tab:hparams} lists every decision constant of the frozen decoder.
The Instruct models share all decision thresholds across tasks. Each uses its own readout offset $\delta\in\{0,1\}$ and stop IDs. Base models add task-specific structural cues (\cref{app:base}).
In the accompanying code release, clipping $\bar H$ at $1.25$\,nats inside $1.25 - 0.55\min(1.25,\bar H)$ with outer floor $0.50$ is algebraically identical to $\mathrm{clip}(1.25 - 0.55\bar H,\,0.5625,\,1.25)$ for all $\bar H\ge 0$ because $1.25 - 0.55\times 1.25 = 0.5625$.

\begin{table*}[!t]
\centering
\small
\begin{tabularx}{\textwidth}{@{}l >{\raggedright\arraybackslash}p{4.95cm} L@{}}
\toprule
Component & Value & Role \\
\midrule
\multicolumn{3}{@{}l}{\emph{Unified correlation scale $W{=}2w{+}1$ (grounded in \cref{app:sensitivity,lem:tempering})}} \\
Footprint radius $w$ & $4$ & Window of $W{=}2w{+}1{=}9$ slots in \cref{eq:footprint} \\
Boundary temperature $\tau$ & $1/W$ ($1/9$) & Composite-likelihood tempering in \cref{eq:open} \\
Front length scale $\ell$ & $W$ ($9$) & Spatial decay scale of the front bonus in \cref{eq:base} \\
\midrule
\multicolumn{3}{@{}l}{\emph{Boundary, pools, and pacing (\cref{sec:boundary,app:rules})}} \\
Stop tokens \& clip & $\{126081,126348\}$ (\llada), $\{151643,151645\}$ (\dream); $z_j\in[10^{-5},1{-}10^{-5}]$ & Mask excluded from $p_j$; forced stops write $\arg\max_{v\in\Vstop}p_j(v)$ \\
Content pool $\Dpool$ & $1{-}F_j>\theta_{\mathrm{act}}$ ($\theta_{\mathrm{act}}{=}0.25$) & Masked, non-stop top-1 slots left of $h^{\mathrm{hi}}$ ($F_j{<}0.75$) \\
Inward padding pool $\Ppool$ & $F_j\ge0.94$, $z_j\ge0.85$, $j\ge\max(h_{\mathrm{lo}},\ell_c{+}24)$ & Stop-top-1 slots when $|\Dpool|\ge4$ ($r{>}1$); relaxes to $F_j\ge0.85$, $z_j\ge0.50$, $j\ge h_{\mathrm{lo}}$ ($h_{\mathrm{lo}}{=}\ell_c{+}1$) otherwise; written at $j>c^\ast$, rightmost first \\
Content gate & $\Nrem>\theta_{\mathrm{act}}$ and $|\Dpool|>0$ ($\theta_{\mathrm{act}}{=}0.25$) & Sets $\bar k_c=k_c=0$ when no active content remains \\
Pacing factor $g(\bar H)$ & $\mathrm{clip}(g_{\max}{-}\kappa_H\bar H,\,g_{\min},\,g_{\max})$ & $(g_{\min},g_{\max},\kappa_H){=}(0.5625,1.25,0.55)$ over leading $\max(24,4\bar k_c)$ slots of $\Dpool$; half-to-even rounding with deadline floor $k_{\mathrm{dl}}$ \\
Per-pass mask bound $c$ & $\max(4,\,2\lceil L/B\rceil)$ & Sets the budget-completion floor $k_{\min}$ in \cref{eq:quota} \\
Reopen ceiling $C'$ & $r'\max(4,\lceil 2L/B\rceil)$ & Post-write mask budget across $r'{=}B{-}t$ remaining passes ($C'\le r'c$) \\
Stop release & $F_j<0.65$ (non-stop top-1), or $F_j<0.80$ within $28$ slots & Also releases overtaken stops ($j<\ell'$); pre-write $F$, post-write canvas; at most once per slot and $\le 12$ per pass \\
Surplus revision & $\Nrem'\le\max(2.5,0.4r')$, $\Nrem'+1<r'$ & Re-masks 1--2 never-revised content commits with commit entropy $\ge0.22$\,nats (\cref{app:rules}) \\
Seam multiplier & $1.5$ & Upweights revision candidates adjacent ($\le 2$ slots) to a later commit, mask, or stop \\
\midrule
\multicolumn{3}{@{}l}{\emph{Wavefront ordering and local repulsion (\cref{sec:geometry})}} \\
Candidate wavefront $\Cand$ & $\max(24,4k_s)$ slots & Leading slots of $\Dpool$, plus escape slots ($H_j\le0.14$, $p_{1,j}\ge0.95$) when $|\Dpool|>k_s$ \\
Rank mix $\omega$ & $1-1/k_s$ & Weight on $\mathrm{rk}(-H_j)$ over $\Cand$ in \cref{eq:base}; midranks with lowest-index ties \\
Front weight $\alpha$ & $0.25$ & Active fronts: prompt boundary (weight $1$) and committed content (weight $\mathrm{clip}(p,0.1,1)$) \\
Core repulsion $\beta$ & $0.75$ & Weight on mutual dual-axis spatial overlap in \cref{eq:pen} \\
Distance kernel $\eta$ & $0.70$ & $\kappa_\delta(d)=1$ if $d=\delta$, $\eta^d$ if $d\le 3$ and $d\ne\delta$, and $0$ if $d>3$ \\
Attention $\gamma$, scale $\lambda$ & $0.55$, $15$ & Optional attention-coupling penalty in \cref{eq:pen} ($\gamma{=}0$ in \textsc{Shore-Fast}) \\
Lexical stutter window & $2$ slots & Blocks identical stripped surface strings within $|i{-}j|\le 2$ (whitespace and pure brackets exempt; lifted if all candidates are blocked) \\
\bottomrule
\end{tabularx}
\caption{\textbf{Frozen decision constants of \method.} Thresholds act on probabilities or normalized midranks in $[0,1]$; entropies are in nats.}
\label{tab:hparams}
\end{table*}

\subsection{Empirical Scale Grounding and Pilot Sensitivity}
\label{app:sensitivity}

Across the 430-item pilot slice on both frozen backbones ($8{,}928{,}128$ masked slot observations over passes $1{\le}t{<}B$ under \method), four diagnostics ground the scale constants of \cref{sec:method}:
(1)~\emph{Within-segment stop correlation:} inside homogeneous pre-cut ($j{\le}\hat h{-}5$) and post-cut ($j{\ge}\hat h{+}5$) regions, stop log-odds $\log(z_j/(1{-}z_j))$ show lag-1 correlation $0.925$--$0.979$ across the four cells (8-lag integrated scale $W_{\mathrm{eff},8}{=}15.16$--$16.24$ slots, measured inside the stationary segments away from the cut and hence an upper bound on the correlation width; correlation drops across the cut transition band, so the empirically calibrated optimum lands at $W{=}9$, i.e.\ $\tau{=}1/9$), supporting $\tau{=}1/W$ composite-likelihood tempering (\cref{lem:tempering}) to avoid double-counting correlated neighbors.
(2)~\emph{Off-slot twin blur:} across $1{,}015{,}154$ active wavefront candidates exhibiting an off-slot twin ($p_u(v_j){\ge}0.05$ within $1{\le}|u{-}j|{\le}16$), radius $w{=}4$ ($W{=}9$) captures $48.11\%$ of twin-collision mass ($50.83\%$ and $41.15\%$ on \llada, $49.72\%$ and $44.05\%$ on \dream GSM8K/MATH-500; $44.94\%$ under median-subtracted excess).
(3)~\emph{Survival bimodality:} $94.47\%$ of masked slots lie outside the transition band ($70.26\%$ active ${>}0.50$, $24.21\%$ tail ${<}0.10$), with only $5.53\%$ in $[0.10,0.50]$ ($4.46\%$/$2.14\%$ on \llada and $8.01\%$/$6.65\%$ on \dream GSM8K/MATH-500).
(4)~\emph{Wavefront entropy:} active wavefront means $\bar H$ have 25th percentiles of $0.98$--$1.84$\,nats (medians $1.64$--$2.63$\,nats), with $65.05\%$--$88.12\%$ of active passes at or above $1.25$\,nats (${\approx}\ln 3.5$).

\Cref{tab:hparam_sweeps} reports 1D sensitivity sweeps over all three mechanisms on matched NVIDIA H200 GPUs ($B{=}64$, quality-only, 860 pairs per setting). Varying the coupled scale $W{\in}\{3,\dots,13\}$ keeps pooled accuracy within $63.95\%$--$66.28\%$ (peaking at $W{=}9$, with all 95\% CIs overlapping zero); varying $\theta_{\mathrm{act}}{\in}[0.10,0.50]$ shifts pooled accuracy by at most $0.12$\,pp while preserving $96.05\%$--$99.07\%$ exact bitwise token-ID identity; and varying $g(\bar H)$ spans $63.84\%$--$65.93\%$ across parameter-free uniform pacing ($g{\equiv}1$) and affine slopes.
Each H200 sweep decode runs the fixed $B$-step loop and makes exactly $B$ forward calls by construction. The H200 pilot summary stores per-setting accuracy statistics without per-row call counters, whereas every RTX A5000 evaluation archive records exact pass count $B$ on each row (\cref{app:coverage}).

\begin{table*}[!t]
\centering
\footnotesize
\setlength{\tabcolsep}{4.5pt}
\begin{tabularx}{\textwidth}{@{}L cccc c r r@{}}
\toprule
& \multicolumn{2}{c}{\llada} & \multicolumn{2}{c}{\dream} & & & \\
\cmidrule(lr){2-3}\cmidrule(lr){4-5}
Configuration ($B{=}64$, matched H200) & GSM8K & MATH & GSM8K & MATH & Pooled & $\Delta$ vs.\ Def.\ [95\% CI] & ID Match \\
\midrule
\rowcolor{shRow}
Default ($W{=}9, \theta_{\mathrm{act}}{=}0.25, \kappa_H{=}0.55$) & 77.58 & 28.00 & 77.58 & 30.00 & \textbf{66.28} & ref. & 100.00\% \\
\midrule
\multicolumn{8}{@{}l}{\emph{Coupled correlation scale $W{=}2w{+}1$ (tying $w$, $\ell{=}W$, $\tau{=}1/W$)}} \\
$W{=}3$ ($w{=}1$) & 72.42 & 26.00 & 78.48 & 26.00 & 63.95 & $-2.33$ {\scriptsize$[-5.35,+0.58]$} & 6.51\% \\
$W{=}5$ ($w{=}2$) & 74.55 & 28.00 & \textbf{79.09} & 30.00 & 65.70 & $-0.58$ {\scriptsize$[-3.26,+2.09]$} & 10.58\% \\
$W{=}7$ ($w{=}3$) & 72.73 & 23.00 & 77.88 & 30.00 & 63.95 & $-2.33$ {\scriptsize$[-5.00,+0.35]$} & 16.63\% \\
$W{=}11$ ($w{=}5$) & 75.45 & 28.00 & 76.97 & 24.00 & 64.53 & $-1.74$ {\scriptsize$[-4.53,+1.05]$} & 20.23\% \\
$W{=}13$ ($w{=}6$) & 74.55 & \textbf{30.00} & 76.67 & 28.00 & 64.77 & $-1.51$ {\scriptsize$[-4.42,+1.51]$} & 12.33\% \\
\midrule
\multicolumn{8}{@{}l}{\emph{Active-survival threshold $\theta_{\mathrm{act}}$ ($1{-}F_j>\theta_{\mathrm{act}}$ and $\Nrem>\theta_{\mathrm{act}}$)}} \\
$\theta_{\mathrm{act}}{=}0.10$ ($F_j{<}0.90$) & 77.27 & 28.00 & 77.58 & 30.00 & 66.16 & $-0.12$ {\scriptsize$[-0.35,\phantom{+}0.00]$} & 99.07\% \\
$\theta_{\mathrm{act}}{=}0.15$ ($F_j{<}0.85$) & 77.27 & 28.00 & 77.58 & 30.00 & 66.16 & $-0.12$ {\scriptsize$[-0.35,\phantom{+}0.00]$} & 99.07\% \\
$\theta_{\mathrm{act}}{=}0.35$ ($F_j{<}0.65$) & \textbf{77.58} & 28.00 & 77.58 & 30.00 & \textbf{66.28} & $0.00$ {\scriptsize$[\phantom{+}0.00,\phantom{+}0.00]$} & 98.60\% \\
$\theta_{\mathrm{act}}{=}0.50$ ($F_j{<}0.50$) & 77.27 & 28.00 & 77.58 & 30.00 & 66.16 & $-0.12$ {\scriptsize$[-0.35,\phantom{+}0.00]$} & 96.05\% \\
\midrule
\multicolumn{8}{@{}l}{\emph{Monotone entropy pacing gate $g(\bar H)=\mathrm{clip}(g_{\max}{-}\kappa_H\bar H,\,g_{\min},\,g_{\max})$}} \\
Uniform ($g{\equiv}1$) & 76.36 & 27.00 & 72.12$^\ast$ & \textbf{32.00} & 63.84 & $-2.44$ {\scriptsize$[-5.35,+0.58]$} & 1.05\% \\
Narrow ($0.75, 1.15, 0.32$) & 76.67 & 29.00 & 75.15 & 28.00 & 64.88 & $-1.40$ {\scriptsize$[-3.37,+0.70]$} & 30.23\% \\
Shallow ($0.8125, 1.25, 0.35$) & 76.67 & 25.00 & 74.85 & 24.00 & 63.84 & $-2.44$ {\scriptsize$[-4.77,-0.12]$} & 16.63\% \\
Steep ($0.3125, 1.25, 0.75$) & 77.58 & 25.00 & 77.88 & 29.00 & 65.93 & $-0.35$ {\scriptsize$[-1.51,+0.81]$} & 63.60\% \\
\bottomrule
\end{tabularx}
\caption{\textbf{Empirical 1D pilot hyperparameter sensitivity (matched H200, $B{=}64$, 860 pairs/row).} Evaluates the 430-item pilot slice (\llada and \dream) with item-coupled 10,000-draw bootstrap 95\% CIs and exact output-ID match vs.\ default ($W{=}9$, $\theta_{\mathrm{act}}{=}0.25$, $\kappa_H{=}0.55$). $^{\ast}$McNemar $p{=}0.033$; all other single-cell $p{\ge}0.064$.}
\label{tab:hparam_sweeps}
\end{table*}

\begin{table*}[!t]
\centering
\footnotesize
\setlength{\tabcolsep}{4.5pt}
\begin{tabularx}{\textwidth}{@{}l R RRRRR RRRRR@{}}
\toprule
& & \multicolumn{5}{c}{Default solved-cut proxy ($n{=}565$)} & \multicolumn{5}{c}{Own cut ($n{=}860$)} \\
\cmidrule(lr){3-7}\cmidrule(lr){8-12}
$\tau$ & Acc. & Brier & ECE & MAE & Width & Cov. & Brier & ECE & MAE & Width & Cov. \\
\midrule
$1$ & 65.12 & 0.0892 & 0.0848 & 14.13 & 6.89 & 45.62 & 0.0523 & 0.0483 & 9.52 & 6.70 & 61.55 \\
$1/3$ & 66.63 & 0.0790 & 0.0691 & 13.27 & 13.04 & 59.29 & 0.0515 & 0.0419 & 10.03 & 13.04 & 71.68 \\
\rowcolor{shRow} $1/9$ & 65.70 & \textbf{0.0553} & 0.0322 & \textbf{10.64} & 24.71 & 81.51 & 0.0540 & 0.0322 & 11.54 & 24.97 & 81.29 \\
$1/16$ & 65.23 & 0.0668 & 0.0333 & 12.96 & 33.43 & 80.66 & 0.0523 & 0.0211 & 11.94 & 33.89 & 87.47 \\
$1/25$ & 64.77 & 0.0707 & \textbf{0.0318} & 14.00 & 41.58 & 83.89 & 0.0527 & \textbf{0.0148} & 12.57 & 42.48 & 91.64 \\
\bottomrule
\end{tabularx}
\caption{\textbf{Posterior temperature calibration at fixed $W{=}9$ on RTX A5000 ($B{=}64$).} Acc.\ (\%) spans 860 pilot pairs ($565/860{=}65.70\%$ at $\tau{=}1/9$ vs.\ $570/860{=}66.28\%$ on H200 in \cref{tab:hparam_sweeps} under BF16 rounding). Brier and 10-bin ECE weight masked slots; $\Nrem$ MAE, 90\% width (slots), and cut coverage (Cov., \%) weight trajectory-passes.}
\label{tab:tau_calibration}
\end{table*}

The \emph{default solved-cut proxy} in \cref{tab:tau_calibration} uses the terminal cut of the default trajectory ($\tau{=}1/9$) as the target for every temperature on the 565 items it solved. The default gives the lowest proxy $\Nrem$ MAE ($10.64$) and Brier score ($0.0553$), with $81.51\%$ coverage of the nominal $90\%$ interval. Against each trajectory's \emph{own cut} ($n{=}860$), $\tau{=}1$ gives the lowest MAE ($9.52$) with $61.55\%$ coverage. On this RTX A5000 run ($565/860{=}65.70\%$ default accuracy, differing by 5 items from the H200 sweep in \cref{tab:hparam_sweeps} under BF16 kernel numerics), $860/860$ decodes ($100.0\%$) ended in a single cut ($0$ unstopped, $0$ post-stop leaks). A stop token ranked first ahead of the eventual cut on $848/860$ trajectories ($98.60\%$) and $36{,}116/54{,}180$ intermediate passes ($66.66\%$; $1\le t\le63$). Stop release reopened $174$ stops across $173$ passes on $150$ trajectories, including $6$ slots preceding the final cut. Sweeping $\beta{\in}\{0.35,0.55,0.75,1.00\}$ yielded $63.95/64.30/65.70/66.16\%$ accuracy, and loose/strict release and padding gates yielded $66.51/66.40\%$. Across all temperature, repulsion, and gate perturbations, accuracy remained within $63.95\%$--$66.63\%$ (exact paired McNemar $p\ge 0.228$ vs.\ default).

\section{Complete Decoding Rules}
\label{app:rules}

This appendix specifies the exact threshold predicates and quota equations summarized in \cref{sec:method,alg:shore} and analyzed in \cref{prop:singlecut,prop:length_invariance}.

\paragraph{Padding gates, budget floors, and quota backfill.}
Let $\ell_c$ be the pre-write rightmost committed content index ($\ell_c=-1$ if none), $h_{\mathrm{lo}}=\ell_c+1$, and $h^{\mathrm{hi}}=\max(\ell_c+1,s)$ for leftmost committed stop $s$ ($s=L$ if none). Masked stop-top-1 slots ($j\in\Mset$, $v_j\in\Vstop$) enter the inward padding pool $\Ppool$ under a two-tier posterior gate: strict padding requires $F_j\ge 0.94$, $z_j\ge 0.85$, and $j\ge\max(h_{\mathrm{lo}},\,\ell_c{+}24)$ whenever $|\Dpool|\ge 4$ and $r>1$, relaxing to $F_j\ge 0.85$, $z_j\ge 0.50$, and $j\ge h_{\mathrm{lo}}$ when $|\Dpool|<4$ or $r=1$.
With per-pass envelope cap $c=\max(4,2\lceil L/B\rceil)$ and nominal total step $\bar k=\lceil|\Mset|/r\rceil\ind[|\Mset|\ge r]$, the auxiliary terms entering \cref{eq:quota} are
\[
\begin{aligned}
k_{\mathrm{dl}} &= \max\!\big\{1,\; \bar k_c - 1,\; \lceil\Nrem\rceil - (r{-}1)\bar k_c\big\},\\
k_{\min} &= \max\!\big\{\ind[|\Mset|\ge r],\; |\Mset| - (r{-}1)c\big\},\\
k_{\mathrm{pad}} &= \min\!\big(|\Ppool|,\; \max\{0,\; \bar k - \bar k_c,\; k_{\min} - k_c\}\big).
\end{aligned}
\]
Given selected active content $\mathcal{S}\subseteq\Dpool$ ($|\mathcal{S}|\le k_s=\min(k_c,k)$) and updated rightmost content $c^\ast=\max(\{\ell_c\}\cup\mathcal{S})$, primary padding commits up to $k-|\mathcal{S}|$ stop tokens from the right edge inward across $\{j\in\Ppool : j>c^\ast\}$. Let $\pi^\ast$ denote the lowest selected primary padding index ($\pi^\ast=h^{\mathrm{hi}}$ if none). Whenever primary content and padding writes total fewer than $k$ slots, \emph{quota backfill} selects $\hat h_{\mathrm{bf}}=\arg\max_{c^\ast<h\le\min(h^{\mathrm{hi}},\pi^\ast)}\log\tilde\pi(h)$ from \cref{eq:open}, fills remaining masked slots on $j\ge\hat h_{\mathrm{bf}}$ from the right edge inward with their highest-probability stop token in $\Vstop$, and fills any remaining shortfall on $j<\hat h_{\mathrm{bf}}$ in descending order of best non-stop probability $\max_{v\notin\Vstop}p_j(v)$ (requiring neither $v_j\in\Vstop$ nor $\Ppool$ membership).

\paragraph{In-budget stop release.}
After the write phase of pass $t<B$, let $r'=B-t$ be the remaining pass count, $\Mset'$ and $\ell'$ the post-write masked set and rightmost content slot, and $C'=r'\max(4,\lceil 2L/B\rceil)$ the reopen ceiling.
Using pre-write posterior $F_j$ and top token $v_j$, a committed stop at slot $j$ that has never been released is eligible if $(F_j<0.65 \text{ and } v_j\notin\Vstop)$, or $(j\le\ell'+28 \text{ and } F_j<0.80)$, or $j<\ell'$.
When at least one stop is eligible and $|\Mset'|+1\le C'$, the leftmost $\min(12,\,C'-|\Mset'|)$ eligible stops are re-masked.

\paragraph{In-budget surplus seam revision.}
Surplus revision executes only when no stop was released on pass $t$, $r'\ge 2$, at least two content tokens are committed, $|\Mset'|+1\le C'$, and post-write expected remaining content $\Nrem'=\sum_{j\in\Mset'}(1-F_j)$ (under pre-write $F_j$) satisfies $\Nrem'\le\max(2.5,0.4r')$ and $\Nrem'+1<r'$.
Never-revised content slots whose commit-time entropy is at least $0.22$\,nats are ranked by that entropy, multiplied by $1.5$ at a seam (within two slots of a later-pass commit, a remaining mask, or a stop token).
The top two candidates are re-masked when $r'\ge 6$, $|\Mset'|+2\le C'$, and $\Nrem'<0.25r'$, and the top candidate otherwise.

\section{Theoretical Analysis and Proofs}
\label{app:proofs}

This appendix establishes the mathematical properties underlying \method's macro change-point horizon (\cref{sec:boundary}) and micro readout-aligned repulsion (\cref{sec:geometry}). \Cref{app:theory_horizon} derives the expected remaining-content identity, exact $O(L)$ prefix-sum evaluation, and composite-likelihood temperature calibration for \cref{eq:open}. \Cref{app:theory_invariance} proves $B$-pass budget feasibility, the single-cut topological invariant (\cref{prop:singlecut}), and a bound on how tail padding affects expected remaining content (\cref{prop:length_invariance}). \Cref{app:theory_dpi} proves the Bhattacharyya data-processing inequality (\cref{prop:dpi}) and characterizes why raw footprints miss one-slot shifted collisions at $\delta{=}1$ (\cref{eq:footprint,eq:phi}). \Cref{app:theory_dual_unc} proves sharp-neighbor pass-through and zero-entropy spatial collision detection under dual-axis uncertainty (\cref{eq:rho,eq:pen}), and \cref{app:theory_dispersion} shows that the greedy loop of \cref{alg:shore} performs exact marginal-gain maximization of a symmetric quadratic dispersion objective.

\subsection{Horizon Posterior, Expected Content, and Composite-Likelihood Tempering}
\label{app:theory_horizon}

\begin{lemma}[Expected remaining content and linear-time posterior]
\label{lem:nrem}
Let $\mathcal{O}=\Mset\cup\{j : x_j\in\Vstop\}$, let $\ell_c\in\{-1,0,\dots,L{-}1\}$ be the rightmost committed content index ($\ell_c=-1$ if none), and let $\pi(h)\propto\tilde\pi(h)$ be the normalized horizon posterior of \cref{eq:open} supported on $h\in\{\ell_c{+}1,\dots,L\}$ with cumulative distribution $F_j=\sum_{h=\ell_c+1}^{\min(j,L)}\pi(h)$ ($F_j=0$ for $j\le\ell_c$). Then:
\begin{enumerate}
\item[(i)] The expected number of currently masked slots lying inside the active content prefix $[0,h)$ under $h\sim\pi$ equals $\mathbb{E}_{h\sim\pi}[|\Mset\cap[0,h)|]=\sum_{j\in\Mset}(1-F_j)=\Nrem$.
\item[(ii)] With $z_j\in[\varepsilon_z,1{-}\varepsilon_z]$ ($\varepsilon_z=10^{-5}$), all cut log-scores $\log\tilde\pi(h)$, posterior probabilities $\pi(h)$, cumulative stop probabilities $F_j$, and $\Nrem$ are computable in exact $O(L)$ time and $O(L)$ space without numerical overflow.
\end{enumerate}
\end{lemma}
\begin{proof}
For~(i), every cut $h\in\{\ell_c{+}1,\dots,L\}$ partitions $\Mset$ into active content $\Mset\cap[0,h)$ and tail slots $\Mset\cap[h,L)$, so $|\Mset\cap[0,h)|=\sum_{j\in\Mset}\ind[j<h]$. Taking expectations with respect to $\pi$ and exchanging finite sums yields
\[
\begin{aligned}
&\mathbb{E}_{h\sim\pi}\big[|\Mset\cap[0,h)|\big]\\
&\quad= \sum_{h=\ell_c+1}^{L}\pi(h)\sum_{j\in\Mset}\ind[j<h]\\
&\quad= \sum_{j\in\Mset}\sum_{h=\max(\ell_c+1,j+1)}^{L}\pi(h).
\end{aligned}
\]
If $j\le\ell_c$, then $\max(\ell_c{+}1,j{+}1)=\ell_c{+}1$, the inner sum equals $\sum_{h=\ell_c+1}^{L}\pi(h)=1$, and $F_j=0$ gives $1-F_j=1$. If $j>\ell_c$ with $j\le L{-}1$, the inner sum equals $1-\sum_{h=\ell_c+1}^{j}\pi(h)=1-F_j$. Summing over $j\in\Mset$ gives $\Nrem$.

For~(ii), define $a_j=\tau\ind[j\in\mathcal{O}]\log(1-z_j)$ and $b_j=\tau\ind[j\in\mathcal{O}]\log z_j$ for $j\in\{0,\dots,L{-}1\}$, which are finite because $\varepsilon_z\le z_j\le 1-\varepsilon_z$. With prefix sums $C_0=B_0=0$, $C_{h}=C_{h-1}+a_{h-1}$, and $B_{h}=B_{h-1}+b_{h-1}$ ($1\le h\le L$), \cref{eq:open} decomposes as $\log\tilde\pi(h)=C_h+(B_L-B_h)$ for all $h\in\{\ell_c{+}1,\dots,L\}$. Setting $m_\ast=\max_{\ell_c<h\le L}\log\tilde\pi(h)$, evaluating $\pi(h)=\exp(\log\tilde\pi(h)-m_\ast)/\sum_{u=\ell_c+1}^{L}\exp(\log\tilde\pi(u)-m_\ast)$ bounds every exponent in $(-\infty,0]$, and one forward cumulative sum produces $(F_j)_{j=0}^{L-1}$ and $\Nrem$ in $O(L)$ operations.
\end{proof}

\begin{lemma}[Composite-likelihood tempering under local correlation]
\label{lem:tempering}
Consider two candidate cuts $\ell_c < h_1 < h_2 \le L$ separated by $m=h_2-h_1$ observed slots $\{h_1,\dots,h_2{-}1\}\subseteq\mathcal{O}$, and write $\xi_j=\log\frac{1-z_j}{z_j}$ for the slotwise non-stop log-odds. Suppose $(\xi_j)_{j=h_1}^{h_2-1}$ is second-order stationary with marginal variance $\sigma^2>0$ and lag-$k$ autocorrelation $\rho_k=\mathrm{Corr}(\xi_j,\xi_{j+k})$. Then the tempered log-posterior increment $\Delta\ell_\tau(h_1,h_2)=\log\tilde\pi(h_2)-\log\tilde\pi(h_1)=\tau\sum_{j=h_1}^{h_2-1}\xi_j$ has variance
\begin{equation}
\begin{aligned}
\mathrm{Var}\big(\Delta\ell_\tau(h_1,h_2)\big) &= \tau^2 m\sigma^2 W_{\mathrm{eff}}(m),\\
W_{\mathrm{eff}}(m) &= 1 + 2\sum_{k=1}^{m-1}\!\left(1 - \frac{k}{m}\right)\rho_k.
\end{aligned}
\label{eq:weff}
\end{equation}
Consequently, matching the Godambe sensitivity-to-variability identity $\mathrm{Var}(\Delta\ell_\tau)=\tau m\sigma^2$ of an effective independent sample yields the unique positive composite-likelihood temperature $\tau^\star = 1/W_{\mathrm{eff}}(m)$.
\end{lemma}
\begin{proof}
Subtracting \cref{eq:open} at $h_1$ from $h_2$ cancels all slots outside $[h_1,h_2)$, leaving $\Delta\ell_\tau(h_1,h_2)=\tau\sum_{j=h_1}^{h_2-1}[\log(1-z_j)-\log z_j]=\tau\sum_{j=h_1}^{h_2-1}\xi_j$. Expanding the variance of a stationary sum by diagonal lags $|i-j|=k$ gives
\[
\begin{aligned}
\mathrm{Var}\!\left(\sum_{j=h_1}^{h_2-1}\xi_j\right)
&= m\sigma^2 + 2\sigma^2\sum_{k=1}^{m-1}(m-k)\rho_k\\
&= m\sigma^2 W_{\mathrm{eff}}(m),
\end{aligned}
\]
establishing \cref{eq:weff}. Under working independence ($\rho_k=0$ for $k\ge1$), $W_{\mathrm{eff}}(m)=1$ and the log-likelihood increment satisfies $\mathrm{Var}(\Delta\ell_1)=m\sigma^2$. When local bidirectional context induces positive correlation ($\rho_k>0$, $W_{\mathrm{eff}}(m)>1$), untempered aggregation ($\tau=1$) inflates log-odds variance by $W_{\mathrm{eff}}(m)$ relative to Fisher sensitivity $m\sigma^2$ (for instance, if $m$ slots comprise $m/W$ independent blocks of $W$ identical copies, $\Delta\ell_1$ multiplies the true block log-likelihood ratio by $W$). Enforcing the second-order variance--sensitivity scaling of composite likelihood (Godambe/Bartlett-type), $\mathrm{Var}(\Delta\ell_\tau)=\tau m\sigma^2$, i.e.\ equating the variability of the tempered increment with its sensitivity, gives $\tau^2 m\sigma^2 W_{\mathrm{eff}}(m)=\tau m\sigma^2$, whose unique positive root is $\tau^\star=1/W_{\mathrm{eff}}(m)$, motivating $\tau=1/W$ at window scale $W$ (\cref{app:sensitivity}).
\end{proof}

\subsection{Budget Feasibility, Single-Cut Topology, and Sensitivity to Tail Padding}
\label{app:theory_invariance}

\begin{proposition}[Budget feasibility and single-cut topological invariant]
\label{prop:singlecut}
Under open-canvas decoding with per-pass cap $c=\max(4,\,2\lceil L/B\rceil)$, deadline floor $k_{\min}=\max(\ind[|\Mset|\ge r],\,|\Mset|-(r{-}1)c)$, reopen ceiling $C'=r'\max(4,\lceil 2L/B\rceil)$ ($r'=r-1$), and the gates of \cref{app:rules}:
\begin{enumerate}
\item[(i)] At the start of every pass $t\in\{1,\dots,B\}$ ($r=B-t+1$), the masked set satisfies $|\Mset|\le r c$, and decoding clears all $L$ masks upon completing pass $B$.
\item[(ii)] Before and after every pass, all committed content tokens lie strictly left of the first committed stop $s$ ($s=L$ if no stop is committed), and pass $B$ terminates with zero content tokens past the first stop.
\end{enumerate}
\end{proposition}
\begin{proof}
For~(i), at $t{=}1$ ($r{=}B$), $|\Mset|{=}L\le B\lceil L/B\rceil < Bc$ since $c\ge 2\lceil L/B\rceil$. Inductively assume $|\Mset|\le rc$ at the start of pass $t<B$ ($r'=B-t\ge 1$). In \cref{eq:quota}, if $|\Mset|\ge r$, then $k=\min(|\Mset|,\max\{k_{\min},k_c+k_{\mathrm{pad}}\})\ge \min(|\Mset|,k_{\min})$; since $k_{\min}=\max(1,|\Mset|-r'c)$ and $|\Mset|-r'c\le |\Mset|$, we have $k\ge |\Mset|-r'c$. Whenever primary content and padding picks provide fewer than $k$ slots, quota backfill (\cref{app:rules}) partitions the remaining masked set $\Mset\setminus(\mathcal{S}\cup\mathcal{P}_{\mathrm{sel}})$ at $\hat h_{\mathrm{bf}}$ and commits the remaining shortfall from those available masks; because $|\Mset|\ge k$, exactly $k$ masks are filled during the write phase, leaving $|\Mset'|=|\Mset|-k\le r'c$. If instead $|\Mset|<r$, then $|\Mset|\le r-1=r'\le r'c$ (as $c\ge 4$), so $|\Mset'|\le |\Mset|\le r'c$ as well. End-of-pass stop release or surplus revision re-masks $m\ge 1$ committed slots only when $|\Mset'|+m\le C'$. Since $\lceil 2x\rceil\le 2\lceil x\rceil$ for all $x\ge 0$, we have $\max(4,\lceil 2L/B\rceil)\le \max(4,2\lceil L/B\rceil)=c$, hence $C'\le r'c$ and the next-pass mask count satisfies $|\Mset^{(t+1)}|\le r'c$. At $t{=}B$ ($r{=}1$), the final-pass MAP branch commits every remaining slot in $\Mset$ left of $\hat h$ as non-stop content and at or right of $\hat h$ as a stop token, clearing all masks.

For~(ii), let $\ell_c$ denote the rightmost committed content index ($\ell_c=-1$ if none) and $s$ the leftmost committed stop index ($s=L$ if none). At $t{=}1$, $\ell_c=-1<L=s$. Suppose $\ell_c<s$ at the start of pass $t<B$, so $h^{\mathrm{hi}}=\max(\ell_c{+}1,s)=s$. Primary content selection draws $\mathcal{S}\subseteq\Dpool\subseteq\{j<s\}$, yielding post-selection rightmost content $c^\ast=\max(\{\ell_c\}\cup\mathcal{S})<s$. Primary padding selects stop slots strictly right of $c^\ast$, so the leftmost new pad index $\pi^\ast$ ($\pi^\ast=s$ if none) satisfies $c^\ast<\min(s,\pi^\ast)$. If quota backfill fires, it chooses $\hat h_{\mathrm{bf}}\in\{c^\ast{+}1,\dots,\min(s,\pi^\ast)\}$, committing non-stop content only at $j<\hat h_{\mathrm{bf}}\le\min(s,\pi^\ast)$ and stops only at $j\ge\hat h_{\mathrm{bf}}>c^\ast$; thus the post-write indices satisfy $\ell'<\hat h_{\mathrm{bf}}\le s'$. Subsequent stop release only unmasks stop tokens (so $s'$ can only increase or stay equal), while surplus revision only unmasks content tokens (so $\ell'$ can only decrease or stay equal), preserving $\ell_c<s$ into pass $t{+}1$ (and ensuring the defensive $j<\ell'$ clause in \cref{app:rules} never triggers on valid open-canvas runs). Finally, at $t{=}B$, maximizing \cref{eq:open} over $\hat h\in\{\ell_c{+}1,\dots,s\}$ writes non-stop content on $\Mset\cap[0,\hat h)$ and stops on $\Mset\cap[\hat h,L)$. When $\hat h<L$, $[0,\hat h)$ contains only content and $[\hat h,L)$ begins with a stop at $\hat h$ followed exclusively by stops; when $\hat h=L$ (canvas saturation, implies $s=L$), $[0,L)$ contains only content and $[\hat h,L)=\emptyset$ contains no stop token. In both cases, zero content tokens appear right of the first stop.
\end{proof}

\paragraph{Non-starvation under entropy slowdown.}
In \cref{eq:quota}, whenever $\Nrem>\theta_{\mathrm{act}}$ and $|\Dpool|>0$, the slowdown floor $k_{\mathrm{dl}}=\max\{1,\bar k_c-1,\lceil\Nrem\rceil-(r{-}1)\bar k_c\}$ prevents low-pace gates ($g(\bar H)<1$) from starving active content: if $\lceil\Nrem\rceil$ decreases by $k_c\ge\lceil\Nrem\rceil-(r{-}1)\bar k_c$ on pass $t$, the residual integer content budget satisfies $\lceil\Nrem\rceil-k_c\le (r{-}1)\bar k_c$, keeping the nominal per-pass content rate non-increasing across remaining passes.

\begin{proposition}[Content quotas under tail padding]
\label{prop:length_invariance}
At pass $t<B$ ($r=B-t+1>1$), compare a canvas of length $L_0$ against an over-provisioned canvas of length $L>L_0$ with matching prefix mask state $\Mset\cap[0,L_0)$. Suppose prefix survival probabilities satisfy $|(1-F_j^{(L)})-(1-F_j^{(L_0)})|\le\delta_0$ on $j\in\Mset\cap[0,L_0)$, while far-tail masked slots $j\in\Mset\cap[L_0,L)$ satisfy $F_j^{(L)}\ge 1-\varepsilon$ ($\varepsilon,\delta_0\in[0,1]$). Then
\begin{equation}
\begin{aligned}
&\big|\Nrem(L) - \Nrem(L_0)\big|\\
&\quad\le |\Mset\cap[0,L_0)|\,\delta_0 + (L - L_0)\varepsilon.
\end{aligned}
\label{eq:tail_invariance}
\end{equation}
Suppose both canvases have active content as in \cref{sec:boundary}. If $\delta_0=0$ and
\[
(L-L_0)\varepsilon\le r\bar k_c(L_0)-\Nrem(L_0),
\]
then the unpaced content quota satisfies $\bar k_c(L)=\bar k_c(L_0)$.

On the longer canvas, let $d=\max\{0,\bar k(L)-\bar k_c(L)\}$ and let $c^\ast$ be the rightmost content position after selection (\cref{app:rules}). If at least $d$ slots in $\Ppool$ lie strictly to the right of $c^\ast$, the primary padding step writes at least $d$ stops.
\end{proposition}
\begin{proof}
Splitting $\Mset(L)=(\Mset\cap[0,L_0))\cup(\Mset\cap[L_0,L))$ in \cref{lem:nrem}(i) and applying the triangle inequality gives
\[
\begin{aligned}
&\big|\Nrem(L)-\Nrem(L_0)\big|\\
&\quad\le \sum_{j\in\Mset\cap[0,L_0)}\big|F_j^{(L_0)}-F_j^{(L)}\big|\\
&\qquad + \sum_{j\in\Mset\cap[L_0,L)}\big(1-F_j^{(L)}\big)\\
&\quad\le |\Mset\cap[0,L_0)|\,\delta_0 + (L-L_0)\varepsilon,
\end{aligned}
\]
establishing \cref{eq:tail_invariance}. For $\delta_0=0$, the prefix contribution is unchanged and the added tail contributes nonnegative mass. The stated bound on this mass gives
\[
\Nrem(L_0)\le\Nrem(L)\le r\bar k_c(L_0).
\]
Dividing by $r$ and taking ceilings proves equality of the two unpaced quotas, including when the upper bound is attained.

By \cref{app:rules}, $k_{\mathrm{pad}}=\min\{|\Ppool|,\max(d,k_{\min}-k_c)\}$ on the longer canvas. The availability condition gives $k_{\mathrm{pad}}\ge d$. Since $\Dpool$ and $\Ppool$ are disjoint subsets of $\Mset$, we have $k_c+k_{\mathrm{pad}}\le|\Mset|$. Thus \cref{eq:quota} gives $k\ge k_c+k_{\mathrm{pad}}$, and $|\mathcal S|\le k_c$ leaves room for at least $d$ eligible stops. With fewer eligible slots, primary padding can cover only part of the gap and any shortfall to $k$ is handled by backfill.
\end{proof}

\subsection{Readout-Aligned Blur Geometry and Shift-Collision Bounds}
\label{app:theory_dpi}

\paragraph{Proof of \cref{prop:dpi}.}
Let $\delta\ge0$ be an integer and zero-extend the normalized window footprints $q_i,q_j$ of \cref{eq:footprint} outside $\{0,\dots,L-1\}$.
Write the readout-aligned footprints of \cref{eq:phi} as $\phi_i=K_\delta q_i$ and $\phi_j=K_\delta q_j$, where the linear operator $K_\delta(u\mid v)=\tfrac12(\ind[u=v]+\ind[u=v-\delta])$ maps $v\in\{0,\dots,L-1\}$ to extended readout coordinates $u\in\{-\delta,\dots,L-1\}$.
Every column $v$ of $K_\delta$ is non-negative and sums to $\tfrac12+\tfrac12=1$, so $K_\delta$ is a column-stochastic Markov kernel preserving normalization ($\sum_{u=-\delta}^{L-1}\phi_i(u)=1$).
For each $u\in\{-\delta,\dots,L-1\}$, applying the Cauchy--Schwarz inequality to the vectors $(\sqrt{K_\delta(u\mid v)q_i(v)})_{v=0}^{L-1}$ and $(\sqrt{K_\delta(u\mid v)q_j(v)})_{v=0}^{L-1}$ yields
\[
\begin{aligned}
&\sqrt{\phi_i(u)\,\phi_j(u)}\\
&\quad= \Big(\sum_{v=0}^{L-1} K_\delta(u\mid v)q_i(v)\Big)^{\!1/2}\\
&\qquad \cdot \Big(\sum_{v=0}^{L-1} K_\delta(u\mid v)q_j(v)\Big)^{\!1/2}\\
&\quad\ge \sum_{v=0}^{L-1} K_\delta(u\mid v)\sqrt{q_i(v)\,q_j(v)}.
\end{aligned}
\]
Summing over $u\in\{-\delta,\dots,L-1\}$ and interchanging finite sums gives
$\BC(\phi_i,\phi_j)\ge\sum_{v=0}^{L-1}\big(\sum_{u=-\delta}^{L-1} K_\delta(u\mid v)\big)\sqrt{q_i(v)q_j(v)}=\BC(q_i,q_j)$.
When $\delta=0$, $K_0$ reduces to the identity on $\{0,\dots,L-1\}$ and equality holds identically. \hfill$\square$

\begin{proposition}[Lag-$\delta$ overlap lower bound and raw-footprint blindness]
\label{prop:shift_blindness}
For any integer $\delta\ge 0$ and zero-extended footprints $q_i,q_j$ (\cref{eq:footprint}) with readout-aligned $\phi_i,\phi_j$ (\cref{eq:phi}), let $B_\delta(q_i,q_j)=\sum_{u=-\delta}^{L-1}\sqrt{q_i(u)q_j(u+\delta)}$. Then
\begin{equation}
\begin{aligned}
\BC(\phi_i,\phi_j) &\ge \max\!\big\{\BC(q_i,q_j),\\
&\qquad \tfrac12 B_\delta(q_i,q_j),\; \tfrac12 B_\delta(q_j,q_i)\big\}.
\end{aligned}
\label{eq:lag_bound}
\end{equation}
In particular, on a one-slot shifted-readout backbone ($\delta=1$) where adjacent candidates $i$ and $j=i+1$ exhibit disjoint one-slot concentration $q_i(u)=\ind[u=i]$ and $q_{i+1}(u)=\ind[u=i+1]$, raw overlap vanishes ($\BC(q_i,q_{i+1})=0$) while readout-aligned overlap satisfies $\BC(\phi_i,\phi_{i+1})=1/2$.
\end{proposition}
\begin{proof}
The bound $\BC(\phi_i,\phi_j)\ge\BC(q_i,q_j)$ holds by \cref{prop:dpi}. Because $q_i,q_j\ge 0$ everywhere, \cref{eq:phi} satisfies $\phi_i(u)=\tfrac12[q_i(u)+q_i(u+\delta)]\ge\tfrac12 q_i(u)$ and $\phi_j(u)=\tfrac12[q_j(u)+q_j(u+\delta)]\ge\tfrac12 q_j(u+\delta)$ for every $u\in\{-\delta,\dots,L-1\}$. Multiplying the two inequalities, taking square roots, and summing over $u$ gives $\BC(\phi_i,\phi_j)\ge\tfrac12\sum_{u=-\delta}^{L-1}\sqrt{q_i(u)q_j(u+\delta)}$; interchanging $i$ and $j$ yields the third term in \cref{eq:lag_bound}. Finally, when $\delta=1$, $q_i=\ind_{\{i\}}$, and $q_{i+1}=\ind_{\{i+1\}}$, their supports $\{i\}$ and $\{i+1\}$ are disjoint so $\BC(q_i,q_{i+1})=0$, whereas $\phi_i=\tfrac12(\ind_{\{i-1\}}+\ind_{\{i\}})$ and $\phi_{i+1}=\tfrac12(\ind_{\{i\}}+\ind_{\{i+1\}})$ intersect at readout state $u=i$ with $\BC(\phi_i,\phi_{i+1})=\sqrt{\tfrac12\cdot\tfrac12}=1/2$.
\end{proof}

\subsection{Dual-Axis Uncertainty: Sharp Neighbors vs.\ Spatial Blur}
\label{app:theory_dual_unc}

\begin{proposition}[Sharp-neighbor compatibility and spatial-axis necessity]
\label{prop:dual_uncertainty}
Under dual-axis uncertainty $\rho_j=\max(\Htil_j,1-\qs{j})$ with $\Htil_j=\min(H_j,1)$ (\cref{eq:rho}) and core spatial penalty $\psi_{ij}^{\mathrm{core}}=\beta\min(\rho_i,\rho_j)\Omega_{ij}$ (\cref{eq:pen}):
\begin{enumerate}
\item[(i)] \emph{(Sharp-neighbor pass-through)} If candidate $i\in\Cand$ satisfies $H_i\le\varepsilon$ and $\qs{i}\ge 1-\varepsilon$ for some $\varepsilon\in[0,1]$, then $0\le\psi_{ij}^{\mathrm{core}}\le\beta\varepsilon$ for every $j\in\Cand$, regardless of slot separation $|i-j|$.
\item[(ii)] \emph{(Zero-entropy spatial-blur capture)} Suppose $U=\{u_1,\dots,u_m\}\subseteq\Cand$ ($m\ge 2$) is a cluster of masked slots of diameter $\max_{a,b}|u_a-u_b|\le w$ such that $p_u(v)=1$ for all $u\in U$ on a shared token $v$, and $p_u(v)=0$ on all other masked slots within radius $w$ of $U$. Then every $u\in U$ has zero pointwise entropy ($\Htil_u=H_u=0$), yet satisfies $\rho_u=1-1/m\ge 1/2$, $\BC(\phi_{u_a},\phi_{u_b})=1$, and $\psi_{u_a u_b}^{\mathrm{core}}=\beta(1-1/m)\ge\beta/2>0$ for all $a\ne b$, whereas an entropy-only gate ($\rho_u\leftarrow\Htil_u$) assigns zero penalty.
\end{enumerate}
\end{proposition}
\begin{proof}
For~(i), both $\kappa_\delta(|i-j|)$ and $\BC(\phi_i,\phi_j)$ lie in $[0,1]$ (by Cauchy--Schwarz on unit-$\ell_1$ distributions $\phi_i,\phi_j$), so $\Omega_{ij}\in[0,1]$. Since $\Htil_i=\min(H_i,1)\le\varepsilon$, $1-\qs{i}\le\varepsilon$, and $\rho_j\ge 0$, we obtain $0\le\min(\rho_i,\rho_j)\le\rho_i=\max(\Htil_i,1-\qs{i})\le\varepsilon$, whence $0\le\psi_{ij}^{\mathrm{core}}\le\beta\varepsilon$. Thus sharp adjacent tokens (such as multi-digit numbers or paired delimiters) commit together with negligible penalty.

For~(ii), $p_u(v)=1$ implies a degenerate categorical distribution at each $u\in U$, so $H_u=\Htil_u=0$ and any purely entropy-gated penalty vanishes. However, because $\max_{a,b}|u_a-u_b|\le w$, every $u_b\in U$ lies inside the window $[u_a-w,u_a+w]$ of every $u_a\in U$, while all masked slots outside $U$ within radius $w$ assign $p_u(v)=0$. By \cref{eq:footprint}, every $u_a\in U$ induces the identical uniform footprint $q_{u_a}(u)=\frac{1}{m}\ind[u\in U]$, giving self-mass $\qs{u_a}=q_{u_a}(u_a)=1/m$ and $\rho_{u_a}=\max(0,1-1/m)=1-1/m\ge 1/2$. Identical footprints $q_{u_a}=q_{u_b}$ imply $\phi_{u_a}=K_\delta q_{u_a}=K_\delta q_{u_b}=\phi_{u_b}$, so $\BC(\phi_{u_a},\phi_{u_b})=\sum_u\phi_{u_a}(u)=1$, $\Omega_{u_a u_b}=1$, and $\psi_{u_a u_b}^{\mathrm{core}}=\beta(1-1/m)\ge\beta/2$.
\end{proof}

\subsection{Quadratic Dispersion Objective of Greedy Repulsive Selection}
\label{app:theory_dispersion}

\begin{proposition}[Marginal-gain equivalence and per-pass selection complexity]
\label{prop:dispersion}
For any multi-pick pass ($1<k_s<|\Cand|$), define the quadratic slate dispersion objective over subsets $\mathcal{S}\subseteq\Cand$:
\begin{equation}
\begin{aligned}
J(\mathcal{S}) &= \sum_{j\in\mathcal{S}} u_j - \sum_{\{i,j\}\subseteq\mathcal{S}} \psi_{ij}^{\mathrm{core}},\\
\psi_{ij}^{\mathrm{core}} &= \beta\min(\rho_i,\rho_j)\Omega_{ij},
\end{aligned}
\label{eq:dispersion}
\end{equation}
where $\Omega_{ij}=\max\{\kappa_\delta(|i-j|),\BC(\phi_i,\phi_j)\}$.
\begin{enumerate}
\item[(i)] The interaction kernel satisfies $\psi_{ij}^{\mathrm{core}}=\psi_{ji}^{\mathrm{core}}\ge 0$ for all $i,j\in\Cand$. At iteration $m\in\{1,\dots,k_s\}$ with partial slate $\mathcal{S}_{m-1}$, adding candidate $j\in\Cand\setminus\mathcal{S}_{m-1}$ changes $J$ by the exact discrete marginal gain
\[
\begin{aligned}
\Delta_J(j\mid\mathcal{S}_{m-1})
&:= J(\mathcal{S}_{m-1}\cup\{j\})\\
&\quad - J(\mathcal{S}_{m-1})\\
&= u_j - \sum_{i\in\mathcal{S}_{m-1}}\psi_{ij}^{\mathrm{core}},
\end{aligned}
\]
which coincides identically with the running score $u_j-\Psi_j$ maximized in \cref{alg:shore} at $\gamma=0$ (\textup{\textsc{Shore-Fast}}, restricted to stutter-unblocked candidates whenever non-empty), while $\gamma>0$ subtracts the directed attention-coupling damping $\gamma\Htil_j\sum_{i\in\mathcal{S}_{m-1}}(1-p_{1,i})\tilde A_{ji}$.
\item[(ii)] Because each aligned footprint $\phi_j$ is supported on $[j-w-\delta,\,j+w]$ of cardinality at most $W+\delta$, forming base ranks, aligned footprints, and $k_s$ greedy slate updates requires $O(|\Cand|\log|\Cand| + |\Cand|k_s(W+\delta))$ time per pass.
\end{enumerate}
\end{proposition}
\begin{proof}
For~(i), $\min(\rho_i,\rho_j)=\min(\rho_j,\rho_i)$, $|i-j|=|j-i|$, and $\BC(\phi_i,\phi_j)=\BC(\phi_j,\phi_i)$ establish symmetry $\psi_{ij}^{\mathrm{core}}=\psi_{ji}^{\mathrm{core}}\ge 0$. Expanding \cref{eq:dispersion} on $\mathcal{S}_{m-1}\cup\{j\}$ for $j\notin\mathcal{S}_{m-1}$ separates pairs inside $\mathcal{S}_{m-1}$ from pairs $\{i,j\}$ with $i\in\mathcal{S}_{m-1}$:
\[
\begin{aligned}
&J(\mathcal{S}_{m-1}\cup\{j\})\\
&\quad= \sum_{i\in\mathcal{S}_{m-1}} u_i + u_j - \sum_{\{a,b\}\subseteq\mathcal{S}_{m-1}}\psi_{ab}^{\mathrm{core}}\\
&\qquad - \sum_{i\in\mathcal{S}_{m-1}}\psi_{ij}^{\mathrm{core}}\\
&\quad= J(\mathcal{S}_{m-1}) + u_j - \sum_{i\in\mathcal{S}_{m-1}}\psi_{ij}^{\mathrm{core}}.
\end{aligned}
\]
In \cref{alg:shore}, $\Psi_j$ is initialized to $0$ and incremented by $\psi_{ij}$ after each pick $i\in\mathcal{S}_{m-1}$, so $\Psi_j=\sum_{i\in\mathcal{S}_{m-1}}\psi_{ij}^{\mathrm{core}}$ at $\gamma=0$, establishing exact equivalence with $\Delta_J(j\mid\mathcal{S}_{m-1})$, while $\gamma>0$ accumulates the second term of \cref{eq:pen}.

For~(ii), midrank computation over $|\Cand|$ candidates takes $O(|\Cand|\log|\Cand|)$ via sorting. Each $q_j$ touches at most $W=2w{+}1$ canvas entries and each $\phi_j$ touches at most $W+\delta$ extended entries; in each of the $k_s-1$ penalty updates after a pick $i$, inner products $\sum_u\sqrt{\phi_i(u)\phi_j(u)}$ are zero whenever $|i-j|>W+\delta$ and otherwise touch at most $W+\delta$ coordinates (or evaluate over $|\Cand|\times(W+\delta)$ active bands), bounding total selection work by $O(|\Cand|\log|\Cand|+|\Cand|k_s(W+\delta))$, negligible next to the $O((P+L)^2 d_{\mathrm{model}})$ Transformer pass (\cref{fig:kv_pareto}b).
\end{proof}

\section{Archive Coverage and Scaling}
\label{app:eval}

\subsection{Coverage and Shard Stability}
\label{app:coverage}

Decision constants in \cref{tab:hparams} were selected on a 430-item \emph{pilot slice} comprising GSM8K items with index $\equiv 0\pmod 4$ (330 items) and even-indexed MATH-500 items below 200 (100 items), and frozen across all evaluations.
The remaining 989 GSM8K and 400 MATH-500 items (1,389 questions; 2,778 model--question pairs) form the non-pilot \emph{complement}.

Every decoder in \cref{tab:main,tab:compl_evalplus,tab:ablation} passed completeness verification before scoring: each output file holds exact question IDs with zero duplicates, and the 40 (model, benchmark, decoder) unions cover the complete $1{,}319$ and $500$ index ranges.
All 36,380 math rows (29,104 across the eight decoders $\times$ two backbones in \cref{tab:main}, plus 7,276 EOS-guarded rows summarized in \cref{tab:coverage}) record 64 forward calls equal to 64 step calls under uncached greedy execution and seed $1234+\text{index}$.
Identical zero-duplicate, exact-64-\NFE, and GPU-pinning checks hold across all 32 canvas-length sweep tasks, 28 factorial $\{H,O,R\}$ lattice tasks (preceded by a 40/40 token-ID parity check), 46 within-factor counterfactual tasks, and 14 reference completion tasks.
\Cref{tab:coverage} reports exact solved counts, and \cref{fig:app_counterfactual_base}c confirms shard-by-shard consistency across the pilot and complement splits (three non-pilot splits on GSM8K and two on MATH-500): \method leads \semiar on every \dream shard ($p{\le}\sci{1.1}{-7}$ on GSM8K; $p{\le}\sci{1.54}{-8}$ on MATH-500) and on all \llada MATH-500 shards ($p{\le}0.020$ on non-pilot splits), while holding competitive margins across \llada GSM8K shards.
Pooled across both backbones on the 2,778-pair complement (\cref{tab:compl_evalplus}), \method reaches 61.84\% vs.\ 48.16\% for \semiar (582 vs.\ 202 discordant wins).

\Cref{tab:main_ci} attaches 95\% CIs to every cell of \cref{tab:main,tab:compl_evalplus} from 10,000 nonparametric bootstrap draws (NumPy PCG64, seed 20261204, linear percentiles) that resample items jointly across decoders and independently per benchmark. Avg.\ averages the four resampled accuracies, and pooled endpoints resample model--question (Math Pool) or benchmark--question (Code+ Pool) pairs as independent units. Each \method--rival contrast pairs an exact two-sided McNemar test with Holm-Bonferroni adjustment over 28 primary contrasts per backbone (56 globally), 36 complement and EvalPlus contrasts per backbone (72), 9 Code+ Pool contrasts per backbone (18), and 9 Math Pool contrasts, with all 99 non-primary contrasts also adjusted jointly. Avg.\ contrasts enter no Holm family. Within-backbone adjustment leaves four primary contrasts non-significant (\llada GSM8K vs.\ DUS, $p_{\mathrm{Holm}}{=}0.104$; \dream MATH-500 vs.\ ADAS, $0.160$; \dream MBPP vs.\ Full-Canvas, $0.295$, and vs.\ P2, $0.142$), and global adjustment adds four \llada contrasts (GSM8K vs.\ \semiar and ReMDM; MATH-500 vs.\ DUS and ADAS). Resampling the 1,389 non-pilot questions jointly across both backbones (a separate PCG64 stream, same seed) widens \method's Math Pool CI from $[60.04,63.64]$ to $[59.61,64.00]$, and all nine paired Math Pool leads still exclude zero (smallest: DUS, $+7.27$~pp $[+5.36,+9.14]$).

\begin{table}[!t]
\centering
\small
\setlength{\tabcolsep}{2.2pt}
\begin{tabularx}{\columnwidth}{@{}L rrrr@{}}
\toprule
& \multicolumn{2}{c}{\llada} & \multicolumn{2}{c}{\dream} \\
\cmidrule(lr){2-3}\cmidrule(lr){4-5}
Decoder & GSM8K & MATH & GSM8K & MATH \\
\midrule
Items evaluated & 1,319 & 500 & 1,319 & 500 \\
\midrule
\rowcolor{shRow}
\method & 973 & \textbf{144} & \textbf{1,031} & \textbf{135} \\
Full-Canvas ($S{=}L$)$^\dagger$ & 643 & 96 & 450 & 63 \\
Semi-AR ($S{=}32$) & 923 & 82 & 796 & 11 \\
UNCODE & 852 & 47 & 761 & 9 \\
P2 (Self-Planning) & 748 & 98 & 575 & 62 \\
ReMDM & 925 & 79 & 574 & 54 \\
DUS & \textbf{1,002} & 116 & 825 & 71 \\
ADAS & 713 & 119 & 702 & 115 \\
\semiar + EOS & 893 & 70 & 791 & 9 \\
Mask-Predict + EOS & 698 & 105 & 774 & 63 \\
\midrule
\multicolumn{5}{@{}l}{Total verified archive: 36,380 rows across 40 unions} \\
\bottomrule
\end{tabularx}
\caption{\textbf{Solved counts in deduplicated full-set unions ($B{=}64$).} Every union spans the complete index range. $^\dagger$Confidence on \llada; Dream Entropy on \dream. \textbf{Bold}: highest count per column (ties broken by exact count).}
\label{tab:coverage}
\end{table}

\begin{table*}[p]
\centering
\scriptsize
\renewcommand{\arraystretch}{0.95}
\setlength{\tabcolsep}{2.2pt}
\begin{tabularx}{\textwidth}{@{}L cccccc@{}}
\toprule
\multicolumn{7}{@{}l}{\emph{Part A: Primary benchmarks (\cref{tab:main})}} \\
Decoder & GSM8K & MATH-500 & MBPP & HumanEval & Avg. & $\Delta$ Avg. \\
\midrule
\multicolumn{7}{@{}l}{\llada-8B-Instruct} \\
Full-Canvas & 48.75\,{\tiny$[46.10,51.48]$} & 19.20\,{\tiny$[15.80,22.80]$} & 30.35\,{\tiny$[24.90,36.19]$} & 18.90\,{\tiny$[12.80,25.00]$} & 29.30\,{\tiny$[26.98,31.60]$} & $+18.54$\,{\tiny$[15.94,21.14]$} \\
Semi-AR & 69.98$^{\circ}$\,{\tiny$[67.55,72.33]$} & 16.40\,{\tiny$[13.20,19.60]$} & 23.35\,{\tiny$[18.29,28.79]$} & 10.37\,{\tiny$[6.10,15.24]$} & 30.02\,{\tiny$[28.08,32.07]$} & $+17.81$\,{\tiny$[15.27,20.46]$} \\
UNCODE & 64.59\,{\tiny$[62.02,67.17]$} & 9.40\,{\tiny$[7.00,12.00]$} & 20.62\,{\tiny$[15.95,25.68]$} & 7.32\,{\tiny$[3.66,11.59]$} & 25.48\,{\tiny$[23.66,27.34]$} & $+22.35$\,{\tiny$[19.74,25.02]$} \\
P2 & 56.71\,{\tiny$[53.98,59.44]$} & 19.60\,{\tiny$[16.20,23.00]$} & 32.30\,{\tiny$[26.85,38.13]$} & 19.51\,{\tiny$[13.41,25.61]$} & 32.03\,{\tiny$[29.68,34.43]$} & $+15.81$\,{\tiny$[13.22,18.41]$} \\
ReMDM & 70.13$^{\circ}$\,{\tiny$[67.70,72.63]$} & 15.80\,{\tiny$[12.60,19.00]$} & 23.35\,{\tiny$[18.29,28.40]$} & 9.76\,{\tiny$[5.49,14.63]$} & 29.76\,{\tiny$[27.91,31.81]$} & $+18.08$\,{\tiny$[15.61,20.62]$} \\
DUS & \textit{75.97}\,{\tiny$[73.69,78.24]$} & 23.20$^{\circ}$\,{\tiny$[19.60,27.00]$} & 15.56\,{\tiny$[11.28,20.23]$} & 10.98\,{\tiny$[6.10,15.85]$} & 31.43\,{\tiny$[29.57,33.43]$} & $+16.41$\,{\tiny$[13.74,19.10]$} \\
ADAS & 54.06\,{\tiny$[51.33,56.79]$} & 23.80$^{\circ}$\,{\tiny$[20.20,27.60]$} & 33.07\,{\tiny$[27.63,38.91]$} & 21.34\,{\tiny$[15.24,27.45]$} & 33.07\,{\tiny$[30.65,35.54]$} & $+14.77$\,{\tiny$[12.25,17.35]$} \\
\rowcolor{shRow}
\method & 73.77\,{\tiny$[71.34,76.19]$} & 28.80\,{\tiny$[24.80,32.80]$} & 50.97\,{\tiny$[44.75,57.20]$} & 37.80\,{\tiny$[30.49,45.12]$} & 47.84\,{\tiny$[45.20,50.56]$} & ref. \\
\midrule
\multicolumn{7}{@{}l}{\dream-v0-Instruct-7B} \\
Full-Canvas & 34.12\,{\tiny$[31.61,36.69]$} & 12.60\,{\tiny$[9.80,15.60]$} & \textit{44.75}\,{\tiny$[38.91,50.97]$} & 20.12\,{\tiny$[14.02,26.22]$} & 27.90\,{\tiny$[25.60,30.25]$} & $+23.36$\,{\tiny$[20.52,26.22]$} \\
Semi-AR & 60.35\,{\tiny$[57.70,63.00]$} & 2.20\,{\tiny$[1.00,3.60]$} & 7.78\,{\tiny$[4.67,11.28]$} & 9.76\,{\tiny$[5.49,14.02]$} & 20.02\,{\tiny$[18.48,21.61]$} & $+31.23$\,{\tiny$[28.48,34.09]$} \\
UNCODE & 57.70\,{\tiny$[55.04,60.35]$} & 1.80\,{\tiny$[0.80,3.00]$} & 3.11\,{\tiny$[1.17,5.45]$} & 6.71\,{\tiny$[3.05,10.98]$} & 17.33\,{\tiny$[16.07,18.68]$} & $+33.93$\,{\tiny$[31.24,36.70]$} \\
P2 & 43.59\,{\tiny$[40.94,46.25]$} & 12.40\,{\tiny$[9.60,15.20]$} & \textit{41.63}\,{\tiny$[35.80,47.86]$} & 27.44\,{\tiny$[20.73,34.15]$} & 31.27\,{\tiny$[28.78,33.80]$} & $+19.99$\,{\tiny$[17.10,22.92]$} \\
ReMDM & 43.52\,{\tiny$[40.94,46.17]$} & 10.80\,{\tiny$[8.20,13.60]$} & 22.18\,{\tiny$[17.12,27.24]$} & 18.29\,{\tiny$[12.80,24.39]$} & 23.70\,{\tiny$[21.60,25.87]$} & $+27.56$\,{\tiny$[24.65,30.46]$} \\
DUS & 62.55\,{\tiny$[59.97,65.28]$} & 14.20\,{\tiny$[11.20,17.20]$} & 11.28\,{\tiny$[7.39,15.18]$} & 9.15\,{\tiny$[4.88,14.02]$} & 24.29\,{\tiny$[22.51,26.11]$} & $+26.96$\,{\tiny$[24.08,29.82]$} \\
ADAS & 53.22\,{\tiny$[50.57,55.95]$} & \textit{23.00}\,{\tiny$[19.40,26.80]$} & 38.52\,{\tiny$[32.68,44.36]$} & 20.12\,{\tiny$[14.02,26.83]$} & 33.72\,{\tiny$[31.34,36.13]$} & $+17.54$\,{\tiny$[14.70,20.35]$} \\
\rowcolor{shRow}
\method & 78.17\,{\tiny$[75.97,80.36]$} & 27.00\,{\tiny$[23.20,31.00]$} & 48.64\,{\tiny$[42.80,54.86]$} & 51.22\,{\tiny$[43.29,58.54]$} & 51.26\,{\tiny$[48.61,53.93]$} & ref. \\
\midrule
\multicolumn{7}{@{}l}{\emph{Part B: Non-pilot math complement and EvalPlus (\cref{tab:compl_evalplus}); Code+ Pool pools MBPP+ and HE+ (388 pairs)}} \\
Decoder & GSM-989 & MATH-400 & MBPP+ & HE+ & Code+ Pool & $\Delta$ Code+ Pool \\
\midrule
\multicolumn{7}{@{}l}{\llada-8B-Instruct} \\
Full-Canvas & 47.93\,{\tiny$[44.79,51.06]$} & 18.00\,{\tiny$[14.25,21.75]$} & 30.36\,{\tiny$[24.55,36.16]$} & 17.07\,{\tiny$[11.59,23.17]$} & 24.74\,{\tiny$[20.62,29.12]$} & $+17.27$\,{\tiny$[12.89,21.91]$} \\
Semi-AR & 69.06\,{\tiny$[66.13,71.89]$} & 15.75\,{\tiny$[12.25,19.50]$} & 25.00\,{\tiny$[19.64,30.80]$} & 8.54\,{\tiny$[4.27,12.80]$} & 18.04\,{\tiny$[14.43,22.16]$} & $+23.97$\,{\tiny$[19.33,28.61]$} \\
Semi-AR+EOS & 67.14\,{\tiny$[64.21,70.07]$} & 13.50\,{\tiny$[10.25,17.00]$} & 24.11\,{\tiny$[18.75,29.91]$} & 6.71\,{\tiny$[3.05,10.98]$} & 16.75\,{\tiny$[13.14,20.62]$} & $+25.26$\,{\tiny$[20.88,29.90]$} \\
MP+EOS & 51.06\,{\tiny$[47.93,54.20]$} & 20.00\,{\tiny$[16.25,24.00]$} & 25.45\,{\tiny$[19.64,31.25]$} & 7.93\,{\tiny$[4.27,12.20]$} & 18.04\,{\tiny$[14.18,21.91]$} & $+23.97$\,{\tiny$[19.33,28.61]$} \\
UNCODE & 64.41\,{\tiny$[61.48,67.44]$} & 9.25\,{\tiny$[6.50,12.25]$} & 20.98\,{\tiny$[15.62,26.34]$} & 6.71\,{\tiny$[3.05,10.98]$} & 14.95\,{\tiny$[11.60,18.56]$} & $+27.06$\,{\tiny$[22.42,31.70]$} \\
P2 & 56.02\,{\tiny$[52.98,59.05]$} & 18.75\,{\tiny$[15.00,22.75]$} & 32.59\,{\tiny$[26.79,38.84]$} & 17.07\,{\tiny$[11.59,23.17]$} & 26.03\,{\tiny$[21.91,30.41]$} & $+15.98$\,{\tiny$[11.60,20.62]$} \\
ReMDM & 69.46\,{\tiny$[66.63,72.30]$} & 14.75\,{\tiny$[11.50,18.26]$} & 25.45\,{\tiny$[19.64,31.25]$} & 7.93\,{\tiny$[4.27,12.20]$} & 18.04\,{\tiny$[14.43,21.91]$} & $+23.97$\,{\tiny$[19.59,28.35]$} \\
DUS & \textit{75.73}\,{\tiny$[73.10,78.36]$} & \textit{23.00}\,{\tiny$[19.00,27.25]$} & 17.41\,{\tiny$[12.50,22.32]$} & 9.15\,{\tiny$[4.88,13.41]$} & 13.92\,{\tiny$[10.57,17.53]$} & $+28.09$\,{\tiny$[23.20,33.00]$} \\
ADAS & 52.17\,{\tiny$[49.04,55.31]$} & \textit{23.75}\,{\tiny$[19.75,28.00]$} & 32.14\,{\tiny$[26.34,38.39]$} & 19.51\,{\tiny$[14.02,25.61]$} & 26.80\,{\tiny$[22.42,31.19]$} & $+15.21$\,{\tiny$[11.08,19.33]$} \\
\rowcolor{shRow}
\method & 74.12\,{\tiny$[71.28,76.85]$} & 28.50\,{\tiny$[24.00,33.00]$} & 46.43\,{\tiny$[40.18,52.68]$} & 35.98\,{\tiny$[28.66,43.29]$} & 42.01\,{\tiny$[37.11,46.91]$} & ref. \\
\midrule
\multicolumn{7}{@{}l}{\dream-v0-Instruct-7B} \\
Full-Canvas & 34.07\,{\tiny$[31.14,37.11]$} & 12.75\,{\tiny$[9.50,16.00]$} & \textit{43.75}\,{\tiny$[37.50,50.45]$} & 18.90\,{\tiny$[12.80,25.00]$} & 33.25\,{\tiny$[28.87,38.14]$} & $+14.18$\,{\tiny$[9.02,19.33]$} \\
Semi-AR & 58.95\,{\tiny$[55.81,61.98]$} & 2.25\,{\tiny$[1.00,3.75]$} & 8.04\,{\tiny$[4.46,11.61]$} & 8.54\,{\tiny$[4.27,12.80]$} & 8.25\,{\tiny$[5.67,11.08]$} & $+39.18$\,{\tiny$[34.28,44.33]$} \\
Semi-AR+EOS & 59.15\,{\tiny$[56.02,62.18]$} & 1.75\,{\tiny$[0.50,3.00]$} & 8.04\,{\tiny$[4.46,11.61]$} & 4.88\,{\tiny$[1.83,8.54]$} & 6.70\,{\tiny$[4.38,9.28]$} & $+40.72$\,{\tiny$[35.82,45.88]$} \\
MP+EOS & 57.63\,{\tiny$[54.60,60.77]$} & 13.50\,{\tiny$[10.25,16.75]$} & 9.38\,{\tiny$[5.80,13.39]$} & 5.49\,{\tiny$[2.44,9.15]$} & 7.73\,{\tiny$[5.15,10.57]$} & $+39.69$\,{\tiny$[34.79,44.85]$} \\
UNCODE & 57.74\,{\tiny$[54.60,60.77]$} & 1.50\,{\tiny$[0.50,2.75]$} & 3.12\,{\tiny$[1.34,5.80]$} & 6.71\,{\tiny$[3.05,10.98]$} & 4.64\,{\tiny$[2.58,6.96]$} & $+42.78$\,{\tiny$[37.89,47.68]$} \\
P2 & 41.46\,{\tiny$[38.42,44.59]$} & 12.50\,{\tiny$[9.25,15.75]$} & \textit{41.96}\,{\tiny$[35.71,48.21]$} & 25.00\,{\tiny$[18.29,31.71]$} & 34.79\,{\tiny$[30.15,39.43]$} & $+12.63$\,{\tiny$[7.22,18.04]$} \\
ReMDM & 41.25\,{\tiny$[38.22,44.39]$} & 11.00\,{\tiny$[8.00,14.25]$} & 20.54\,{\tiny$[15.18,25.89]$} & 16.46\,{\tiny$[10.98,21.95]$} & 18.81\,{\tiny$[14.95,22.94]$} & $+28.61$\,{\tiny$[23.45,33.76]$} \\
DUS & 62.59\,{\tiny$[59.56,65.62]$} & 14.00\,{\tiny$[10.75,17.50]$} & 9.82\,{\tiny$[6.25,13.84]$} & 7.93\,{\tiny$[3.66,12.20]$} & 9.02\,{\tiny$[6.19,11.86]$} & $+38.40$\,{\tiny$[33.25,43.56]$} \\
ADAS & 51.57\,{\tiny$[48.43,54.70]$} & \textit{22.75}\,{\tiny$[18.75,27.00]$} & 36.61\,{\tiny$[30.36,42.86]$} & 19.51\,{\tiny$[13.41,25.61]$} & 29.38\,{\tiny$[25.00,34.02]$} & $+18.04$\,{\tiny$[12.89,23.20]$} \\
\rowcolor{shRow}
\method & 77.65\,{\tiny$[75.03,80.28]$} & 25.75\,{\tiny$[21.50,30.00]$} & 46.88\,{\tiny$[40.62,53.57]$} & 48.17\,{\tiny$[40.24,55.49]$} & 47.42\,{\tiny$[42.53,52.58]$} & ref. \\
\midrule
\multicolumn{7}{@{}l}{\emph{Math Pool: GSM-989 and MATH-400 on both backbones (2,778 pairs; every rival trails \textup{\method} at $p_{\mathrm{Holm}}{<}10^{-12}$)}} \\
Decoder & Math Pool & \method-only & Rival-only & $p_{\mathrm{Holm}}$ ($m{=}9$) & $p_{\mathrm{Holm}}$ ($m{=}99$) & $\Delta$ Math Pool \\
\midrule
Full-Canvas & 33.62\,{\tiny$[31.86,35.39]$} & 923 & 139 & $\sci{1.50}{-141}$ & $\sci{1.65}{-140}$ & $+28.22$\,{\tiny$[26.21,30.27]$} \\
Semi-AR & 48.16\,{\tiny$[46.33,50.07]$} & 582 & 202 & $\sci{3.71}{-43}$ & $\sci{1.61}{-41}$ & $+13.68$\,{\tiny$[11.77,15.59]$} \\
Semi-AR+EOS & 47.16\,{\tiny$[45.32,49.03]$} & 602 & 194 & $\sci{6.60}{-49}$ & $\sci{1.98}{-47}$ & $+14.69$\,{\tiny$[12.78,16.59]$} \\
MP+EOS & 43.52\,{\tiny$[41.68,45.36]$} & 696 & 187 & $\sci{8.21}{-69}$ & $\sci{1.27}{-67}$ & $+18.32$\,{\tiny$[16.31,20.34]$} \\
UNCODE & 45.03\,{\tiny$[43.20,46.87]$} & 651 & 184 & $\sci{2.81}{-61}$ & $\sci{6.40}{-60}$ & $+16.81$\,{\tiny$[14.90,18.75]$} \\
P2 & 39.20\,{\tiny$[37.44,41.00]$} & 787 & 158 & $\sci{4.29}{-100}$ & $\sci{5.25}{-99}$ & $+22.64$\,{\tiny$[20.66,24.62]$} \\
ReMDM & 43.12\,{\tiny$[41.32,45.00]$} & 700 & 180 & $\sci{3.30}{-72}$ & $\sci{4.43}{-71}$ & $+18.72$\,{\tiny$[16.74,20.66]$} \\
DUS & 54.57\,{\tiny$[52.70,56.44]$} & 446 & 244 & $\sci{1.29}{-14}$ & $\sci{6.32}{-13}$ & $+7.27$\,{\tiny$[5.44,9.11]$} \\
ADAS & 43.63\,{\tiny$[41.76,45.46]$} & 704 & 198 & $\sci{1.93}{-66}$ & $\sci{3.55}{-65}$ & $+18.21$\,{\tiny$[16.27,20.19]$} \\
\rowcolor{shRow}
\method & 61.84\,{\tiny$[60.04,63.64]$} & $\cdot$ & $\cdot$ & $\cdot$ & $\cdot$ & ref. \\
\bottomrule
\end{tabularx}
\caption{\textbf{Bootstrap 95\% CIs and paired leads at $B{=}64$.} Accuracy (\%) with 10,000-draw bootstrap 95\% CIs; $\Delta$: \method minus rival (pp). In the individual task columns, plain rival cells denote significant differences both within each backbone and globally ($p_{\mathrm{Holm}}{<}0.05$; \cref{app:coverage}); \textit{italic}: non-significant; $^{\circ}$: within-backbone only; MP: Mask-Predict.}
\label{tab:main_ci}
\end{table*}

\subsection{Task Protocols, Artifacts, and Code Rescoring}
\label{app:evalplus}

\paragraph{EvalPlus sandbox and baseline schedules.}
We matched the 257 sanitized MBPP tasks to the 378 MBPP+ tasks by ID and verified that prompts, entry points, and original tests agreed for all 224 matches. HumanEval+ covers all 164 HumanEval tasks. MBPP and MBPP+ scores therefore differ in both test coverage and task composition (\cref{tab:main,tab:compl_evalplus}).
We run each candidate in a temporary directory with its own process group and limits on CPU time, memory, and file size. The original tests have a 10\,s timeout. Only programs that pass them proceed to the extended tests, which have a 25\,s timeout.
At $B{=}64$, the eight decoders in \cref{tab:main} produce $6{,}736$ programs across both backbones ($2{\times}8{\times}(257{+}164)$). We use the sandbox's original-test results for \cref{tab:main} and its extended tests for \cref{tab:compl_evalplus}.
For ReMDM-cap/conf (the $T{<}L$ schedule of \citealp{wang2025remdm}, since the public \llada ReMDM script hardcodes $L{=}32, T{=}2L$ looping), open-canvas \llada ReMDM ($S{=}L$) trades GSM8K (49.89\%; 48.94\% complement) for higher MATH-500 (20.60\%; 19.75\% complement), MBPP (30.35\%; MBPP+ 30.80\%, 69/224), and HumanEval (15.85\%; HE+ 14.63\%, 24/164), averaging 29.17\% vs.\ 29.76\% for $S{=}32$ (all $p{\le}\sci{3.5}{-4}$ below \method). Separately, UNCODE's positional prior underflows past slot 415 on 512-slot canvases.

\paragraph{Artifacts, licenses, and compute footprint.}
The Base and Instruct checkpoints of \llada-8B \citep{nie2025llada} and \dream-v0-7B \citep{ye2025dream} use the MIT and Apache-2.0 licenses, respectively. The dataset cards list MIT for GSM8K and HumanEval, CC BY 4.0 for MBPP and CMATH, and CC BY-SA 4.0 for MGSM. MATH-500 is a subset of MATH \citep{hendrycks2021math,lightman2024verify}. The EvalPlus software uses Apache-2.0. Our implementation uses MIT.

Primary benchmarks, length sweeps, $2^3$ math and code lattices, sub-term dissections, intervention suites, Chinese and base-model transfers, and KV-cache timing used one NVIDIA RTX A5000 (24\,GiB) per run for a total of approximately 260 GPU hours. The 1D pilot sweeps in \cref{tab:hparam_sweeps} used approximately 12 additional GPU hours on NVIDIA H200 GPUs.

\begin{table*}[!t]
\centering
\footnotesize
\setlength{\tabcolsep}{1.5pt}
\begin{tabularx}{\textwidth}{@{}L cccc cccc c@{}}
\toprule
& \multicolumn{4}{c}{\llada-8B-Instruct ($\delta{=}0$)} & \multicolumn{4}{c}{\dream-v0-Instruct-7B ($\delta{=}1$)} & \\
\cmidrule(lr){2-5}\cmidrule(lr){6-9}
& \multicolumn{2}{c}{Non-pilot Math (\%)} & \multicolumn{2}{c}{EvalPlus \% (solved)} & \multicolumn{2}{c}{Non-pilot Math (\%)} & \multicolumn{2}{c}{EvalPlus \% (solved)} & Math \\
\cmidrule(lr){2-3}\cmidrule(lr){4-5}\cmidrule(lr){6-7}\cmidrule(lr){8-9}
Decoder & GSM-989 & MATH-400 & MBPP+ (224) & HE+ (164) & GSM-989 & MATH-400 & MBPP+ (224) & HE+ (164) & Pool \\
\midrule
Full-Canvas$^\dagger$ & 47.93 & 18.00 & 30.36 (68) & 17.07 (28) & 34.07 & 12.75 & \underline{43.75} (98) & 18.90 (31) & 33.62 \\
Semi-AR ($S{=}32$) & 69.06 & 15.75 & 25.00 (56) & 8.54 (14) & 58.95 & 2.25 & 8.04 (18) & 8.54 (14) & 48.16 \\
\semiar + EOS & 67.14 & 13.50 & 24.11 (54) & 6.71 (11) & 59.15 & 1.75 & 8.04 (18) & 4.88 (8) & 47.16 \\
MP + EOS & 51.06 & 20.00 & 25.45 (57) & 7.93 (13) & 57.63 & 13.50 & 9.38 (21) & 5.49 (9) & 43.52 \\
\midrule
UNCODE & 64.41 & 9.25 & 20.98 (47) & 6.71 (11) & 57.74 & 1.50 & 3.12 (7) & 6.71 (11) & 45.03 \\
P2 & 56.02 & 18.75 & \underline{32.59} (73) & 17.07 (28) & 41.46 & 12.50 & 41.96 (94) & \underline{25.00} (41) & 39.20 \\
ReMDM & 69.46 & 14.75 & 25.45 (57) & 7.93 (13) & 41.25 & 11.00 & 20.54 (46) & 16.46 (27) & 43.12 \\
DUS & \textbf{75.73} & 23.00 & 17.41 (39) & 9.15 (15) & \underline{62.59} & 14.00 & 9.82 (22) & 7.93 (13) & \underline{54.57} \\
ADAS & 52.17 & \underline{23.75} & 32.14 (72) & \underline{19.51} (32) & 51.57 & \underline{22.75} & 36.61 (82) & 19.51 (32) & 43.63 \\
\rowcolor{shRow}
\method & \underline{74.12} & \textbf{28.50} & \textbf{46.43} (104) & \textbf{35.98} (59) & \textbf{77.65} & \textbf{25.75} & \textbf{46.88} (105) & \textbf{48.17} (79) & \textbf{61.84} \\
\bottomrule
\end{tabularx}
\caption{\textbf{Non-pilot math complement and EvalPlus rescoring at $B{=}64$.} Reports 1,389-item complement accuracy (2,778 pairs pooled) and EvalPlus pass rates \% (solved) on MBPP+ ($N{=}224$) and HumanEval+ ($N{=}164$); MP: Mask-Predict. $^\dagger$Confidence on \llada; Dream Entropy on \dream. \textbf{Bold}/\underline{underline}: best/second.}
\label{tab:compl_evalplus}
\end{table*}

\begin{figure*}[!t]
\centering
\includegraphics[width=\textwidth]{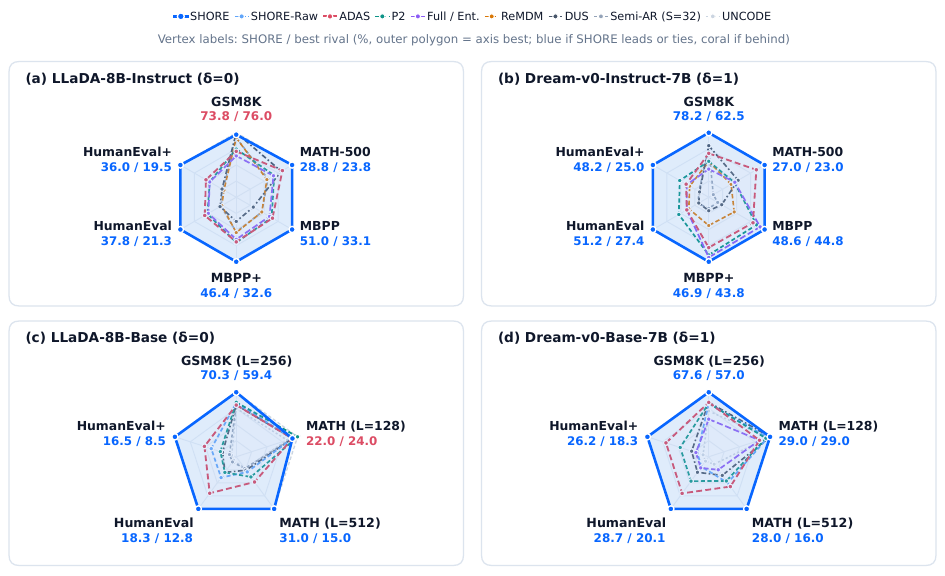}
\caption{\textbf{Multi-backbone capability polygons ($B{=}64$).} Axis-normalized scores across competing decoders on \textbf{(a)}~\llada-8B-Instruct and \textbf{(b)}~\dream-v0-Instruct-7B (\cref{tab:main,tab:compl_evalplus}), alongside 4-shot math and zero-shot HumanEval on \textbf{(c)}~\llada-8B-Base and \textbf{(d)}~\dream-v0-Base-7B (\texttt{SHORE-Raw}: Raw-EOS \method; \cref{tab:base_a5000,app:base}).}
\label{fig:radar_polygons}
\end{figure*}

\subsection{Archival Scaling and Block-Size Summaries}
\label{app:sweeps}

\begin{table*}[!t]
\centering
\footnotesize
\setlength{\tabcolsep}{5.0pt}
\begin{tabularx}{\textwidth}{@{}L r r r r r r r@{}}
\toprule
Method & Acc. & $\Delta_{1024-512}$ & No stop & Leak & Stutter & Peak MiB & Acc.\ at $B{=}128$ \\
\midrule
\multicolumn{8}{@{}l}{\emph{\llada, HumanEval / HumanEval+ ($n{=}164$)}} \\
\rowcolor{shRow}
\method & 38.41/34.15 & $+0.61$/$-1.83$ & 0.00 & 0.00 & 0.34 & 19,922 & 40.85/39.02 \\
\textsc{Shore-Fast} & 37.80/34.15 & $-0.61$/$-2.44$ & 0.00 & 0.00 & 0.18 & 19,922 & 40.85/39.02 \\
ADAS & 18.29/15.85 & $-3.05$/$-3.66$ & 0.00 & 3.66 & 0.46 & 18,882 & 23.78/20.12 \\
DUS & 6.10/5.49 & $-4.88$/$-3.66$ & 0.00 & 1.22 & 0.18 & 17,722 & 19.51/17.68 \\
\semiar & 4.88/4.27 & $-5.49$/$-4.27$ & 0.61 & 15.85 & 42.75 & 18,162 & 10.37/9.15 \\
Full-Canvas & 14.63/14.02 & $-4.27$/$-3.05$ & 0.00 & 3.66 & 2.22 & 18,162 & 18.90/16.46 \\
\midrule
\multicolumn{8}{@{}l}{\emph{\llada, MATH-500 long complement ($n{=}100$)}} \\
\rowcolor{shRow}
\method & 6.00 & $-5.00$ & 0.00 & 0.00 & 1.46 & 19,964 & 13.00 \\
\textsc{Shore-Fast} & 11.00 & $+1.00$ & 1.00 & 0.00 & 1.87 & 19,964 & 10.00 \\
ADAS & 4.00 & $-4.00$ & 0.00 & 62.00 & 0.54 & 18,742 & 9.00 \\
DUS & 6.00 & $-6.00$ & 0.00 & 1.00 & 0.19 & 17,222 & 10.00 \\
\semiar & 2.00 & $-5.00$ & 15.00 & 18.00 & 80.40 & 18,222 & 5.00 \\
Full-Canvas & 1.00 & $-6.00$ & 0.00 & 52.00 & 17.57 & 18,222 & 3.00 \\
\midrule
\multicolumn{8}{@{}l}{\emph{\dream, HumanEval / HumanEval+ ($n{=}164$)}} \\
\rowcolor{shRow}
\method & 53.05/48.78 & $+1.83$/$+0.61$ & 0.00 & 0.00 & 0.20 & 20,986 & 58.54/54.88 \\
\textsc{Shore-Fast} & 53.66/49.39 & $+2.44$/$+2.44$ & 0.00 & 0.00 & 0.28 & 20,986 & 58.54/54.88 \\
ADAS & 12.80/12.20 & $-7.32$/$-7.32$ & 0.00 & 5.49 & 1.17 & 18,244 & 17.07/16.46 \\
DUS & 6.10/6.10 & $-3.05$/$-1.83$ & 0.00 & 2.44 & 0.36 & 17,124 & 19.51/17.68 \\
\semiar & 3.66/3.66 & $-6.10$/$-4.88$ & 0.00 & 15.24 & 68.80 & 18,424 & 8.54/8.54 \\
Full-Canvas & 7.32/6.71 & $-12.80$/$-12.20$ & 0.00 & 7.93 & 8.52 & 18,744 & 16.46/15.24 \\
\midrule
\multicolumn{8}{@{}l}{\emph{\dream, MATH-500 long complement ($n{=}100$)}} \\
\rowcolor{shRow}
\method & 10.00 & $+2.00$ & 0.00 & 0.00 & 4.95 & 21,006 & 10.00 \\
\textsc{Shore-Fast} & 6.00 & $-2.00$ & 0.00 & 0.00 & 3.68 & 21,006 & 11.00 \\
ADAS & 12.00 & $+4.00$ & 0.00 & 5.00 & 1.14 & 18,386 & 10.00 \\
DUS & 2.00 & $-4.00$ & 7.00 & 13.00 & 2.48 & 17,226 & 10.00 \\
\semiar & 0.00 & $-1.00$ & 1.00 & 18.00 & 88.96 & 18,384 & 2.00 \\
Full-Canvas & 1.00 & $-3.00$ & 0.00 & 12.00 & 13.33 & 18,866 & 2.00 \\
\bottomrule
\end{tabularx}
\caption{\textbf{Canvas stress at $L{=}1024$ on RTX A5000.} All but the last column use $B{=}64$. Accuracy, unstopped decodes (\emph{No stop}: canvas saturation $\hat h{=}L$ with zero stop tokens), post-stop content leaks (\emph{Leak}), and pre-stop adjacent lexical stutter are percentages; paired length shifts are percentage points. Peak is maximum reserved VRAM.}
\label{tab:l1024_stress}
\end{table*}

\Cref{tab:l1024_stress} covers all 164 HumanEval items and the 100 MATH-500 complement items with the longest reference solutions by character count. DUS uses its uniform skip-3 fallback at $L{=}1024,B{=}64$. Consistent with \cref{prop:singlecut}(ii), even when a long derivation saturates all $L{=}1024$ slots without emitting a stop token (\emph{No stop} $=1.00\%$ on \llada MATH-500 for \textsc{Shore-Fast}, corresponding to $\hat h{=}L$), post-stop leakage remains strictly $0.00\%$. We classify the 376 \method failures at 64 passes on the long MATH-500 subset and HumanEval+ in the following order, counting each case once. At $B{=}128$, 41 cases ($10.9\%$) recover. Another 19 ($5.1\%$) meet our saturation criterion ($h\ge960$ at both budgets with no valid closure at 128 passes). Twelve ($3.2\%$) pass the original HumanEval tests but fail the extended tests, and 31 ($8.2\%$) exhibit syntax errors or duplication. The remaining 273 cases ($72.6\%$) form a residual category. Of these, 94 also fail a clean-output check, so we cannot attribute the entire category to reasoning errors.

\paragraph{Budget scaling (\cref{fig:scaling_invariance}b).}
On the GSM8K pilot ($N{=}330$, $L{=}256$) across $B\in\{32,64,128\}$, \method scales monotonically from 60.61\% to 72.73\% and 80.91\% on \llada (compared with \semiar at 44.55/72.73/81.52\%, DUS at 62.73/76.67/78.18\%, ADAS at 60.91/59.70/61.52\%, P2 at 53.94/58.79/66.97\%, and UNCODE at 33.33/65.15/80.61\%).
On \dream, \method rises from 65.45\% ($B{=}32$) to 79.70\% ($B{=}64$) and 81.21\% ($B{=}128$), outperforming Dream Entropy (38.48/34.24/19.39\%), DUS (41.21/62.42/73.33\%), ADAS (55.76/58.18/56.36\%), P2 (45.76/50.00/48.79\%), UNCODE (17.88/57.58/78.79\%), and cross-backbone \semiar (32.12/64.55/73.94\%).
At $B{=}32$ on \dream, \method beats every comparator ($p{\le}0.0027$ vs.\ ADAS), while its mean $h/B$ drops monotonically from 3.23 to 1.65 and 0.83 tokens/pass (vs.\ 0.65--1.74 across $B{=}64$ baselines).

\paragraph{Code scaling (\cref{fig:scaling_invariance}c).}
On MBPP-sanitized ($N{=}257$) from $B{=}64$ to $B{=}128$, \method rises from 50.97\% to 52.53\% on \llada (vs.\ ADAS at 42.02\%, $p{=}\sci{1.42}{-4}$; MBPP+: 104/224 to 111/224, $p{\le}0.0026$ vs.\ all baselines at $B{=}128$) and from 48.64\% to 64.59\% on \dream (vs.\ Dream Entropy at 56.42\%, $p{=}0.0019$, and ADAS at 55.25\%, $p{=}\sci{5.36}{-4}$; MBPP+: 105/224 to 135/224, vs.\ Dream Entropy 120/224 $p{=}0.017$, ADAS 118/224 $p{=}0.0095$, P2 102/224 $p{=}\sci{1.96}{-6}$, and DUS 82/224 $p{=}\sci{1.33}{-11}$).

\paragraph{Block-size sweep (\cref{fig:method_grounding}a,b).}
Sweeping $S{\in}\{16,32,64,128,L\}$ at $B{=}64$ (confidence inside blocks on \llada; Dream Entropy inside blocks on \dream, distinct from \cref{tab:main}'s confidence \semiar row on \dream) highlights the math-code trade-off.
\dream shifts from 57.58\% GSM8K, 0.00\% MATH-500, and 2.72\% MBPP at $S{=}16$ to 34.24\%, 12.00\%, and 44.75\% at $S{=}L$, compared with \method at 79.70\%, 32.00\%, and 48.64\%.
On \llada, $S{=}64$ nudges GSM8K to 73.64\% ($p{=}0.83$ vs.\ \method's 72.73\%), while static blocks peak at 32.30\% on MBPP ($S{=}128$) vs.\ \method's 50.97\%, and trail on MATH-500 (21.00\% vs.\ 30.00\% at $S{=}64$) and MBPP+ (72 vs.\ 104/224, $p{=}\sci{5.61}{-6}$).

\paragraph{Canvas-length sensitivity (\cref{fig:scaling_invariance}a).}
At $B{=}64$, increasing $L$ from 128 to 256 to 512 gives \method accuracies of 79.09/72.73/75.15\% on \llada and 77.58/79.70/76.67\% on \dream for the GSM8K pilot. On MBPP+, the corresponding accuracies are 50.00/49.11/46.43\% and 53.12/48.66/46.88\%.
It also keeps zero unstopped sequences on \llada GSM8K at $L{=}128$, with mean pre-stop length per pass moving from 3.31 at $L{=}256$ to 1.88 at $L{=}128$.

\begin{table*}[!t]
\centering
\scriptsize
\setlength{\tabcolsep}{3.1pt}
\begin{tabularx}{\textwidth}{@{}L rrrrr rrrrr rrr@{}}
\toprule
& \multicolumn{5}{c}{\llada-8B-Instruct ($\delta{=}0$, $N{=}550$)} & \multicolumn{5}{c}{\dream-v0-Instruct-7B ($\delta{=}1$, $N{=}550$)} & \multicolumn{3}{c}{All $2{\times}2$ ($N{=}1{,}100$)} \\
\cmidrule(lr){2-6}\cmidrule(lr){7-11}\cmidrule(l){12-14}
Decoder & MGSM-zh & CMATH & Pool & Dup. & Stut.\% & MGSM-zh & CMATH & Pool & Dup. & Stut.\% & Sol. & Pool & Avg-4 \\
\midrule
Full-Canvas ($S{=}L$)$^\dagger$ & 46.40 & 60.67 & 54.18 & 6.63 & 2.31 & 17.60 & 36.00 & 27.64 & 9.37 & 18.05 & 450 & 40.91 & 40.17 \\
Semi-AR ($S{=}32$) & 56.80 & 59.67 & 58.36 & 43.19 & 10.98 & 38.00 & 32.33 & 34.91 & 116.69 & 38.51 & 513 & 46.64 & 46.70 \\
ADAS & 53.20 & 68.67 & 61.64 & 3.81 & 1.32 & 44.00 & 56.33 & 50.73 & 9.48 & 7.56 & 618 & 56.18 & 55.55 \\
DUS & \textbf{73.20} & \textbf{73.00} & \textbf{73.09} & 4.05 & 1.31 & 58.00 & 61.33 & 59.82 & 18.64 & 7.82 & 731 & 66.45 & 66.38 \\
\textsc{Shore-Fast} ($\gamma{=}0$) & 67.20 & \underline{70.33} & 68.91 & 4.25 & 1.37 & \textbf{67.60} & \underline{68.33} & \textbf{68.00} & 14.51 & 7.33 & \textbf{753} & \textbf{68.45} & \textbf{68.37} \\
\rowcolor{shRow}
\method (ours) & \underline{68.00} & 70.00 & \underline{69.09} & 4.14 & 1.38 & \underline{66.00} & \textbf{68.67} & \underline{67.45} & 14.41 & 7.32 & \underline{751} & \underline{68.27} & \underline{68.17} \\
\bottomrule
\end{tabularx}
\caption{\textbf{Zero-tuning Chinese held-out math generalization ($L{=}256$, $B{=}64$, $6{,}600$ trajectories).} Accuracy (\%) on MGSM-zh ($N{=}250$), CMATH ($N{=}300$), and pooled sets, with mean duplicate pairs (\emph{Dup.}) and adjacent stutter (\emph{Stut.\%}). $^\dagger$Conf./\llada, Ent./\dream. \textbf{Bold}/\underline{underline}: best/2nd accuracy or solved count.}
\label{tab:chinese_heldout}
\end{table*}

\subsection{Zero-Tuning Held-Out Chinese Math Generalization}
\label{app:chinese}

To test whether \method's English-selected constants (\cref{tab:hparams}) generalize without hyperparameter tuning to an unseen language and benchmark family, we evaluate all 250 test problems of MGSM-zh \citep{shi2023language} and a 300-problem grade-stratified subset of CMATH \citep{wei2023cmath} ($50$ problems per grade across Grades 1--6 from the $1{,}098$-problem test split) under one shared zero-shot Chinese \texttt{\textbackslash boxed\{\}} prompt at $L{=}256$, $B{=}64$, and seed $1234+\text{index}$ ($6{,}600$ trajectories across six decoders and two backbones).
Scoring strips tokens at the first stop ID and compares the extracted boxed, \texttt{\#\#\#\#}-delimited, cue-prefixed, or trailing numeric expression by rational equivalence (within $10^{-6}$ tolerance) after normalizing LaTeX fractions, Chinese units, and percentages.

Pooled across all $1{,}100$ pairs (\cref{tab:chinese_heldout}), \method ($751/1{,}100$, $68.27\%$, Avg-4 $68.17\%$) and \textsc{Shore-Fast} ($753/1{,}100$, $68.45\%$, Avg-4 $68.37\%$; pairwise $+0.18$~pp, $95\%$ CI $[-1.82,+2.09]$, $p{=}0.929$, $p{\ge}0.541$ in all 4 cells) beat Full-Canvas ($40.91\%$, $+27.36$~pp $[+24.00,+30.73]$, $p{=}\sci{2.12}{-51}$), \semiar ($46.64\%$, $+21.64$~pp $[+18.45,+24.91]$, $p{=}\sci{3.67}{-37}$), and ADAS ($56.18\%$, $+12.09$~pp $[+9.18,+15.09]$, $p{=}\sci{6.53}{-15}$), while differing non-significantly from DUS overall ($66.45\%$, $+1.82$~pp $[-1.00,+4.73]$, $p{=}0.226$; \textsc{Shore-Fast} $+2.00$~pp, $p{=}0.180$). Across the $16$ primary cell contrasts (\method vs.\ 4 rivals), $13$ of $16$ raw ($p{<}0.05$), $13$ of $16$ within-model ($m{=}8$), and $11$ of $16$ global ($m{=}16$) Holm-Bonferroni tests are significant ($13$, $13$, and $12$ of $16$ for \textsc{Shore-Fast}).
On \dream ($N{=}550$), \method ($371/550$, $67.45\%$) and \textsc{Shore-Fast} ($374/550$, $68.00\%$) win all $8$ rival contrasts ($p_{\mathrm{Holm}}{\le}0.0231$ within-model): \method leads DUS by $+8.00$~pp on MGSM-zh ($66.00\%$ vs.\ $58.00\%$, $p{=}0.0151$, within-model $p_{\mathrm{Holm}}{=}0.0231$, global $p_{\mathrm{Holm}}{=}0.0605$; \textsc{Shore-Fast} $67.60\%$, $+9.60$~pp, $p{=}0.00427$, global $p_{\mathrm{Holm}}{=}0.0230$) and by $+7.33$~pp on CMATH ($68.67\%$ vs.\ $61.33\%$, $p{=}0.0115$, within-model $p_{\mathrm{Holm}}{=}0.0231$, global $p_{\mathrm{Holm}}{=}0.0576$; pooled $+7.64$~pp $[+3.64,+11.64]$, $p{=}\sci{3.23}{-4}$), leading all 4 rivals in every CMATH grade from Grade~1 ($49/50$) to Grade~6 ($23/50$ vs.\ $18/50$ DUS, $12/50$ ADAS, $11/50$ Full-Canvas, and $7/50$ \semiar).
On \llada ($N{=}550$), \method ($380/550$, $69.09\%$; $68.00\%$ MGSM-zh, $70.00\%$ CMATH) beats Full-Canvas ($54.18\%$, $+14.91$~pp, $p{=}\sci{3.03}{-10}$), \semiar ($58.36\%$, $+10.73$~pp, $p{=}\sci{1.05}{-6}$), and ADAS ($61.64\%$, $+7.45$~pp, $p{=}\sci{3.87}{-4}$; $+14.80$~pp on MGSM-zh at $p{=}\sci{3.76}{-5}$ and $+1.33$~pp on CMATH at $p{=}0.672$), while trailing DUS ($73.09\%$, $402/550$: $-5.20$~pp at $p{=}0.117$ on MGSM-zh and $-3.00$~pp at $p{=}0.281$ on CMATH; $-4.00$~pp pooled at $p{=}0.0487$, \textsc{Shore-Fast} $-4.18$~pp at $p{=}0.0380$), mirroring English \llada GSM8K where fixed striding suits short arithmetic chains.
Across all $1{,}100$ pairs per method, \method and \textsc{Shore-Fast} record $0/1{,}100$ unstopped decodes and $0/1{,}100$ post-stop content leaks, whereas Full-Canvas leaks past EOS on $70/1{,}100$ pairs ($64/550$ on \dream, truncating mean pre-stop length to $38.80$ tokens on MGSM-zh and $25.22$ on CMATH vs.\ $168.64$ and $119.72$ for \method), ADAS leaks on $13/1{,}100$, DUS leaves $7/300$ unstopped on \dream CMATH, and \semiar leaves $21/1{,}100$ unstopped, leaks on $23/1{,}100$, and inflates mean pre-stop surface-ID duplicate pairs ($79.94$ vs.\ $9.27$ \method) and pair-pooled adjacent ($d{=}1$) surface-ID stutter ($22.83\%$ vs.\ $3.80\%$).

\section{Ablations, Pathologies, and Counterfactuals}
\label{app:ablation_detail}

\Cref{tab:ablation} details the full math $2^3$ $\{H,O,R\}$ lattice, EOS-guarded controls, and pooled Shapley attributions summarized in \cref{tab:ablation_main}, while \cref{app:code_ablation,tab:code_ablation} report the corresponding code lattice.
Pairwise factorial interactions average the marginal step change across the two remaining factor settings ($I_{AB}{=}\tfrac12\sum_{C\in\{0,1\}}[\Delta_{A\mid B=1,C}{-}\Delta_{A\mid B=0,C}]$), and the three-way interaction $I_{HOR}$ equals the shift in $(O,R)$ interaction from $H{=}0$ to $H{=}1$.
Per-benchmark Shapley breakdowns confirm the backbone split summarized in \cref{tab:ablation_main,tab:ablation}: on \llada GSM8K and the 400-item MATH-500 complement, $(\phi_H,\phi_O,\phi_R)$ equal $(+3.59,+22.53,+4.49)$ and $(+4.67,+1.54,+8.04)$ with strong ordering-repulsion synergy ($I_{OR}{=}{+}13.03$ and $+10.25$), whereas on \dream they equal $(+19.70,+1.52,+6.06)$ and $(+10.92,-6.83,+12.67)$ with horizon-ordering synergy ($I_{HO}{=}{+}5.91$ and $+4.88$).

\paragraph{Pre-stop repetition metrics.}
Across the 400-item MATH-500 complement (which provides the \emph{Math Dups} column of \cref{tab:ablation_main}, whereas \emph{Code Dups} spans all 842 base code pairs in \cref{tab:code_ablation}), final pre-stop telemetry evaluates each decoded sequence up to its first stop token and distinguishes bracket-exempt same-surface-ID pairs within $|i{-}j|\le 2$ (\emph{Fin.\ Dup.}, matching \emph{Dups} in \cref{tab:ablation_main}) from adjacent ($d{=}1$) stripped-piece stutter rates. On MATH-400 final outputs, \emph{Fin.\ Dup.}\ rises from $146.2$ (linear base) and $92.0$ ($H$ only) to $405.1$ ($O$ only; $55.55\%$ stutter) and $317.2$ ($H{+}O$; $47.63\%$ stutter) on \llada, and from $379.0$ (linear base) and $142.8$ ($H$ only) to $771.8$ ($O$ only; $86.17\%$ stutter) and $324.1$ ($H{+}O$; $56.93\%$ stutter, pooling to $320.7$ in \cref{tab:ablation_main}) on \dream. Adding $R$ cuts \emph{Fin.\ Dup.}\ across matched $(H,O)$ configurations by $87.1\%$--$95.5\%$ ($95.8\%$ and $97.6\%$ from $O$ only to Full \method), reaching $10.9$ ($R$ only), $18.0$ ($O{+}R$), $8.1$ ($H{+}R$; $0.86\%$ stutter), and $17.0$ (Full; $1.80\%$ stutter) on \llada, and $33.3$ ($R$ only), $68.6$ ($O{+}R$), $18.4$ ($H{+}R$; $1.56\%$ stutter), and $18.5$ (Full; $1.93\%$ stutter, pooling to $17.8$) on \dream, compared with $23.9$ and $55.8$ \emph{Fin.\ Dup.}\ ($2.78\%$ and $7.32\%$ stutter) for \textsc{Shore-Core}. Separately, per-pass same-step duplicate counters across guided selection passes (passes 1--63 for $H{=}1$ arms exiting via the pass-64 MAP branch; passes 1--64 for $H{=}0$ corners) record $0.005$ ($2$ pairs across $400$ items; $1/400$ nonzero) on \llada and $0.025$ ($10$ pairs; $5/400$ nonzero) on \dream for Full \method (verified with $0/400$ token-ID or score discrepancies against \cref{tab:ablation}), compared with $0.00$ and $0.0325$ for $H{+}R$, $2.18$ and $6.32$ for \textsc{Shore-Core}, and $\le 0.03$ on \llada and $\le 0.08$ on \dream under single-term removals over passes 1--63.

\begin{table*}[!t]
\centering
\footnotesize
\setlength{\tabcolsep}{2.2pt}
\begin{tabularx}{\textwidth}{@{}L cccccc c ccc@{}}
\toprule
& (i) & (ii) & (iii) & (iv) & (v) & (vi) & & \multicolumn{3}{c}{Pooled math (\%)} \\
\cmidrule(lr){9-11}
Decoder & \makecell{Online $F_j$,\\single cut} & \makecell{Readout-\\aligned $A,\phi$} & \makecell{Footprint\\$\phi_j$} & \makecell{Attention-\\disc.\ conf.} & \makecell{Zero-pass\\reopening} & \makecell{Shared\\$W$} & \NFE & \llada & \dream & Pool \\
\midrule
Full-Canvas ($S{=}L$) & $\cdot$ & $\cdot$ & $\cdot$ & $\cdot$ & $\cdot$ & $\cdot$ & $B$ & 31.37 & 22.19 & 26.78 \\
Semi-AR ($S{=}32$) & $\cdot$ & $\cdot$ & $\cdot$ & $\cdot$ & $\cdot$ & $\cdot$ & $B$ & 40.27 & 29.18 & 34.73 \\
UNCODE & static prior & $\cdot$ & $\cdot$ & $\cdot$ & $\cdot$ & $\cdot$ & $B$ & 34.11 & 27.40 & 30.75 \\
DUS & $\cdot$ & $\cdot$ & $\cdot$ & $\cdot$ & $\cdot$ & \makecell{coarse-\\to-fine} & $B$ & 47.53 & 37.81 & 42.67 \\
P2 & $\cdot$ & $\cdot$ & $\cdot$ & $\cdot$ & conf.\ remask & $\cdot$ & $B$ & 37.40 & 25.62 & 31.51 \\
ReMDM & $\cdot$ & $\cdot$ & $\cdot$ & $\cdot$ & sched.\ remask & $\cdot$ & $B$ & 40.00 & 25.48 & 32.74 \\
ADAS & $\cdot$ & $\cdot$ & $\cdot$ & \checkmark & $\cdot$ & $\cdot$ & $B$ & 37.40 & 36.44 & 36.92 \\
ADAS${+}H$$^{\circ}$ & \checkmark & $\cdot$ & $\cdot$ & \checkmark & \checkmark & $\tau$ only & $B$ & 36.16 & 51.10 & 43.63 \\
\midrule
\textsc{Shore-Core}$^{\circ}$ & \checkmark & \checkmark & \checkmark & $\cdot$ & $\cdot$ & \checkmark & $B$ & 48.63 & 49.32 & 48.97 \\
\textsc{Shore-Fast} ($\gamma{=}0$)$^{\circ}$ & \checkmark & \checkmark & \checkmark & $\cdot$ & \checkmark & \checkmark & $B$ & \textbf{49.73} & \textbf{50.96} & \textbf{50.34} \\
\rowcolor{shRow}
Full \method & \checkmark & \checkmark & \checkmark & \checkmark & \checkmark & \checkmark & $B$ & 49.59 & 50.41 & 50.00 \\
\bottomrule
\end{tabularx}
\caption{\textbf{Design comparison at exactly $B$ forward calls (no shadow passes).} (i)~Online stop CDF $F_j$, single-cut invariant. (ii)~Attention and footprints read at readout $j{-}\delta$; every decoder shifts \dream's logits. (vi)~One scale $W$ sets $\tau,\ell,w$. Pooled math: matched 1,460-pair split of \cref{tab:ablation}; $^{\circ}$dedicated runs, other rows archived primary predictions.}
\label{tab:prior_comparison}
\end{table*}

\begin{table*}[!t]
\centering
\footnotesize
\setlength{\tabcolsep}{4.2pt}
\begin{tabularx}{\textwidth}{@{}L ccc cccc c r@{}}
\toprule
& & & & \multicolumn{2}{c}{\llada} & \multicolumn{2}{c}{\dream} & & \\
\cmidrule(lr){5-6}\cmidrule(lr){7-8}
Variant ($B{=}64$) & $H$ & $O$ & $R$ & GSM8K & MATH & GSM8K & MATH & Pooled & $\Delta$ vs.\ Full [95\% CI] \\
\midrule
\multicolumn{10}{@{}l}{\emph{Part A: Complete $2^3$ factorial lattice over horizon pacing ($H$), ordering ($O$), and repulsion ($R$)}} \\
Linear base & $\cdot$ & $\cdot$ & $\cdot$ & 44.55 & 14.25 & 53.03 & 9.00 & 28.42 & $-21.58$ {\scriptsize$[-24.25,-18.90]$} \\
$O$ only & $\cdot$ & $\checkmark$ & $\cdot$ & 60.30 & 10.00 & 50.91 & 1.50 & 28.29 & $-21.71$ {\scriptsize$[-24.32,-19.11]$} \\
$R$ only & $\cdot$ & $\cdot$ & $\checkmark$ & 43.94 & 19.50 & 61.21 & 23.25 & 35.48 & $-14.52$ {\scriptsize$[-17.12,-11.92]$} \\
$H$ only & $\checkmark$ & $\cdot$ & $\cdot$ & 49.70 & 21.00 & 72.73 & 18.00 & 38.36 & $-11.64$ {\scriptsize$[-14.18,-9.11]$} \\
$O{+}R$ (w/o $H$) & $\cdot$ & $\checkmark$ & $\checkmark$ & 73.94 & 26.75 & 60.30 & 11.50 & 40.82 & $-9.18$ {\scriptsize$[-11.85,-6.58]$} \\
$H{+}O$ (w/o $R$) & $\checkmark$ & $\checkmark$ & $\cdot$ & 66.36 & 18.50 & 76.06 & 13.25 & 40.89 & $-9.11$ {\scriptsize$[-11.58,-6.64]$} \\
$H{+}R$ (w/o $O$) & $\checkmark$ & $\cdot$ & $\checkmark$ & 46.67 & 22.00 & 74.85 & \textbf{30.50} & 41.85 & $-8.15$ {\scriptsize$[-10.82,-5.55]$} \\
\rowcolor{shRow}
Full \method & $\checkmark$ & $\checkmark$ & $\checkmark$ & \textbf{75.15} & \textbf{28.50} & \textbf{80.30} & 25.75 & \textbf{50.00} & ref. \\
\midrule
\multicolumn{10}{@{}l}{\emph{Part B: EOS-guarded and semi-AR controls on the matched 1,460-pair split}} \\
Mask-Predict + EOS & $\cdot$ & $\cdot$ & $\cdot$ & 50.91 & 20.00 & 55.76 & 13.50 & 33.29 & $-16.71$ {\scriptsize$[-19.38,-14.04]$} \\
\semiar (32-slot) & $\cdot$ & $\cdot$ & $\cdot$ & 70.00 & 15.75 & 61.82 & 2.25 & 34.73 & $-15.27$ {\scriptsize$[-17.95,-12.74]$} \\
\semiar + EOS & $\cdot$ & $\cdot$ & $\cdot$ & 67.27 & 13.50 & 61.21 & 1.75 & 33.22 & $-16.78$ {\scriptsize$[-19.38,-14.25]$} \\
\midrule
\multicolumn{10}{@{}l}{\emph{Part C: Exact pooled Shapley attribution ($+21.58$ pp total gain; 10,000-draw bootstrap [95\% CI])}} \\
\multicolumn{10}{@{}p{\textwidth}@{}}{\raggedright Grand pooled (1,460): $\phi_H{=}{+}9.53\,[8.14,10.91]$ (44.2\%), $\phi_R{=}{+}8.06\,[6.66,9.45]$ (37.4\%), $\phi_O{=}{+}3.98\,[2.48,5.50]$ (18.5\%), $I_{OR}{=}{+}5.55\,[3.29,7.88]$, $I_{HO}{=}{+}2.74\,[0.45,5.03]$, $I_{HR}{=}{-}3.49\,[-6.03,-0.99]$, $I_{HOR}{=}{+}0.14\,[-4.32,4.66]$. Per-model pooled (730): \llada $\phi_H{=}{+}4.18$, $\phi_O{=}{+}11.03$, $\phi_R{=}{+}6.44$, $I_{OR}{=}{+}11.51$; \dream $\phi_H{=}{+}14.89$, $\phi_O{=}{-}3.06$, $\phi_R{=}{+}9.68$, $I_{HO}{=}{+}5.34$.} \\
\bottomrule
\end{tabularx}
\caption{\textbf{Full $2^3$ factorial ablation over $\{H, O, R\}$ and EOS-guarded controls ($B{=}64$, 1,460 pairs).} Uses 330 sampled non-pilot GSM8K items ($L{=}256$) and 400 MATH-500 complement items ($L{=}512$) per backbone. $H$: horizon pacing, release, and revision; $O$: wavefront, certainty escape, and front attraction; $R$: aligned footprints, kernel, attention, and stutter filter. Every listed 95\% bootstrap CI excludes zero.}
\label{tab:ablation}
\end{table*}

\begin{figure}[!t]
\centering
\includegraphics[width=\columnwidth]{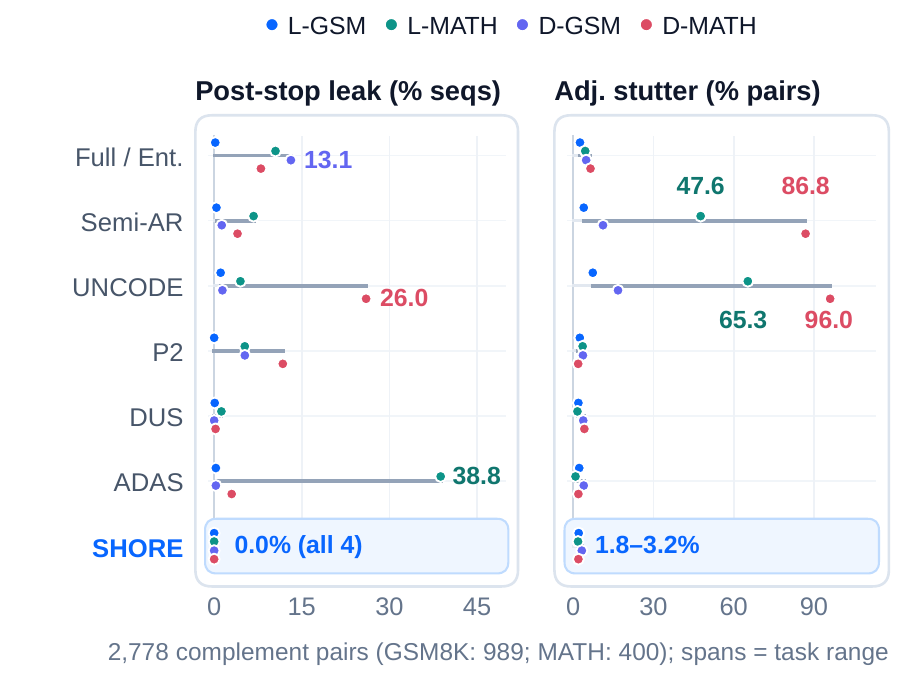}
\caption{\textbf{Complement pathologies ($B{=}64$).} Post-stop leak (\% of sequences, left) and adjacent pre-stop pair stutter (\% of pairs, right) across seven decoders.}
\label{fig:app_trace_pathologies}
\end{figure}

\begin{figure*}[!t]
\centering
\includegraphics[width=\textwidth]{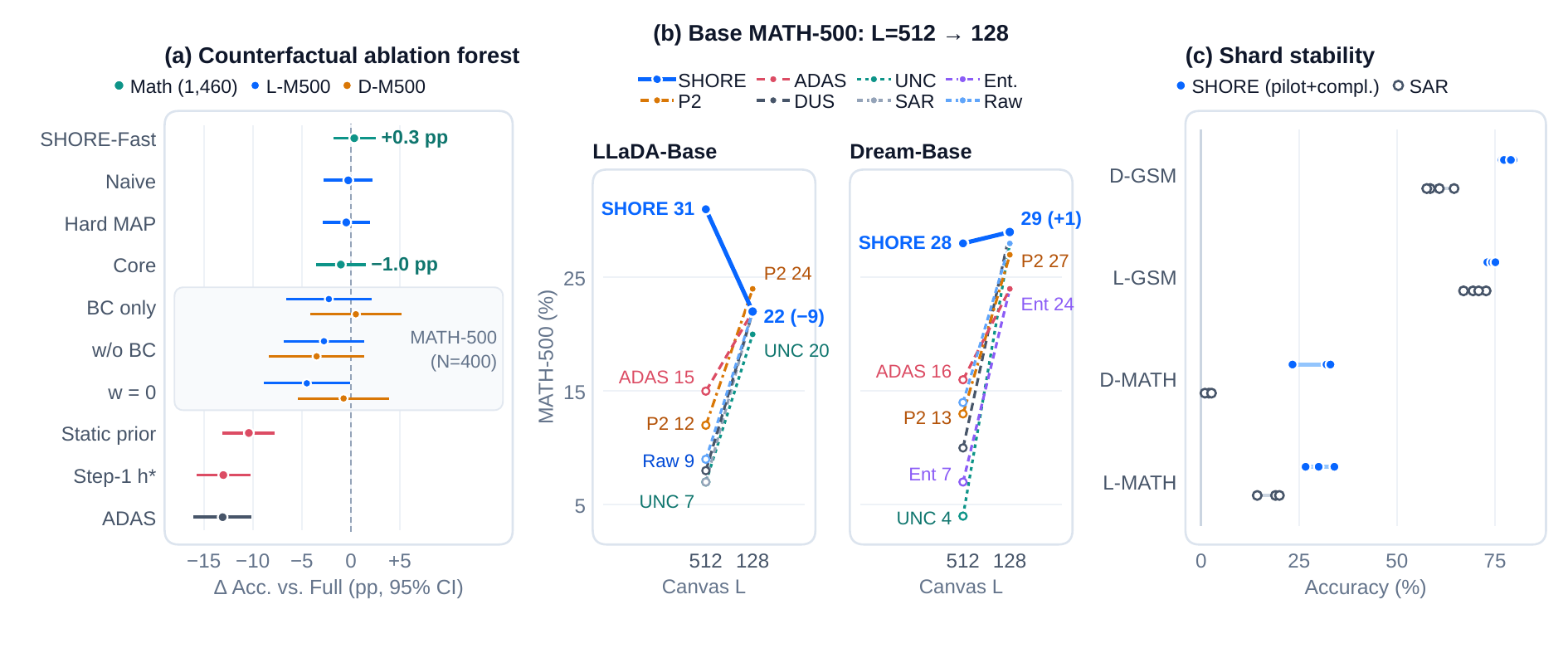}
\caption{\textbf{Counterfactuals, base models, and shard stability.} \textbf{(a)}~Math ablation (all-math $n{=}1{,}460$; MATH-500 $N{=}400$). \textbf{(b)}~Base MATH-500 ($N{=}100$) across $L{=}512{\to}128$. \textbf{(c)}~Shard stability (\cref{app:coverage}).}
\label{fig:app_counterfactual_base}
\end{figure*}

\paragraph{Trace pathologies (\cref{fig:app_trace_pathologies}).}
Computed from logged output token IDs across all 2,778 complement pairs ($B{=}64$), \method maintains 0.00\% post-stop leakage and zero empty pre-stop sequences across all four cells (median pre-stop lengths 254/510 on \llada and 109/372 on \dream), while keeping adjacent pre-stop stutter near 2--3\% (\cref{fig:app_trace_pathologies}).
By contrast, open-canvas Dream Entropy produces 113 empty GSM8K decodes (median length 47.0/47.5 on GSM8K/MATH-500) alongside double-digit post-stop leakage, ADAS leaks heavily on \llada MATH-500, and P2 yields 101/97 empty decodes on \dream GSM8K/MATH-500 (median 41.0/4.0).
Rigid-block decoders exhibit severe repetition on MATH-400: Semi-AR reaches 47.62\% stutter (66,877/140,447 pairs) on \llada and 86.83\% (154,339/177,747 pairs) on \dream, while UNCODE rises even higher (\cref{fig:app_trace_pathologies}).

\paragraph{Component counterfactuals (\cref{fig:app_counterfactual_base}a).}
Each counterfactual varies one mechanism or module bundle relative to Full \method while keeping all frozen constants fixed: \emph{EOS guard} subtracts $10^6$ from stop-top-1 scores under the comparator's own pacing and ordering; \textsc{Shore-Core} keeps only online $F_j$ (no release, revision, or deadline floor), wavefront ranking over $\Dpool$ ($\omega{=}1{-}1/k_s$, $\alpha{=}0$), and $\BC(\phi_i,\phi_j)$ ($\kappa_\delta{=}0$, $\gamma{=}0$, no stutter filter); \emph{Hard MAP} replaces soft $F_j$ with $\ind[j{\ge}\hat h]$ from \cref{eq:open}; \emph{Naive} fixes a hard cut at the first stop-top-1 slot beyond committed content; \emph{Static prior} substitutes the pilot empirical stop-position prior $\pi_{\mathrm{prior}}(h)$ inside \cref{eq:open}; and \emph{Step-1 hindsight} freezes $\ind[j{\ge}h^\star]$ using Full's final cut $h^\star$ from pass~1.
Across the 1,460-pair math ablation and 448-pair MBPP+ suites ($B{=}64$; \cref{fig:app_counterfactual_base}a), \textsc{Shore-Core} trails Full \method by $-1.03$~pp on pooled math and $-2.01$~pp on MBPP+, while Full \method's remaining macro/micro bundle (entropy pacing, dual padding and deadline floor, reopening, front attraction/escape, distance kernel, attention, and stutter filter) adds $+5.15$~pp on \dream GSM8K ($75.15\%{\to}80.30\%$), $+6.23$~pp on \llada MBPP ($44.75\%{\to}50.97\%$, $p{=}0.014$; MBPP+ $42.41\%{\to}46.43\%$, $p{=}0.108$), $+1.56$~pp on \dream MBPP ($47.08\%{\to}48.64\%$, $p{=}0.684$), and $+2.12$~pp on \llada GSM8K ($73.03\%{\to}75.15\%$), at zero extra passes and $7.1$--$11.6\%$ per-suite uncached decode latency overhead over uncached \semiar (64-item panels: $9.32{\to}10.12$\,s \llada\ and $8.21{\to}9.06$\,s \dream\ pooled; \cref{fig:app_kv_systems}b).
Replacing online $F_j$ with static $h_{\mathrm{prior}}$ or step-1 $h^\star$ drops pooled math sharply ($-10.41$~pp and $-13.01$~pp), whereas Hard MAP ($-0.48$~pp) and Naive ($-0.27$~pp) track Full closely.
Leave-one-out removal of $\BC$ ($-2.75$~pp \llada, $-3.50$~pp \dream on MATH-400; $p{\ge}0.11$) or shrinking $w{=}0$ ($p{=}0.054$ \llada, $0.83$ \dream) appears modest because remaining repulsion guards mask single removals, whereas adding $\BC$ alone onto $H{+}O$ recovers $+10.38$~pp pooled ($p{=}\sci{2.04}{-10}$; \cref{app:subterm_dissection,tab:subterm_dissection}). Across the complete $2{\times}3$ grid ($N{=}1{,}974$ pairs; $1{,}460$ math: $50.34\%$ vs.\ $50.00\%$, $+0.34$~pp), \textsc{Shore-Fast} ($\gamma{=}0$, core repulsion without attention) matches Full \method overall ($50.71\%$ vs.\ $49.95\%$, $+0.76$~pp, $p{=}0.383$) while lifting \dream MBPP ($52.92\%$ vs.\ $48.64\%$, $+4.28$~pp, $p{=}0.013$) and pooled MBPP+ ($48.66\%$ vs.\ $46.65\%$, $+2.01$~pp, $p{=}0.0490$; $+4.46$~pp on \dream, $p{=}0.00635$), whereas dropping the full repulsion bundle ($H{+}O$) lowers pooled math by $-9.11$~pp while reaching $49.81\%$ and $52.92\%$ on base MBPP ($+2.23$~pp on MBPP+).
Grafting \method's horizon onto ADAS lifts pooled math by $+6.71$~pp ($+19.39$~pp \dream GSM8K to 72.42\%, $p{=}\sci{1.32}{-9}$; $+10.75$~pp \dream MATH-400 to 33.50\%, surpassing Full \method at $p{=}0.0042$) and pooled MBPP+ by $+11.38$~pp ($p{\le}0.033$), while leaving both \llada math contrasts non-significant ($p{\ge}0.148$).

\subsection{Repulsion Sub-Terms, \textsc{Shore-Fast}, and Ordering Mechanism}
\label{app:subterm_dissection}

To separate individual sub-terms from redundant guard masking and explain \dream's MATH-500 ordering split, we evaluate 20 cells (7,860 trajectories, paired with 36 reference cells; \cref{tab:subterm_dissection}) using frozen \cref{tab:hparams} constants and read-only trajectory/pass-1 entropy telemetry verified at 0/400 token-ID and correctness mismatches between the $O{=}0$ parity probe (Part~C) and $H{+}R$ on both \llada ($22.00\%$) and \dream ($30.50\%$). \emph{Dups$^\ast$} in \cref{tab:subterm_main} and \emph{Dup.$^{\ast}$} in \cref{tab:subterm_dissection} (Part~A) count all pre-stop same-surface-ID pairs within distance $\le 2$ including bracket-only tokens ($328.2$ on \llada and $325.7$ on \dream at $H{+}O$, pooling to $327.0$ in \cref{tab:subterm_main}), whereas \emph{Dups} in \cref{tab:ablation_main} (\emph{Fin.\ Dup.}\ in \cref{app:ablation_detail}) excludes pure bracket tokens ($317.2$ and $324.1$, pooling to $320.7$).

\begin{table*}[!t]
\centering
\scriptsize
\renewcommand{\arraystretch}{0.95}
\setlength{\tabcolsep}{3.0pt}
\begin{tabularx}{\textwidth}{@{}L rrr c c c c@{}}
\toprule
\multicolumn{8}{@{}l}{\emph{Part A: Additive \& leave-one-out repulsion sub-terms on MATH-400 ($N{=}400$/backbone, $N{=}800$ pooled)}} \\
Variant ($B{=}64$, $L{=}512$) & \llada & \dream & Pool & $\Delta$ vs.\ $H{+}O$ [95\% CI] & $p_{\mathrm{McN}}$ & Dup.$^{\ast}$ (L / D) & Stutter (L / D, \%) \\
\midrule
No repulsion ($H{+}O$, $R{=}0$) & 18.50 & 13.25 & 15.88 & ref. & $\cdot$ & $328.2$ / $325.7$ & $47.63$ / $56.93$ \\
$+$ Stutter filter only & 23.75 & 18.25 & 21.00 & $+5.12$ $[+2.62,+7.75]$ & $\sci{1.44}{-4}$ & $39.2$ / $75.3$ & $8.36$ / $12.92$ \\
$+$ Attention $\gamma\bar{A}$ only & 25.00 & 21.00 & 23.00 & $+7.12$ $[+4.12,+10.12]$ & $\sci{4.70}{-6}$ & $66.0$ / $68.7$ & $7.35$ / $8.68$ \\
$+$ Local kernel $\kappa_\delta$ only & 26.00 & 21.50 & 23.75 & $+7.88$ $[+4.88,+10.88]$ & $\sci{3.09}{-7}$ & $23.7$ / $39.3$ & $3.10$ / $4.58$ \\
$+$ Aligned $\BC(\phi_i,\phi_j)$ only & 26.25 & 26.25 & 26.25 & $+10.38$ $[+7.25,+13.50]$ & $\sci{2.04}{-10}$ & $15.6$ / $38.3$ & $1.92$ / $4.64$ \\
$+$ $\BC + \kappa_\delta$ (no stutter/attn) & 27.75 & \textbf{29.00} & \textbf{28.38} & $+12.50$ $[+9.38,+15.62]$ & $\sci{7.08}{-15}$ & $15.2$ / $26.8$ & $1.75$ / $3.10$ \\
Full w/o $\BC$ (leave-one-out) & 25.75 & 22.25 & 24.00 & $+8.12$ $[+5.25,+11.12]$ & $\sci{1.51}{-7}$ & $18.1$ / $28.4$ & $2.62$ / $3.14$ \\
\textsc{Shore-Fast} ($\gamma{=}0$, w/o attn) & 28.25 & 27.50 & 27.88 & $+12.00$ $[+9.00,+15.12]$ & $\sci{9.48}{-14}$ & $12.2$ / $17.8$ & $1.34$ / $1.92$ \\
\rowcolor{shRow}
Full \method & \textbf{28.50} & 25.75 & 27.12 & $+11.25$ $[+8.12,+14.38]$ & $\sci{3.63}{-12}$ & $17.0$ / $18.6$ & $1.80$ / $1.93$ \\
\bottomrule
\end{tabularx}

\smallskip
\begin{tabularx}{\textwidth}{@{}L r rr c c@{}}
\toprule
\multicolumn{6}{@{}l}{\emph{Part B: Complete symmetric $2{\times}3$ \textup{\textsc{Shore-Fast}} ($\gamma{=}0$) vs.\ Full \textup{\method} ($B{=}64$)}} \\
Cell / Pool & $N$ & Fast (\%) & Full (\%) & $\Delta$ Acc.\ [95\% CI or disc.] & $p_{\mathrm{McN}}$ \\
\midrule
\llada\ GSM8K ($L{=}256$) & 330 & 75.76 & 75.15 & $+0.61$ $[-3.64,+5.15]$ & 0.8939 \\
\llada\ MATH-500 ($L{=}512$) & 400 & 28.25 & 28.50 & $-0.25$ $[-4.50,+4.00]$ & 1.0000 \\
\llada\ MBPP ($L{=}512$) & 257 & 50.58 & 50.97 & $-0.39$ $[-1.95,+1.17]$ & 1.0000 \\
\dream\ GSM8K ($L{=}256$) & 330 & 79.39 & 80.30 & $-0.91$ $[-3.64,+1.52]$ & 0.6476 \\
\dream\ MATH-500 ($L{=}512$) & 400 & 27.50 & 25.75 & $+1.75$ $[-2.75,+6.25]$ & 0.5104 \\
\dream\ MBPP ($L{=}512$) & 257 & 52.92 & 48.64 & $+4.28$ $[+1.17,+7.39]$ & 0.0127 \\
\midrule
\llada\ MBPP+ ($L{=}512$) & 224 & 45.98 & 46.43 & $-0.45$ {\scriptsize(2 vs.\ 3 disc.)} & 1.0000 \\
\dream\ MBPP+ ($L{=}512$) & 224 & 51.34 & 46.88 & $+4.46$ {\scriptsize(11 vs.\ 1 disc.)} & 0.00635 \\
Pooled MBPP+ & 448 & 48.66 & 46.65 & $+2.01$ {\scriptsize(13 vs.\ 4 disc.)} & 0.0490 \\
\midrule
Pooled \llada & 987 & 49.95 & 49.95 & $+0.00$ $[-2.33,+2.33]$ & 1.0000 \\
Pooled \dream & 987 & 51.47 & 49.95 & $+1.52$ $[-0.61,+3.65]$ & 0.1992 \\
\rowcolor{shRow}
All $2{\times}3$ & 1,974 & 50.71 & 49.95 & $+0.76$ $[-0.81,+2.33]$ & 0.3825 \\
\bottomrule
\end{tabularx}

\smallskip
\setlength{\tabcolsep}{2.2pt}
\begin{tabularx}{\textwidth}{@{}L c c c c c c c@{}}
\toprule
\multicolumn{8}{@{}l}{\emph{Part C: Ordering ($O$) sub-terms \& native monotonicity on MATH-400 ($N{=}400$/backbone; $H{=}1$, $R{=}1$)}} \\
Ordering Variant & Acc.\ (L / D) & $\Delta$ Full (L / D) & $p_{\mathrm{McN}}$ (L / D) & $\rho_{\mathrm{commit}}$ (L / D) & Early Pos & $\rho_{H_1,\mathrm{pos}}$ (L / D) & Mean Len \\
\midrule
$O{=}0$ ($H{+}R$ parity probe) & $22.00$ / $30.50$ & $-6.50$ / $+4.75$ & $0.00544$ / $0.0614$ & $+0.216$ / $+0.496$ & $0.415$ / $0.300$ & $-0.296$ / $-0.537$ & $470.9$ / $389.8$ \\
w/o Wavefront (escape on, $\alpha$ on) & $21.50$ / $\mathbf{31.00}$ & $-7.00$ / $+5.25$ & $0.00176$ / $0.0375$ & $+0.232$ / $+0.572$ & $0.409$ / $0.282$ & $-0.299$ / $-0.519$ & $471.1$ / $384.6$ \\
w/o Front bonus (wavefront on, $\alpha{=}0$) & $25.50$ / $25.75$ & $-3.00$ / $+0.00$ & $0.2185$ / $1.0000$ & $+0.994$ / $+0.993$ & $0.123$ / $0.123$ & $-0.283$ / $-0.425$ & $464.6$ / $352.8$ \\
w/o Escape (wavefront on, escape off) & $\mathbf{28.75}$ / $26.25$ & $+0.25$ / $+0.50$ & $1.0000$ / $0.5000$ & $+0.995$ / $+0.994$ & $0.123$ / $0.121$ & $-0.271$ / $-0.440$ & $463.3$ / $356.4$ \\
\bottomrule
\end{tabularx}
\caption{\textbf{Repulsion sub-term attribution, $2{\times}3$ \textsc{Shore-Fast}, and ordering telemetry ($B{=}64$).} \emph{Part A:} Single additions onto $H{+}O$; $\BC(\phi_i,\phi_j)$ gives the largest gain ($+10.38$~pp; L/D: \llada/\dream); Dup.$^{\ast}$: pre-stop duplicate pairs including bracket-only tokens (\cref{tab:subterm_main}). \emph{Part B:} $\gamma{=}0$ differs non-significantly from Full over $1{,}974$ pairs; MBPP+ $+2.01$~pp ($N{=}448$). \emph{Part C:} Pre-stop $\rho_{\mathrm{commit}}$ and pass-1 $\rho_{H_1,\mathrm{pos}}$ explain \llada\ vs.\ \dream. Bold: best accuracy per column (A, C); $p_{\mathrm{McN}}$ unadjusted.}
\label{tab:subterm_dissection}
\end{table*}

\paragraph{Findings across Parts A--C (\cref{tab:subterm_dissection}).}
In Part~A, adding each repulsion sub-term individually onto $H{+}O$ shows that aligned Bhattacharyya overlap $\BC(\phi_i,\phi_j)$ delivers the largest standalone accuracy gain ($+10.38$~pp pooled, $+7.75$~pp \llada, $+13.00$~pp \dream; cutting Dup.$^{\ast}$ from $328.2$/$325.7$ to $15.6$/$38.3$), ahead of $\kappa_\delta$ ($+7.88$~pp), $\gamma\bar{A}$ ($+7.12$~pp), and lexical stutter filtering ($+5.12$~pp, weakest alone at $8.36\%$/$12.92\%$ stutter). Paired exact McNemar tests between single-term arms ($N{=}800$) separate $\BC$ only from stutter filtering ($+5.25$~pp, $p{=}0.001$), whereas its leads over $\kappa_\delta$ ($+2.50$~pp, $p{=}0.135$; $+0.25$~pp on \llada, $p{=}1.00$) and $\gamma\bar{A}$ ($+3.25$~pp, $p{=}0.055$) are not significant. Combining $\BC{+}\kappa_\delta$ reaches $28.38\%$ pooled ($+12.50$~pp over $H{+}O$, $+1.25$~pp vs.\ Full, $p{=}0.4565$), while leave-one-out Full w/o $\BC$ drops $-3.12$~pp vs.\ Full ($p{=}0.0567$).
In Part~B, completing \textsc{Shore-Fast} ($\gamma{=}0$) on non-pilot GSM8K ($N{=}330$/backbone) closes the symmetric $2{\times}3$ comparison ($N{=}1{,}974$): $\gamma{=}0$ shows no statistically significant overall difference across the $1{,}974$-pair grid ($+0.00$~pp \llada, $+1.52$~pp \dream, $+0.76$~pp pooled, $[-0.81,+2.33]$, $p{=}0.3825$; mean Dup.$^{\ast}$ shift $-1.22$) while lifting \dream MBPP by $+4.28$~pp ($p{=}0.0127$) and pooled MBPP+ from $46.65\%$ to $48.66\%$ ($+2.01$~pp, $p{=}0.0490$; $+4.46$~pp on \dream, $p{=}0.00635$), confirming that core logit-space repulsion carries \method's gains without attention extraction (dedicated latency benchmarks skipping last-layer attention output appear in \cref{app:kv,tab:kv_app}).
In Part~C, pre-stop commit-position Spearman $\rho_{\mathrm{commit}}$ reaches $+0.994$/$+0.993$ under wavefront-clamped \emph{w/o Front bonus} ($\alpha{=}0$; \emph{w/o Escape}: $+0.995$/$+0.994$) versus $+0.232$/$+0.572$ under unclamped \emph{w/o Wavefront} ($\alpha$ on), two arms differing in both clamping and $\alpha$ (early passes 1--16 mean normalized position $0.123$/$0.123$ vs.\ $0.409$/$0.282$; late passes 17--63 $0.614$/$0.613$ vs.\ $0.528$/$0.561$). Because bidirectionally pretrained \llada has weak native left-to-right monotonicity ($\rho_{\mathrm{commit}}{=}{+}0.216$, $\rho_{H_1,\mathrm{pos}}{=}{-}0.296$ at $O{=}0$), removing the wavefront drops MATH-400 by $-7.00$~pp ($p{=}0.00176$; enabling wavefront with escape off gains $+6.75$~pp over $H{+}R$, $p{=}0.00404$). Autoregressively initialized shifted-readout \dream exhibits $2.3{\times}$ higher native monotonicity ($\rho_{\mathrm{commit}}{=}{+}0.496$ and sharper pass-1 prefix certainty $\rho_{H_1,\mathrm{pos}}{=}{-}0.537$ at $O{=}0$), letting unconstrained certainty escape (\emph{w/o Wavefront}: $31.00\%$, $+5.25$~pp vs.\ Full, $p{=}0.0375$; mean pre-stop length $384.6$ vs.\ $356.8$ for Full) lock downstream algebraic anchors early on $L{=}512$ MATH-400 while wavefront clamping (\emph{w/o Front bonus}) drops $-4.75$~pp vs.\ $H{+}R$ ($p{=}0.0422$).

\subsection{Code Lattice Ablation}
\label{app:code_ablation}

\begin{table*}[tp]
\centering
\scriptsize
\renewcommand{\arraystretch}{0.91}
\setlength{\tabcolsep}{1.5pt}
\begin{tabularx}{\textwidth}{@{}L rrrr rrrr rr rr rr@{}}
\toprule
& \multicolumn{4}{c}{\llada} & \multicolumn{4}{c}{\dream} & \multicolumn{2}{c}{Pooled base ($N{=}842$)} & \multicolumn{2}{c}{Pooled EvalPlus ($N{=}776$)} & \multicolumn{2}{c}{Pre-stop dup.} \\
\cmidrule(lr){2-5}\cmidrule(lr){6-9}\cmidrule(lr){10-11}\cmidrule(lr){12-13}\cmidrule(l){14-15}
Corner & MBPP & MBPP+ & HE & HE+ & MBPP & MBPP+ & HE & HE+ & Acc. & $\Delta$ vs.\ Full & Acc. & $\Delta$ vs.\ Full & Fin.\ Dup. & Stut.\% \\
\midrule
\multicolumn{15}{@{}l}{\emph{$H{=}0$ corners (every cell trails Full at exact McNemar $p{<}0.05$)}} \\
Linear base & 22.96 & 23.66 & 6.71 & 5.49 & 5.45 & 5.36 & 4.27 & 4.27 & 10.81 & $-36.94$\,{\tiny$[-40.74,-33.02]$} & 10.44 & $-34.28$\,{\tiny$[-38.14,-30.41]$} & 316.59 & 65.45 \\
$O$ only & 21.79 & 22.32 & 7.32 & 6.10 & 5.45 & 5.36 & 5.49 & 5.49 & 10.81 & $-36.94$\,{\tiny$[-40.62,-33.25]$} & 10.44 & $-34.28$\,{\tiny$[-38.14,-30.41]$} & 347.43 & 72.30 \\
$R$ only & 24.90 & 22.77 & 10.98 & 9.76 & 13.62 & 12.50 & 6.71 & 6.10 & 15.20 & $-32.54$\,{\tiny$[-36.58,-28.50]$} & 13.53 & $-31.19$\,{\tiny$[-35.31,-27.06]$} & 23.81 & 7.11 \\
$O{+}R$ & 17.51 & 15.62 & 9.76 & 8.54 & 6.61 & 5.80 & 4.27 & 3.66 & 10.10 & $-37.65$\,{\tiny$[-41.57,-33.73]$} & 8.76 & $-35.95$\,{\tiny$[-40.08,-31.96]$} & 29.46 & 8.21 \\
\midrule
\multicolumn{15}{@{}l}{\emph{$H{=}1$ corners (no cell differs from Full at $p{<}0.05$; smallest $p{=}0.096$)}} \\
$H$ only & 50.58 & 47.32 & 39.63 & 37.20 & 53.70 & 50.45 & 49.39 & 45.12 & \textbf{49.17} & $+1.43$\,{\tiny$[-1.07,+4.04]$} & \textbf{45.62} & $+0.90$\,{\tiny$[-1.42,+3.35]$} & 9.41 & 6.46 \\
$H{+}O$ & 49.81 & 46.43 & 37.20 & 34.76 & 52.92 & 51.34 & 47.56 & 43.29 & 47.86 & $+0.12$\,{\tiny$[-2.26,+2.49]$} & 44.72 & $+0.00$\,{\tiny$[-2.32,+2.45]$} & 12.13 & 8.81 \\
$H{+}R$ & 49.81 & 48.66 & 36.59 & 35.37 & 49.81 & 47.32 & 48.17 & 44.51 & 46.91 & $-0.83$\,{\tiny$[-3.21,+1.54]$} & 44.59 & $-0.13$\,{\tiny$[-2.45,+2.19]$} & 2.14 & 0.92 \\
\rowcolor{shRow} Full \method & 50.97 & 46.43 & 37.80 & 35.98 & 48.64 & 46.88 & 51.22 & 48.17 & 47.74 & ref. & 44.72 & ref. & \textbf{2.05} & \textbf{0.91} \\
\bottomrule
\end{tabularx}

\medskip
\setlength{\tabcolsep}{1.5pt}
\begin{tabularx}{\textwidth}{@{}L rrrrrrrr@{}}
\toprule
Scope (pairs) & $\Delta_{\mathrm{Lin.}\to\mathrm{Full}}$ & $\phi_H$ & $\phi_O$ & $\phi_R$ & $I_{HO}$ & $I_{HR}$ & $I_{OR}$ & $I_{HOR}$ \\
\midrule
\llada base ($421$) & $+29.22$ & $+29.33$ & $-0.83$ & $+0.71$ & $+2.61$ & $-0.95$ & $-0.95$ & $+7.13$ \\
 & {\tiny$[24.70,33.73]$} & {\tiny$[25.49,33.18]$} & {\tiny$[-2.14,0.44]$} & {\tiny$[-1.46,2.81]$} & {\tiny$[0.12,5.23]$} & {\tiny$[-4.75,3.09]$} & {\tiny$[-3.09,1.19]$} & {\tiny$[2.38,11.88]$} \\
\llada EvalPlus ($388$) & $+26.03$ & $+27.45$ & $-1.55$ & $+0.13$ & $+1.29$ & $+1.03$ & $-1.80$ & $+4.64$ \\
 & {\tiny$[21.39,30.67]$} & {\tiny$[23.50,31.49]$} & {\tiny$[-2.79,-0.34]$} & {\tiny$[-2.02,2.28]$} & {\tiny$[-1.03,3.61]$} & {\tiny$[-2.96,5.03]$} & {\tiny$[-3.87,0.39]$} & {\tiny$[0.26,9.28]$} \\
\dream base ($421$) & $+44.66$ & $+44.26$ & $-0.75$ & $+1.15$ & $+2.02$ & $-5.11$ & $-2.02$ & $+7.36$ \\
 & {\tiny$[39.67,49.64]$} & {\tiny$[40.22,48.26]$} & {\tiny$[-2.41,0.91]$} & {\tiny$[-0.91,3.21]$} & {\tiny$[-0.95,4.99]$} & {\tiny$[-9.50,-0.83]$} & {\tiny$[-4.99,0.83]$} & {\tiny$[1.43,13.06]$} \\
\dream EvalPlus ($388$) & $+42.53$ & $+41.75$ & $-0.26$ & $+1.03$ & $+2.71$ & $-3.48$ & $-1.93$ & $+6.96$ \\
 & {\tiny$[37.37,47.42]$} & {\tiny$[37.59,45.92]$} & {\tiny$[-1.89,1.37]$} & {\tiny$[-1.12,3.14]$} & {\tiny$[-0.26,5.67]$} & {\tiny$[-7.86,0.90]$} & {\tiny$[-4.90,1.03]$} & {\tiny$[1.29,12.63]$} \\
Pooled base ($842$) & $+36.94$ & $+36.80$ & $-0.79$ & $+0.93$ & $+2.32$ & $-3.03$ & $-1.48$ & $+7.24$ \\
 & {\tiny$[33.02,40.74]$} & {\tiny$[33.51,39.98]$} & {\tiny$[-1.88,0.26]$} & {\tiny$[-0.61,2.41]$} & {\tiny$[0.36,4.22]$} & {\tiny$[-6.12,0.06]$} & {\tiny$[-3.27,0.30]$} & {\tiny$[3.56,10.93]$} \\
Pooled EvalPlus ($776$) & $+34.28$ & $+34.60$ & $-0.90$ & $+0.58$ & $+2.00$ & $-1.22$ & $-1.87$ & $+5.80$ \\
 & {\tiny$[30.41,38.14]$} & {\tiny$[31.16,38.06]$} & {\tiny$[-1.95,0.13]$} & {\tiny$[-0.97,2.08]$} & {\tiny$[0.13,3.87]$} & {\tiny$[-4.38,1.87]$} & {\tiny$[-3.61,-0.06]$} & {\tiny$[2.06,9.54]$} \\
\bottomrule
\end{tabularx}
\caption{\textbf{Code $\{H,O,R\}$ lattice ($B{=}64$, $L{=}512$, $6{,}736$ decodes).} Top: accuracy (\%; HE: HumanEval) grouped by $H{=}0$ vs.\ $H{=}1$, pooled $\Delta$ (pp) with 95\% CIs, and pooled-base pre-stop duplicate pairs (Fin.\ Dup.) and stutter rate (Stut.). Bottom: exact Shapley values and interactions (pp) with 10,000-draw stratified bootstrap 95\% CIs.}
\label{tab:code_ablation}
\end{table*}

We decode all eight $\{H,O,R\}$ corners with both backbones on MBPP ($257$ items; MBPP+ $224$) and HumanEval ($164$; HE+ $164$) at $L{=}512$ and $B{=}64$, yielding $6{,}736$ decodes (\cref{tab:code_ablation}). The Full \method decodes match the main-table final token IDs and unified sandbox scores on all $421/421$ items per backbone (\cref{tab:main,tab:compl_evalplus}). Pooled over $842$ base and $776$ EvalPlus pairs, accuracy rises from $10.81\%$ and $10.44\%$ for the linear base to $47.74\%$ and $44.72\%$ for Full \method. $H$ accounts for $99.62\%$ of the base gain ($\phi_H{=}{+}36.80$~pp $[33.51,39.98]$), while the 95\% CIs for $\phi_O{=}{-}0.79$~pp $[-1.88,0.26]$ and $\phi_R{=}{+}0.93$~pp $[-0.61,2.41]$ include zero. No $H{=}1$ corner differs from Full \method at $p{<}0.05$ in any of the eight cells (smallest $p{=}0.0963$; pooled base shifts $-0.83$ to $+1.43$~pp, minimum $p{\approx}0.303$), whereas all four $H{=}0$ corners trail Full \method at $p{<}0.05$ in every cell. Without $H$, ordering and repulsion interfere ($I_{OR}{=}{-}5.11$~pp $[-7.48,-2.73]$ at $H{=}0$ vs.\ ${+}2.14$~pp $[-0.59,4.87]$ at $H{=}1$), which yields the three-way term $I_{HOR}{=}{+}7.24$~pp $[3.56,10.93]$. On math (\cref{tab:ablation}), $O$ leads on \llada ($\phi_O{=}{+}11.03$~pp) and $H$ on \dream (${+}14.89$~pp), whereas on code $H$ leads on both backbones ($\phi_H{=}{+}29.33$ and ${+}44.26$~pp; $\phi_O{=}{-}0.83$ and ${-}0.75$~pp). Repulsion lowers mean pre-stop duplicate pairs per decode from $316.59$ to $23.81$ (linear base $\to R$ only), $347.43$ to $29.46$ ($O$ only $\to O{+}R$), $9.41$ to $2.14$ ($H$ only $\to H{+}R$), and $12.13$ to $2.05$ ($H{+}O\to\text{Full}$), a $77.3$--$92.5\%$ cut at matched $(H,O)$, and adjacent-piece stutter from $65.45\%$ to $7.11\%$ (linear base $\to R$ only) and from $8.81\%$ to $0.91\%$ ($H{+}O\to\text{Full}$).

\subsection{Base-Checkpoint Generalization}
\label{app:base}

To examine behavior without instruction tuning, \cref{tab:base_a5000}, \cref{fig:app_counterfactual_base}b, and \cref{fig:radar_polygons}c,d evaluate frozen \llada-8B-Base and \dream-v0-Base-7B at $B{=}64$ across 4-shot GSM8K ($N{=}330$, $L{=}256$), 4-shot MATH-500 ($N{=}100$, $L{\in}\{512,128\}$), and 0-shot HumanEval ($N{=}164$, $L{=}512$, plus EvalPlus HE+), evaluated symmetrically with rollover delimiter truncation (\texttt{Question:}, \texttt{Problem:}, \texttt{def }, \texttt{class }, \texttt{if \_\_name\_\_}).
Under unmodified Instruct stop IDs (\textsc{Shore (Raw EOS)}), all 1,188/1,188 primary decodes (and 200/200 $L{=}128$ MATH-500 decodes) never emit a special EOS token (\llada-8B-Base has vocabulary size 126,346 with no end-of-turn token), so unconstrained open canvases fill tail slots with delimiter rollovers.
Leaving \cref{eq:open} and every frozen \cref{tab:hparams} constant untouched (and leaving Instruct \method untouched), \textsc{Shore (Base)} computes structural stop evidence $\tilde{z}_j{=}\mathrm{clip}(m_j, 10^{-5}, 1{-}10^{-5})$ per pass, where $m_j{=}\max(z_j^{\mathrm{eos}},s_j^{\mathrm{tail}},Z_j^{\mathrm{surv}},z_j^{\mathrm{prior}})$ combines native EOS mass, sustained triple-newline and double-plus-single-newline tails $s_j^{\mathrm{tail}}$ plus 2-slot single-newline edge closure ($L{-}2..L{-}1$), an absorbing survival hazard $Z_j^{\mathrm{surv}}{=}1{-}\prod_{u\le j}(1{-}d_u)$ feeding EOS spikes, salient ($\ge 0.45$) $s_j^{\mathrm{tail}}$ newline evidence, and rollover headers directly into $d_u$, and a far-field frontier prior $z_j^{\mathrm{prior}}$ beyond $c_{\mathrm{last}}{+}H_{\mathrm{look}}$ ($H_{\mathrm{look}}{=}\min(80,\max(48,L/4))$).

Concretely, let $p_j$ be the slot-$j$ softmax with the mask logit removed, $z_j^{\mathrm{eos}}{=}\sum_{v\in\Vstop}p_j(v)$, $q_j^{(k)}$ the mass on whitespace-only tokens with at least $k$ newlines, $a_j{=}\min(1,q_j^{(1)}{+}z_j^{\mathrm{eos}})$, and $a_j'{=}\min(1,q_j^{(2)}{+}z_j^{\mathrm{eos}})$. Then
\begin{align*}
s_j^{\mathrm{tail}} &= \max\big\{q_j^{(3)},\ \min(a_j,a_{j+1},a_{j+2}),\\
&\qquad\ \ \min(a_j',a_{j+1})\big\},
\end{align*}
omitting terms with an index beyond $L{-}1$, with edge closure $s_{L-2}^{\mathrm{tail}}\ge\min(a_{L-2},a_{L-1})$ and $s_{L-1}^{\mathrm{tail}}\ge s_{L-2}^{\mathrm{tail}}$. With $c_{\mathrm{last}}$ the last committed content slot ($-1$ if none), $\mathrm{top}_j$ the top-1 token, $p_j^{\max}$ its probability, and $H_j$ the predictive entropy, the hazard is $d_u{=}0$ if $u{\le}c_{\mathrm{last}}$ or $x_u$ is committed content, and otherwise
\begin{align*}
d_u &= \min\{0.99,\ \max(d_u^{\mathrm{eos}},d_u^{\mathrm{tail}},d_u^{\mathrm{soft}},d_u^{\mathrm{roll}})\},\\
d_u^{\mathrm{eos}} &= \max(z_u^{\mathrm{eos}},0.82)\,\ind[\mathcal{E}_u],\\
d_u^{\mathrm{tail}} &= s_u^{\mathrm{tail}}\,\ind[s_u^{\mathrm{tail}}{\ge}0.45],
\end{align*}
where $\mathcal{E}_u$ holds if $x_u\in\Vstop$, or $u\in\Mset$ with ($\mathrm{top}_u\in\Vstop$ and $z_u^{\mathrm{eos}}{\ge}0.25$) or $z_u^{\mathrm{eos}}{\ge}0.45$. The soft lookahead $d_u^{\mathrm{soft}}{=}\sigma_u\,\ind[\sigma_u{\ge}0.45]$ with $\sigma_u{=}\min(a_u,p_{u+1}(\mathcal{R}_{\mathrm{task}}))$ applies on few-shot tasks (GSM8K and MATH-500, with $d_u^{\mathrm{soft}}{=}0$ on 0-shot HumanEval), where $\mathcal{R}_{\mathrm{task}}$ is the set of next-turn header tokens. The rollover term $d_u^{\mathrm{roll}}{=}\mathrm{clip}(\kappa,0.82,0.99)\,\ind[u{=}j_{\mathrm{roll}},\,\kappa{\ge}0.35]$ uses the first slot $j_{\mathrm{roll}}$ of the earliest regex-detected rollover boundary on the argmax-filled canvas (\texttt{Question:}, \texttt{Problem:}, \texttt{def }, \texttt{class }, \dots) and the mean top-1 confidence $\kappa$ over its trigger span (committed slots count as $1$). Finally,
\begin{align*}
z_j^{\mathrm{prior}} &= 0.60\,\ind\big[j\in\Mset,\ j{>}c_{\mathrm{last}}{+}H_{\mathrm{look}},\ \lnot\mathcal{S}_j\big],\\
\mathcal{S}_j &= \big[p_j^{\max}{\ge}0.92,\ H_j{\le}0.20,\\
&\qquad\ \ \mathrm{top}_j\notin\Vstop\cup\mathcal{W}_{\mathrm{nl}}\big],
\end{align*}
with $\mathcal{W}_{\mathrm{nl}}$ the newline-whitespace tokens. Committed content slots are assigned $m_j{=}0$ before clipping.

\begin{table*}[tp]
\centering
\scriptsize
\setlength{\tabcolsep}{3.0pt}
\begin{tabularx}{\textwidth}{@{}L rrrrrr rrrrrr@{}}
\toprule
& \multicolumn{6}{c}{\llada-8B-Base (\%)} & \multicolumn{6}{c}{\dream-v0-Base-7B (\%)} \\
\cmidrule(lr){2-7}\cmidrule(lr){8-13}
Method ($B{=}64$) & GSM & M-512 & M-128 & HE & HE+ & Avg-3 & GSM & M-512 & M-128 & HE & HE+ & Avg-3 \\
\midrule
\rowcolor{shRow}
\textsc{Shore (Base)} & \underline{70.30} & \textbf{31.00} & \underline{22.00} & \textbf{18.29} & \textbf{16.46} & \textbf{39.87} & \underline{67.58} & \textbf{28.00} & \textbf{29.00} & \underline{28.66} & \underline{26.22} & \textbf{41.41} \\
\textsc{Shore-Fast (Base)} & \textbf{70.91} & \underline{27.00} & \underline{22.00} & \textbf{18.29} & \textbf{16.46} & \underline{38.73} & \textbf{68.79} & \underline{24.00} & \textbf{29.00} & \textbf{30.49} & \textbf{27.44} & \underline{41.09} \\
\textsc{Shore (Raw EOS)} & 58.79 & 9.00 & \underline{22.00} & 7.32 & 6.71 & 25.03 & 55.76 & 14.00 & \underline{28.00} & 5.49 & 4.88 & 25.08 \\
ADAS & 56.36 & 15.00 & \underline{22.00} & \underline{12.80} & \underline{8.54} & 28.06 & 56.97 & 16.00 & 24.00 & 20.12 & 18.29 & 31.03 \\
P2 & 59.39 & 12.00 & \textbf{24.00} & 5.49 & 4.27 & 25.63 & 56.06 & 13.00 & 27.00 & 13.41 & 12.20 & 27.49 \\
DUS & 56.67 & 8.00 & \underline{22.00} & 5.49 & 3.66 & 23.38 & 56.97 & 10.00 & \textbf{29.00} & 8.54 & 7.32 & 25.17 \\
\semiar / Ent.$^\dagger$ & 56.36 & 7.00 & \underline{22.00} & 1.83 & 1.83 & 21.73 & 39.39 & 7.00 & 24.00 & 6.10 & 5.49 & 17.50 \\
UNCODE & 52.73 & 7.00 & 20.00 & 1.22 & 1.22 & 20.32 & 47.88 & 4.00 & \underline{28.00} & 2.44 & 2.44 & 18.11 \\
\bottomrule
\end{tabularx}
\caption{\textbf{Base-checkpoint evaluation ($B{=}64$, 11,104 decodes).} GSM: 4-shot GSM8K ($N{=}330, L{=}256$); M-512/M-128: MATH-500 ($N{=}100, L{=}512/128$); HE/HE+: HumanEval / EvalPlus ($N{=}164, L{=}512$); Avg-3: GSM, M-512, HE macro mean. $^\dagger$\semiar ($S{=}32$) on \llada-Base; Ent.\ on \dream-Base.}
\label{tab:base_a5000}
\end{table*}

Across all 6 primary base cells (\cref{tab:base_a5000}), \textsc{Shore (Base)} and \textsc{Shore-Fast (Base)} ($\gamma{=}0$) drop unstopped decodes from 1,188/1,188 to 0/1,188, take the top two ranks in every primary cell (39.87\% and 38.73\% vs.\ 28.06\% ADAS on \llada-Base; 41.41\% and 41.09\% vs.\ 31.03\% ADAS on \dream-Base), and improve pooled primary accuracy over raw-EOS \method by $+13.13$~pp on \llada-Base (293 vs.\ 215/594, $p{=}\sci{8.9}{-11}$) and $+15.32$~pp on \dream-Base (298 vs.\ 207/594, $p{=}\sci{4.2}{-13}$). For \textsc{Shore (Base)}, $619/1{,}188$ decodes trigger truncation at a rollover boundary.
Under widening $L{=}128{\to}512$, comparators and raw-EOS drop 7--24~pp ($p{\le}0.012$ for 5 of 6 rivals per backbone, including raw-EOS \method dropping $-13.00$~pp at $p{=}0.00235$ on \llada-Base and $-14.00$~pp at $p{=}0.00936$ on \dream-Base), whereas \textsc{Shore (Base)} gains $+9.00$~pp on \llada-Base ($22.00\%{\to}31.00\%$, $p{=}0.0352$) and stays within $1.00$~pp on \dream-Base ($29.00\%{\to}28.00\%$, $p{=}1.00$).

\section{Intervention-Based Mechanism Details}
\label{app:causal}

\begin{table}[!t]
\centering
\small
\setlength{\tabcolsep}{1.8pt}
\begin{tabularx}{\columnwidth}{@{}L ccccc@{}}
\toprule
Trigger (\%) & L-MATH & L-GSM & D-GSM & D-MBPP & L-MBPP \\
\midrule
Stop release & \textbf{42.0} & \textbf{23.0} & 4.8 & 0.0 & 0.8 \\
Surplus rev. & 0.0 & 1.5 & \textbf{11.8} & \textbf{62.8} & \textbf{87.2} \\
\midrule
& \multicolumn{2}{c}{\llada GSM8K} & & \multicolumn{2}{c}{\llada MATH} \\
\cmidrule(lr){2-3}\cmidrule(lr){5-6}
Decoder & Fill & Pad & & Fill & Pad \\
\midrule
ADAS & +26.4 & +6.3 & & +4.3 & +4.1 \\
MP + EOS & +22.2 & +14.1 & & +6.1 & +18.4 \\
P2 & +16.7 & +14.1 & & +3.8 & +31.0 \\
UNCODE & +3.5 & +11.5 & & +13.0 & +41.7 \\
\semiar & +1.8 & +7.7 & & +10.7 & +16.3 \\
DUS & $-$2.9 & +0.6 & & +0.8 & +24.1 \\
\bottomrule
\end{tabularx}
\caption{\textbf{Boundary reopening and padding-stratified leads ($B{=}64$).} \emph{Top:} Stop-release and surplus-revision rates (\%). \emph{Bottom:} Paired \method accuracy leads (pp) on non-pilot \llada splits across unpadded (\emph{Fill}) and padded (\emph{Pad}) pairs.}
\label{tab:mechanism}
\end{table}

\paragraph{Boundary reopening triggers and padding-stratified leads.}
\Cref{tab:mechanism} reports trajectory-level trigger rates for stop release and surplus revision across math and code suites alongside paired \method accuracy leads stratified by whether neither decoder pads early (\emph{Fill}) or at least one pads (\emph{Pad}) on non-pilot \llada GSM8K and MATH-500.

\paragraph{Two-regime intervention design and mechanistic observables.}
All 9,444 intervention trajectories ran uncached at $B{=}64$ under isolated sandbox scoring across the symmetric $2{\times}3$ grid (\llada, \dream $\times$ pilot GSM8K $N{=}330$ with index $\equiv 0\pmod 4$, first-200 MATH-500 $N{=}200$ [100 pilot, 100 complement], MBPP $N{=}257$ with $N{=}224$ MBPP+; $N{=}1{,}574$ paired items, seed $1234{+}\text{index}$).
Regime~A (\textsc{Shore-Core}) isolates pure probability-footprint geometry with lexical-stutter masking disabled: intact \emph{Core (true)} vs.\ \emph{Core (permute)} (matched-strata fixed-point-free permutation on \emph{every} consulting pass $2\le k_s\le|\Cand|{-}1$) and vs.\ \emph{Core (no FP)} (zero repulsion).
Regime~B (Full \method) tests the complete stack: intact \emph{Full (true)} vs.\ \emph{Full (permute)} (sustained footprint-coordinate permutation) and vs.\ \emph{Full (no repul.)} ($H{+}O$, anti-repetition disabled).
Across each randomized or controlled intervention contrast, we track mean slate Bhattacharyya overlap ($M_1$), same-pass adjacent duplicate commits per trajectory ($M_2$), single-pass entropy sharpening under a stratified coordinate-permutation fork in bands 1--16, 17--32, and 33--63 ($M_3{=}\Delta H_{\mathrm{high}}$, over $N{=}1{,}364$ items in Regime~A and $1{,}259$ in Regime~B), and task correctness ($Y$).
Each $M_3$ band fork replays a recorded production trajectory after its decode completes and spends at most one diagnostic forward call per pass band, so forks never feed back into production decodes, which execute exactly $B$ forward calls on every logged row.
Because intermediate trajectory statistics ($M_1,M_2,M_3$) and final task accuracy ($Y$) can share item-level confounding even under randomized coordinate interventions, \cref{tab:causal} reports directly identified paired intervention effects on accuracy ($\Delta\mathrm{Acc.}$, exact McNemar $p$) alongside induced shifts in slate overlap ($\Delta M_1$), adjacent duplicate commits ($\Delta M_2$), and single-step sharpening ($M_3$).

\begin{table*}[!t]
\centering
\scriptsize
\setlength{\tabcolsep}{3.5pt}
\begin{tabularx}{\textwidth}{@{}L r cc l r rr r@{}}
\toprule
Intervention contrast & $N$ & True (\%) & Ctrl (\%) & $\Delta$Acc.\ [95\% CI] & $p_{\mathrm{McN}}$ & $\Delta M_1$ & $\Delta M_2$ & $M_3$ ($\Delta H_{\mathrm{hi}}$) \\
\midrule
\multicolumn{9}{@{}l}{\emph{Regime A: Pure-footprint \textup{\textsc{Shore-Core}} (all $2{\times}3$ pooled, $N{=}1{,}574$; per-backbone $N{=}787$)}} \\
Core: True vs.\ Permute & 1,574 & 54.76 & 52.03 & $+2.73$ $[+0.51,+4.89]$ & 0.01856 & $-0.0614$ & $-9.43$ & $+0.04957$ \\
\quad \llada\ only & 787 & 54.00 & 53.49 & $+0.51$ $[-2.29,+3.30]$ & 0.7956 & $-0.0337$ & $-7.89$ & $+0.04413$ \\
\quad \dream\ only & 787 & 55.53 & 50.57 & $+4.96$ $[+1.52,+8.39]$ & 0.00507 & $-0.0890$ & $-10.97$ & $+0.05358$ \\
Core: True vs.\ No FP & 1,574 & 54.76 & 49.36 & $+5.40$ $[+3.18,+7.62]$ & \sci{2.09}{-6} & $-0.2138$ & $-67.41$ & $\cdot$ \\
\quad \llada\ only & 787 & 54.00 & 50.70 & $+3.30$ $[+0.38,+6.10]$ & 0.03167 & $-0.1352$ & $-64.25$ & $\cdot$ \\
\quad \dream\ only & 787 & 55.53 & 48.03 & $+7.50$ $[+4.19,+10.80]$ & \sci{1.38}{-5} & $-0.2923$ & $-70.56$ & $\cdot$ \\
\midrule
\multicolumn{9}{@{}l}{\emph{Regime B: Full \textup{\method} stack (all $2{\times}3$ pooled, $N{=}1{,}574$; per-backbone $N{=}787$)}} \\
Full: True vs.\ Permute & 1,574 & 56.42 & 56.29 & $+0.13$ $[-1.84,+2.10]$ & 0.9498 & $-0.0090$ & $-0.04$ & $+0.01029$ \\
\quad \llada\ only & 787 & 55.27 & 54.51 & $+0.76$ $[-1.91,+3.43]$ & 0.6427 & $-0.0097$ & $+0.00$ & $+0.01539$ \\
\quad \dream\ only & 787 & 57.56 & 58.07 & $-0.51$ $[-3.43,+2.41]$ & 0.7971 & $-0.0083$ & $-0.08$ & $+0.00602$ \\
Full: True vs.\ No repul. & 1,574 & 56.42 & 53.56 & $+2.86$ $[+0.76,+5.02]$ & 0.01029 & $-0.1836$ & $-48.95$ & $\cdot$ \\
\quad \llada\ only & 787 & 55.27 & 52.35 & $+2.92$ $[+0.00,+5.84]$ & 0.06165 & $-0.1230$ & $-45.21$ & $\cdot$ \\
\quad \dream\ only & 787 & 57.56 & 54.76 & $+2.80$ $[-0.25,+5.84]$ & 0.09238 & $-0.2443$ & $-52.69$ & $\cdot$ \\
\bottomrule
\end{tabularx}
\caption{\textbf{Two-regime intervention contrasts ($B{=}64$, 9,444 trajectories).} True- and control-arm accuracies (\%), paired shifts $\Delta$Acc.\ (pp) with 10,000-draw cluster-bootstrap 95\% CIs, exact two-sided McNemar $p_{\mathrm{McN}}$, slate-overlap shifts $\Delta M_1$, same-pass adjacent duplicate shifts $\Delta M_2$, and single-pass fork sharpening $M_3$ (nats; True vs.\ Permute only).}
\label{tab:causal}
\end{table*}

\begin{table*}[!t]
\centering
\scriptsize
\setlength{\tabcolsep}{3.0pt}
\begin{tabularx}{\textwidth}{@{}L r ccc ccc rrrr@{}}
\toprule
& & \multicolumn{3}{c}{Regime A: \textsc{Shore-Core} (\%)} & \multicolumn{3}{c}{Regime B: Full \method (\%)} & \multicolumn{3}{c}{Contrast $\Delta$Acc.\ (pp)} & Core $M_3$ \\
\cmidrule(lr){3-5}\cmidrule(lr){6-8}\cmidrule(lr){9-11}
Cell & $N$ & True & Perm & No FP & True & Perm & No Rep & C-Perm & C-NoFP & F-NoRep & $\Delta H_{\mathrm{high}}$ \\
\midrule
\llada\ GSM8K & 330 & 73.33 & 75.45 & 74.24 & 72.73 & 73.33 & 72.73 & $-2.12$ & $-0.91$ & $+0.00$ & $+0.01768$ \\
\llada\ MATH-500 & 200 & 34.00 & 29.50 & 19.00 & 32.00 & 28.00 & 22.00 & $+4.50$ & $+15.00$ & $+10.00$ & $+0.08933$ \\
\llada\ MBPP & 257 & 44.75 & 43.97 & 45.14 & 50.97 & 50.97 & 49.81 & $+0.78$ & $-0.39$ & $+1.17$ & $+0.03687$ \\
\dream\ GSM8K & 330 & 75.45 & 75.45 & 73.33 & 79.70 & 79.70 & 80.00 & $+0.00$ & $+2.12$ & $-0.30$ & $+0.01822$ \\
\dream\ MATH-500 & 200 & 33.50 & 20.00 & 13.50 & 32.50 & 32.50 & 15.50 & $+13.50$ & $+20.00$ & $+17.00$ & $+0.12074$ \\
\dream\ MBPP & 257 & 47.08 & 42.41 & 42.41 & 48.64 & 50.19 & 52.92 & $+4.67$ & $+4.67$ & $-4.28$ & $+0.04646$ \\
\midrule
\rowcolor{shRow}
All $2{\times}3$ & 1,574 & 54.76 & 52.03 & 49.36 & 56.42 & 56.29 & 53.56 & $+2.73$ & $+5.40$ & $+2.86$ & $+0.04957$ \\
\bottomrule
\end{tabularx}
\caption{\textbf{Symmetric $2{\times}3$ cell arm accuracies, intervention effects, and Regime~A fork sharpening ($B{=}64$).} All six Regime~A cells show strictly positive single-step sharpening ($n{=}325,199,55,328,200,257$; pooled $n{=}1{,}364$, $p{<}\sci{2}{-4}$), while three Full-\method cells remain slightly negative under upstream guard attenuation.}
\label{tab:exposure}
\end{table*}

\paragraph{Cell decomposition, MBPP+, and identical-trajectory controls.}
Across the 6 symmetric cells (\cref{tab:exposure}), Regime~A fork sharpening $M_3$ is positive everywhere, largest on MATH-500 ($+0.08933$ \llada, $+0.12074$ \dream), and tracks where permutations and $\BC$ removals hurt accuracy most ($+13.50$~pp on \dream MATH-500 at $p{=}\sci{7.30}{-4}$; $+15.00$~pp / $+20.00$~pp on No-FP MATH-500 at $p{\le}\sci{9.25}{-6}$).
On the $N{=}448$ EvalPlus MBPP+ overlap ($224$/model), \emph{Core (true)} leads \emph{Core (permute)} by $+2.23$~pp ($44.64\%$ vs.\ $42.41\%$, $p{=}0.212$; \dream $+4.02$~pp) and \emph{Core (no FP)} by $+2.90$~pp ($p{=}0.117$; \dream $+6.70$~pp at $p{=}0.0489$).
Items with unchanged outputs stay identical under deterministic rescoring ($+0.00$~pp across $135$, $200$, $286$, and $276$ of $1{,}574$ pairs).

\begin{table*}[!t]
\centering
\scriptsize
\renewcommand{\arraystretch}{0.94}
\setlength{\tabcolsep}{3.5pt}
\begin{tabularx}{\textwidth}{@{}L rrrrrr@{}}
\toprule
\multicolumn{7}{@{}l}{\emph{Panel A: Progressive guard stripping on MATH-200 and MBPP-257 across \llada and \dream ($n{=}914$ pairs; \cref{tab:causal_main})}} \\
Full variant & Acc.\ (\%) & MBPP+ (\%) & $\Delta$Acc.\ (pp) [95\% CI] & $p_{\mathrm{McN}}$ & Adj.\ dup & Final dup \\
\midrule
\rowcolor{shRow}
Full (intact) & \textbf{42.12} & 46.65 & ref. & $\cdot$ & \textbf{0.38} & \textbf{6.49} \\
Full (shuf.\ footprint) & 41.68 & 45.76 & $-0.44\;[-2.95,+2.08]$ & $0.800$ & 0.44 & 9.01 \\
Full (shuf.\ geometry) & 40.26 & 45.54 & $-1.86\;[-4.38,+0.66]$ & $0.168$ & 0.47 & 9.07 \\
Full (no stutter guard) & 40.15 & 45.98 & $-1.97\;[-4.49,+0.55]$ & $0.153$ & 4.39 & 17.52 \\
Full (no repulsion) & 37.09 & 48.88 & $-5.03\;[-7.77,-2.30]$ & $<0.001$ & 83.03 & 122.78 \\
\bottomrule
\end{tabularx}

\smallskip
\begin{tabularx}{\textwidth}{@{}L l rrrrr@{}}
\toprule
\multicolumn{7}{@{}l}{\emph{Panel B: \dream readout-offset ablations ($B{=}64$): each unaligned variant vs.\ its own $\delta{=}1$-aligned reference}} \\
Variant & Suite & Ref.\ (\%) & Acc.\ (\%) & $\Delta$Acc.\ (pp) [95\% CI] & $p_{\mathrm{McN}}$ & $\Delta$Final dup/item [95\% CI] \\
\midrule
Core (backend $\delta{=}0$) & GSM8K & 75.45 & 0.00 & $-75.45\;[-80.00,-70.91]$ & $<0.001$ & $+130.84\;[+111.74,+150.41]$ \\
 & MATH-200 & 33.50 & 0.50 & $-33.00\;[-40.00,-27.00]$ & $<0.001$ & $+343.80\;[+311.96,+375.73]$ \\
 & MBPP & 47.08 & 0.00 & $-47.08\;[-53.31,-40.86]$ & $<0.001$ & $+373.82\;[+351.63,+395.42]$ \\
 & MBPP+ & 46.88 & 0.00 & $-46.88\;[-53.57,-40.18]$ & $<0.001$ & $\cdot$ \\
 & Pooled ($787$) & 55.53 & 0.13 & $-55.40\;[-58.70,-52.10]$ & $<0.001$ & $+264.30\;[+250.91,+277.61]$ \\
\midrule
BC-only (backend $\delta{=}0$) & MATH-200 & 32.00 & 1.00 & $-31.00\;[-37.50,-24.50]$ & $<0.001$ & $+282.81\;[+252.98,+312.19]$ \\
 & MBPP & 56.03 & 0.00 & $-56.03\;[-62.26,-49.81]$ & $<0.001$ & $+316.04\;[+296.28,+336.35]$ \\
 & MBPP+ & 52.68 & 0.00 & $-52.68\;[-59.38,-45.98]$ & $<0.001$ & $\cdot$ \\
 & Pooled ($457$) & 45.51 & 0.44 & $-45.08\;[-49.45,-40.48]$ & $<0.001$ & $+301.50\;[+284.32,+318.86]$ \\
\midrule
Full (backend $\delta{=}0$) & GSM8K & 79.70 & 1.21 & $-78.48\;[-82.73,-73.94]$ & $<0.001$ & $+102.71\;[+87.84,+117.51]$ \\
 & MATH-200 & 32.50 & 0.50 & $-32.00\;[-38.50,-25.50]$ & $<0.001$ & $+303.34\;[+279.45,+326.74]$ \\
 & MBPP & 48.64 & 0.00 & $-48.64\;[-54.86,-42.41]$ & $<0.001$ & $+345.05\;[+325.26,+364.66]$ \\
 & MBPP+ & 46.88 & 0.00 & $-46.88\;[-53.57,-40.18]$ & $<0.001$ & $\cdot$ \\
 & Pooled ($787$) & 57.56 & 0.64 & $-56.93\;[-60.23,-53.75]$ & $<0.001$ & $+232.83\;[+222.04,+243.43]$ \\
\midrule
Core (raw $\phi_j{\leftarrow}q_j$) & GSM8K & 75.45 & 76.97 & $+1.52\;[-2.73,+5.76]$ & $0.576$ & $-0.11\;[-0.45,+0.22]$ \\
 & MATH-200 & 33.50 & 30.50 & $-3.00\;[-10.00,+4.00]$ & $0.488$ & $+25.48\;[+6.50,+47.49]$ \\
 & MBPP & 47.08 & 45.14 & $-1.95\;[-7.39,+3.50]$ & $0.583$ & $-0.24\;[-6.88,+8.27]$ \\
 & MBPP+ & 46.88 & 45.54 & $-1.34\;[-7.14,+4.46]$ & $0.755$ & $\cdot$ \\
 & Pooled ($787$) & 55.53 & 54.76 & $-0.76\;[-3.81,+2.29]$ & $0.689$ & $+6.35\;[+0.87,+12.28]$ \\
\midrule
BC-only (raw $\phi_j{\leftarrow}q_j$) & MATH-200 & 32.00 & 28.50 & $-3.50\;[-10.50,+3.50]$ & $0.392$ & $-11.23\;[-31.21,+6.70]$ \\
 & MBPP & 56.03 & 52.92 & $-3.11\;[-8.17,+1.95]$ & $0.302$ & $-0.20\;[-2.28,+1.63]$ \\
 & MBPP+ & 52.68 & 50.89 & $-1.79\;[-6.70,+3.13]$ & $0.608$ & $\cdot$ \\
 & Pooled ($457$) & 45.51 & 42.23 & $-3.28\;[-7.44,+0.88]$ & $0.151$ & $-5.03\;[-13.74,+2.89]$ \\
\midrule
BC-only (internal $\delta{=}0$) & MATH-200 & 32.00 & 30.50 & $-1.50\;[-9.00,+6.00]$ & $0.788$ & $-15.46\;[-32.23,-1.27]$ \\
 & MBPP & 56.03 & 53.31 & $-2.72\;[-8.17,+2.72]$ & $0.392$ & $-0.44\;[-2.56,+1.44]$ \\
 & MBPP+ & 52.68 & 50.45 & $-2.23\;[-7.59,+2.68]$ & $0.500$ & $\cdot$ \\
 & Pooled ($457$) & 45.51 & 43.33 & $-2.19\;[-6.56,+2.19]$ & $0.378$ & $-7.01\;[-14.40,-0.75]$ \\
\midrule
Full (raw $\phi_j{\leftarrow}q_j$) & GSM8K & 79.70 & 78.18 & $-1.52\;[-4.55,+1.52]$ & $0.442$ & $+0.01\;[-0.07,+0.10]$ \\
 & MATH-200 & 32.50 & 32.50 & $+0.00\;[-6.50,+6.50]$ & $1.000$ & $+0.90\;[-1.77,+3.19]$ \\
 & MBPP & 48.64 & 49.81 & $+1.17\;[-2.33,+4.67]$ & $0.678$ & $-0.43\;[-1.42,+0.50]$ \\
 & MBPP+ & 46.88 & 47.77 & $+0.89\;[-3.13,+4.91]$ & $0.824$ & $\cdot$ \\
 & Pooled ($787$) & 57.56 & 57.31 & $-0.25\;[-2.67,+2.16]$ & $0.916$ & $+0.09\;[-0.66,+0.76]$ \\
\midrule
Full (internal $\delta{=}0$) & GSM8K & 79.70 & 77.27 & $-2.42\;[-5.45,+0.61]$ & $0.185$ & $+0.09\;[-0.06,+0.27]$ \\
 & MATH-200 & 32.50 & 32.50 & $+0.00\;[-6.50,+6.50]$ & $1.000$ & $+1.90\;[-2.88,+8.72]$ \\
 & MBPP & 48.64 & 50.19 & $+1.56\;[-2.72,+6.23]$ & $0.608$ & $+1.70\;[-0.57,+4.88]$ \\
 & MBPP+ & 46.88 & 48.21 & $+1.34\;[-3.57,+6.25]$ & $0.711$ & $\cdot$ \\
 & Pooled ($787$) & 57.56 & 57.05 & $-0.51\;[-3.05,+2.03]$ & $0.773$ & $+1.08\;[-0.44,+3.09]$ \\
\bottomrule
\end{tabularx}
\caption{\textbf{Local guard stripping and \dream readout-offset ablations ($B{=}64$).} Paired stratified bootstrap 95\% CIs and exact two-sided McNemar $p_{\mathrm{McN}}$. Panel~A compares progressive guard removals against intact Full \method ($N{=}914$; MBPP+ $N{=}448$; \emph{Adj./Final dup}: adjacent same-pass commits and pre-stop duplicate pairs/item). Panel~B pools GSM8K-330, MATH-200, and MBPP-257 for Core and Full ($N{=}787$; MBPP+ $N{=}224$) and MATH-200 plus MBPP-257 for BC-only ($N{=}457$).}
\label{tab:offset_guard}
\end{table*}

\paragraph{Separating guards from readout alignment (\cref{tab:offset_guard}).}
In \cref{tab:offset_guard} (Panel~A), Full \method with both geometry terms shuffled (\emph{Full, shuf.\ geometry}) still leads \emph{Full (no repulsion)} by $3.17$~pp ($p{=}0.032$), cutting final duplicate pairs per item from $122.78$ to $9.07$. Removing the two-slot stutter guard after geometry shuffling (\emph{Full, no stutter guard}) raises adjacent duplicate commits from $0.47$ to $4.39$ per item ($11.6{\times}$ above intact Full's $0.38$), adding $+11.03\;[+6.50,+16.18]$ final duplicate pairs per item over intact Full ($6.49 \to 9.01 \to 17.52$). In Panel~B on \dream ($\delta{=}1$), setting backend $\delta{=}0$ disables both the pointwise one-slot logit shift and spatial alignment, collapsing accuracy below $1.3\%$. By contrast, the internal alignment variants preserve \dream's $+1$ pointwise logit shift across all 64 passes while varying only footprint alignment (\emph{raw $\phi_j{\leftarrow}q_j$}, see \cref{prop:shift_blindness}) or all internal $\delta$ terms (\emph{internal $\delta{=}0$}). For \textsc{Shore-Core}, live raw-footprint and internal-zero token sequences match identically across all 15 verification checks (and all 30 live aligned controls match archived token hashes), while replacing $\phi_j$ with raw $q_j$ raises MATH-200 final duplicate pairs from $53.67$ to $79.15$ ($+25.48\;[+6.50,+47.49]$; $33.50\%$ vs.\ $30.50\%$ MATH-200 accuracy, and $55.53\%$ vs.\ $54.76\%$ across the 787-item pool with $+6.35\;[+0.87,+12.28]$ duplicate pairs). Under Full \method, local distance and stutter guards absorb this offset mismatch on both MATH-200 ($32.50\%$ vs.\ $32.50\%$) and the 787-item pool ($57.56\%$ vs.\ $57.31\%$ under raw $\phi_j$, and $57.05\%$ under internal $\delta{=}0$).

\section{KV-Cache Experiment Details}
\label{app:kv}

\begin{figure*}[!t]
\centering
\includegraphics[width=\textwidth]{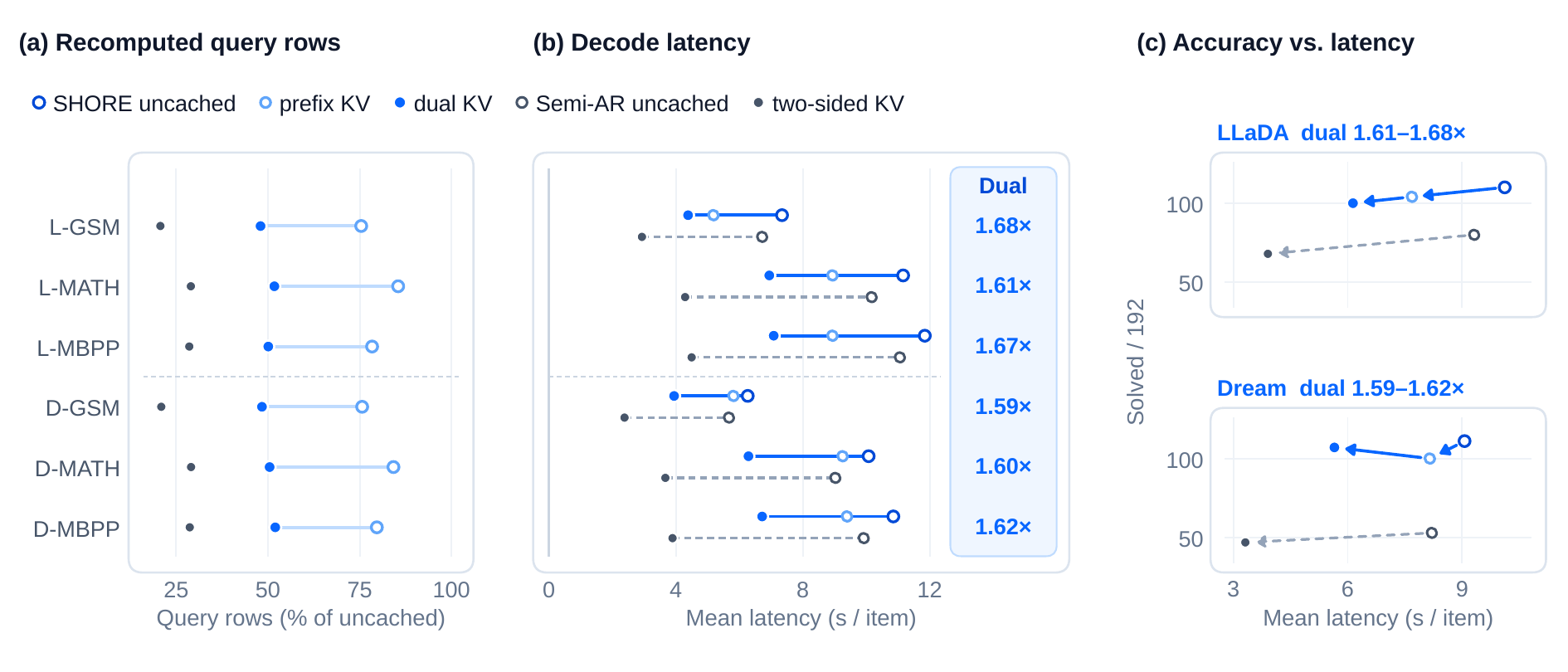}
\caption{\textbf{Horizon-guided dual KV caching across 64-item panels ($B{=}64$, $N{=}384$).} \textbf{(a)}~Recomputed query rows (\% of uncached). \textbf{(b)}~Mean decode latency (s/item; uncached $\to$ prefix $\to$ dual \method vs.\ uncached $\to$ two-sided \semiar). \textbf{(c)}~Pooled accuracy-latency frontier out of 192 items per backbone.}
\label{fig:app_kv_systems}
\end{figure*}

\begin{table*}[!t]
\centering
\scriptsize
\setlength{\tabcolsep}{3.0pt}
\begin{tabularx}{\textwidth}{@{}L rrrr rrrr rrrr rrr@{}}
\toprule
& \multicolumn{4}{c}{GSM8K ($N{=}64$)} & \multicolumn{4}{c}{MATH-500 ($N{=}64$)} & \multicolumn{4}{c}{MBPP ($N{=}64$; $+/57$)} & \multicolumn{3}{c}{Pooled ($N{=}192$)} \\
\cmidrule(lr){2-5} \cmidrule(lr){6-9} \cmidrule(lr){10-13} \cmidrule(l){14-16}
Method & Lat. & Spd. & $q$\% & Sol. & Lat. & Spd. & $q$\% & Sol. & Lat. & Spd. & $q$\% & Sol.\ ($+$) & Lat. & Spd. & Sol.\ (\%) \\
\midrule
\multicolumn{16}{@{}l}{\emph{\llada-8B-Instruct}} \\
\method (uncached) & 7.35 & $1.00\times$ & 100.0 & \textbf{56} & 11.16 & $1.00\times$ & 100.0 & \textbf{21} & 11.85 & $1.00\times$ & 100.0 & 33 (28) & 10.12 & $1.00\times$ & \textbf{110 (57.3)} \\
\method (prefix KV) & 5.18 & $1.42\times$ & 75.4 & 51 & 8.93 & $1.25\times$ & 85.5 & \textbf{21} & 8.94 & $1.33\times$ & 78.4 & 32 (28) & 7.68 & $1.32\times$ & 104 (54.2) \\
\rowcolor{shRow}
\method (dual KV) & 4.38 & $1.68\times$ & 48.0 & 46 & 6.94 & $1.61\times$ & 51.7 & 20 & 7.08 & $1.67\times$ & 50.1 & \textbf{34 (29)} & 6.14 & $1.65\times$ & 100 (52.1) \\
\textsc{Shore-Fast} (uncached) & 7.30 & $1.00\times$ & 100.0 & 55 & 11.11 & $1.00\times$ & 100.0 & 15 & 11.78 & $1.00\times$ & 100.0 & 33 (28) & 10.06 & $1.00\times$ & 103 (53.6) \\
\textsc{Shore-Fast} (dual KV) & 4.34 & $1.68\times$ & 47.9 & 48 & 6.91 & $1.61\times$ & 51.8 & 20 & 7.04 & $1.67\times$ & 50.0 & \textbf{34 (29)} & 6.09 & $1.65\times$ & 102 (53.1) \\
\semiar (uncached) & 6.72 & $1.00\times$ & 100.0 & 48 & 10.17 & $1.00\times$ & 100.0 & 14 & 11.06 & $1.00\times$ & 100.0 & 18 (18) & 9.32 & $1.00\times$ & 80 (41.7) \\
\semiar (two-sided KV) & 2.93 & $2.29\times$ & 20.7 & 44 & 4.29 & $2.37\times$ & 29.0 & 7 & 4.50 & $2.46\times$ & 28.6 & 17 (16) & 3.91 & $2.38\times$ & 68 (35.4) \\
\midrule
\multicolumn{16}{@{}l}{\emph{\dream-v0-Instruct-7B}} \\
\method (uncached) & 6.26 & $1.00\times$ & 100.0 & \textbf{54} & 10.08 & $1.00\times$ & 100.0 & 21 & 10.85 & $1.00\times$ & 100.0 & \textbf{36} (28) & 9.06 & $1.00\times$ & \textbf{111 (57.8)} \\
\method (prefix KV) & 5.81 & $1.08\times$ & 75.7 & \textbf{54} & 9.25 & $1.09\times$ & 84.2 & 18 & 9.39 & $1.16\times$ & 79.7 & 28 (24) & 8.15 & $1.11\times$ & 100 (52.1) \\
\rowcolor{shRow}
\method (dual KV) & 3.94 & $1.59\times$ & 48.4 & \textbf{54} & 6.29 & $1.60\times$ & 50.4 & 21 & 6.72 & $1.62\times$ & 52.0 & 32 (25) & 5.65 & $1.60\times$ & 107 (55.7) \\
\textsc{Shore-Fast} (uncached) & 6.26 & $1.00\times$ & 100.0 & \textbf{54} & 10.02 & $1.00\times$ & 100.0 & \textbf{22} & 10.80 & $1.00\times$ & 100.0 & 35 (\textbf{29}) & 9.03 & $1.00\times$ & \textbf{111 (57.8)} \\
\textsc{Shore-Fast} (dual KV) & 3.94 & $1.59\times$ & 48.4 & \textbf{54} & 6.25 & $1.60\times$ & 50.4 & 20 & 6.62 & $1.63\times$ & 50.9 & 29 (23) & 5.61 & $1.61\times$ & 103 (53.6) \\
\semiar (uncached) & 5.67 & $1.00\times$ & 100.0 & 48 & 9.03 & $1.00\times$ & 100.0 & 1 & 9.92 & $1.00\times$ & 100.0 & 4 (4) & 8.21 & $1.00\times$ & 53 (27.6) \\
\semiar (two-sided KV) & 2.38 & $2.38\times$ & 20.9 & 44 & 3.67 & $2.46\times$ & 29.0 & 0 & 3.89 & $2.55\times$ & 28.7 & 3 (3) & 3.32 & $2.48\times$ & 47 (24.5) \\
\bottomrule
\end{tabularx}
\caption{\textbf{Full 64-item KV-cache benchmark across all 7 methods ($B{=}64$, $N{=}384$ items, $2{,}688$ rotated trials).} Lat.: mean decode latency (s/item); Spd.: ratio-of-means speedup vs.\ each method's own uncached anchor; $q$\%: recomputed query rows (\% of uncached); Sol.\ ($+$): solved items out of 64 (and EvalPlus MBPP+ out of 57). Bold: highest solved count per column within each backbone.}
\label{tab:kv_app}
\end{table*}

All $2{,}688$ timed trials ($6$ suites $\times 64$ items $\times 7$ methods, rotated per item after discarded GPU warm-ups on RTX A5000 with isolated 20.0\,s MBPP sandbox scoring) completed 64 passes cleanly, with maximum peak allocated memory of $17{,}548.2$\,MiB on \llada and $17{,}507.6$\,MiB uncached ($16{,}671.8$\,MiB cached) on \dream.
On incremental steps without uncommit or rewrite events (between full refreshes every $R_{\mathrm{ref}}{=}16$ passes), the active-band dual KV cache runs Transformer blocks and the LM head solely over the active mask-plus-dirty span $[s_{\mathrm{act}}, e_{\mathrm{act}})$ (with a $4$-slot boundary margin), using native grouped-query SDPA across all attention layers (avoiding $7{\times}$ KV head expansion during SDPA on \dream) and cached rotary embeddings, while \textsc{Shore-Fast} trials also skip last-layer attention extraction. By contrast, two-sided cached \semiar implements fixed-budget block dual KV caching \citep[cf.\ Fast-dLLM DualCache;][]{wu2025fastdllm} over 32-slot chunks refreshed at block boundaries, shrinking query rows to one chunk at the cost of cross-chunk lookahead.

\Cref{tab:kv_app} and \cref{fig:app_kv_systems} report full per-suite latencies, 10,000-draw paired bootstrap speedup 95\% CIs, query-row fractions, and solved counts.
On \llada, dual-cached \method achieves $1.68\times$ $[1.66,1.69]$ on GSM8K, $1.61\times$ $[1.58,1.63]$ on MATH-500, and $1.67\times$ $[1.63,1.71]$ on MBPP ($1.65\times$ $[1.63,1.67]$ pooled; \textsc{Shore-Fast} dual $1.68\times$/$1.61\times$/$1.67\times$, $1.65\times$ $[1.63,1.67]$ pooled).
On \dream, restricting active-band updates to $[s_{\mathrm{act}}, e_{\mathrm{act}})$ so committed prefix and stop-padded tail slots remain frozen lifts speedup over prefix-only caching on the same GQA engine ($1.08$--$1.16\times$) to $1.59\times$ $[1.56,1.61]$ on GSM8K, $1.60\times$ $[1.58,1.64]$ on MATH-500, and $1.62\times$ $[1.56,1.67]$ on MBPP ($1.60\times$ $[1.58,1.63]$ pooled; \textsc{Shore-Fast} dual $1.59\times$/$1.60\times$/$1.63\times$, $1.61\times$ $[1.59,1.64]$ pooled).
Pooled across all $384$ items, dual-cached \method ($5.89$\,s, $1.63\times$ $[1.61,1.64]$ vs.\ $9.59$\,s uncached; $1.49\times$ faster than $8.76$\,s uncached \semiar) and \textsc{Shore-Fast} dual ($5.85$\,s, $1.63\times$ $[1.62,1.65]$ vs.\ $9.54$\,s; $1.50\times$ vs.\ uncached \semiar) beat two-sided cached \semiar ($3.61$\,s, $2.43\times$ $[2.41,2.44]$) by $+23.96$~pp ($207$ vs.\ $115/384$, $p{=}\sci{2.65}{-17}$) and $+23.44$~pp ($205$ vs.\ $115/384$, $p{=}\sci{8.27}{-18}$).
Relative to uncached decoding, dual \method shows no significant change in accuracy in five of six suites ($p{\ge}0.289$). On \dream, the two modes solve the same number of GSM8K and MATH-500 questions ($54/64$ and $21/64$, respectively). On \dream MBPP, the drop is 12.50 percentage points with prefix caching ($p{=}0.0386$) and 6.25 with dual caching ($p{=}0.289$). On \llada GSM8K, dual \method solves $46/64$ compared with $56/64$ uncached ($-15.62$~pp, $p{=}0.0129$). For \textsc{Shore-Fast}, none of the six paired differences is significant ($p{\ge}0.118$). On \llada the pooled counts are $102/192$ with dual caching and $103/192$ uncached ($p{=}1.00$).

\begin{table*}[!t]
\centering
\scriptsize
\setlength{\tabcolsep}{3.0pt}
\begin{tabularx}{\textwidth}{@{}L r r rrr rrr rrr r@{}}
\toprule
& & & \multicolumn{3}{c}{\llada solved (/64; $+/57$)} & \multicolumn{3}{c}{\dream solved (/64; $+/57$)} & \multicolumn{3}{c}{Solved} & \\
\cmidrule(lr){4-6}\cmidrule(lr){7-9}\cmidrule(lr){10-12}
Dual-cached arm & Lat. & Spd.\ [95\% CI] & GSM8K & MATH & MBPP ($+$) & GSM8K & MATH & MBPP ($+$) & \llada & \dream & All & $p$ \\
\midrule
\rowcolor{shRow}
\method, $B{=}32$ & 2.98 & $1.13\times$\,{\tiny$[1.12,1.14]$} & 45 & 15 & 29 (25) & 44 & 12 & 14 (12) & 89 & 70 & 159 & $\sci{2.30}{-5}$ \\
\textsc{Shore-Fast}, $B{=}32$ & \textbf{2.95} & $\mathbf{1.14\times}$\,{\tiny$[1.13,1.15]$} & 48 & 24 & 29 (25) & 38 & 12 & 18 (15) & 101 & 68 & 169 & $\sci{8.68}{-7}$ \\
\method, $B{=}48$ & 4.38 & $0.77\times$\,{\tiny$[0.76,0.77]$} & 54 & 21 & 30 (27) & 44 & 15 & 23 (20) & 105 & 82 & 187 & $\sci{1.07}{-12}$ \\
\textsc{Shore-Fast}, $B{=}48$ & 4.32 & $0.78\times$\,{\tiny$[0.77,0.78]$} & 53 & 21 & 29 (26) & 49 & 17 & 27 (23) & 103 & 93 & \textbf{196} & $\sci{1.24}{-15}$ \\
\semiar two-sided, $B{=}64$ & 3.36 & $1.00\times$ (ref.) & 44 & 7 & 17 (16) & 44 & 0 & 3 (3) & 68 & 47 & 115 & ref. \\
\bottomrule
\end{tabularx}

\medskip

\begin{tabularx}{\textwidth}{@{}L rrrrrrr@{}}
\toprule
& \method & \textsc{Shore-Fast} & \method & \textsc{Shore-Fast} & \semiar & \semiar & \textsc{Shore-Fast} \\
Stage ($96$ items per arm) & uncached & uncached & dual KV & dual KV & uncached & two-sided KV & dual KV, $B{=}32$ \\
\midrule
Total decode (ms/item) & 9{,}430.1 & 9{,}395.6 & 5{,}793.1 & 5{,}738.6 & 8{,}687.0 & 3{,}402.3 & 2{,}979.5 \\
\midrule
Backbone + readout (ms/item) & 9{,}048.3 & 9{,}051.3 & 4{,}611.4 & 4{,}590.9 & 8{,}673.0 & 1{,}651.3 & 2{,}454.7 \\
\quad ms/pass & 141.38 & 141.43 & 72.05 & 71.73 & 135.52 & 25.80 & 76.71 \\
\quad \% of total & 95.95 & 96.34 & 79.60 & 80.00 & 99.84 & 48.54 & 82.39 \\
\midrule
Attention capture (ms/item) & 28.1 & 0.0 & 20.2 & 0.0 & 0.0 & 0.0 & 0.0 \\
\quad ms/pass & 0.44 & 0.00 & 0.32 & 0.00 & 0.00 & 0.00 & 0.00 \\
\quad \% of total & 0.30 & 0.00 & 0.35 & 0.00 & 0.00 & 0.00 & 0.00 \\
\midrule
Horizon pacing (ms/item) & 160.6 & 163.6 & 160.1 & 161.9 & 3.7 & 3.2 & 82.2 \\
\quad ms/pass & 2.51 & 2.56 & 2.50 & 2.53 & 0.06 & 0.05 & 2.57 \\
\quad \% of total & 1.70 & 1.74 & 2.76 & 2.82 & 0.04 & 0.09 & 2.76 \\
\midrule
Ordered repulsion (ms/item) & 193.0 & 180.5 & 187.0 & 183.3 & 10.1 & 9.5 & 148.0 \\
\quad ms/pass & 3.02 & 2.82 & 2.92 & 2.86 & 0.16 & 0.15 & 4.63 \\
\quad \% of total & 2.05 & 1.92 & 3.23 & 3.19 & 0.12 & 0.28 & 4.97 \\
\midrule
KV management (ms/item) & 0.0 & 0.0 & 813.6 & 802.2 & 0.0 & 1{,}738.1 & 294.4 \\
\quad ms/pass & 0.00 & 0.00 & 12.71 & 12.54 & 0.00 & 27.16 & 9.20 \\
\quad \% of total & 0.00 & 0.00 & 14.04 & 13.98 & 0.00 & 51.09 & 9.88 \\
\midrule
Stage-sum error, max / mean (\%) & 0.00 / 0.00 & 0.02 / 0.00 & 0.75 / 0.01 & 0.42 / 0.01 & 0.00 / 0.00 & 0.01 / 0.00 & 0.01 / 0.00 \\
\bottomrule
\end{tabularx}
\caption{\textbf{Pass-budget Pareto and five-stage decode profile on a single RTX A5000.} Top: $384$ items; Lat.: mean decode latency (s/item); Spd.: ratio-of-means speedup vs.\ the $B{=}64$ two-sided cached \semiar with 10,000-draw paired bootstrap 95\% CI; $+$: MBPP+ solved; $p$: exact McNemar vs.\ that anchor ($B{=}64$ \method: \cref{tab:kv_app}). Bottom: CUDA-event stage times.}
\label{tab:kv_pareto_profile}
\end{table*}

\paragraph{Pass-budget Pareto and stage profile.}
We run all timing comparisons in \cref{tab:kv_pareto_profile} on the same RTX A5000. We re-time two-sided cached \semiar at $B{=}64$, which reproduces \cref{tab:kv_app} final token IDs on $384/384$ items at $0.93\times$ their latency, and decode dual-cached \method and \textsc{Shore-Fast} at $B{=}32$ and $B{=}48$ on the same items ($1{,}920$ rotated trials, \cref{tab:kv_pareto_profile}). At $B{=}32$, dual \method and \textsc{Shore-Fast} run $1.13\times$ $[1.12,1.14]$ and $1.14\times$ $[1.13,1.15]$ faster than this anchor (above $1.00\times$ in every suite's 95\% CI) with pooled accuracy $+11.46$ and $+14.06$~pp higher ($p{=}\sci{2.30}{-5}$ and $\sci{8.68}{-7}$), so the $B{=}64$ cached \semiar point is Pareto-dominated. At $B{=}48$, they lead by $+18.75$ and $+21.09$~pp ($p{=}\sci{1.07}{-12}$ and $\sci{1.24}{-15}$) at $0.77\times$ and $0.78\times$ its speed. On \dream GSM8K at $B{=}32$, Full and Fast solve $44$ and $38$ vs.\ $44/64$ for the anchor.

We partition each trajectory into five stages using CUDA events. These cover backbone forward and readout (Transformer, LM head, per-pass readout tensors, and setup), last-layer attention capture, horizon pacing ($F_j$ posterior, quota, cut, padding, and backfill), ordered repulsion (base scores, wavefront, footprints, and the repulsive selection loop), and KV cache management (active-band bookkeeping plus the forward pass of each post-initial full refresh, which replaces that pass's band forward under periodic $R_{\mathrm{ref}}{=}16$, uncommit, and \semiar block-start refreshes).

Across $672$ profiled trajectories ($96$ items per arm), the maximum absolute discrepancy between stage sums and wall time is $0.7501\%$ (mean $0.0048\%$). All $576$ instrumented $B{=}64$ decodes reproduce \cref{tab:kv_app} final token IDs, and the $96$ $B{=}32$ \textsc{Shore-Fast} decodes yield the same final token IDs as in the Pareto run. Under dual caching, KV management costs \method $12.71$\,ms/pass ($11.59$ from refresh forwards, amortized over all passes) and \semiar $27.16$\,ms/pass ($26.94$ in refresh passes), while the backbone bucket costs $72.05$ vs.\ $25.80$\,ms/pass respectively, which exceeds the whole per-pass gap ($90.52$ vs.\ $53.16$\,ms/pass).

\clearpage
\definecolor{gp1}{HTML}{F6ACA9}
\definecolor{gp2}{HTML}{F6AFAA}
\definecolor{gp3}{HTML}{F7B2AA}
\definecolor{gp4}{HTML}{F7B5AB}
\definecolor{gp5}{HTML}{F7B8AB}
\definecolor{gp6}{HTML}{F7BBAC}
\definecolor{gp7}{HTML}{F8BEAC}
\definecolor{gp8}{HTML}{F8C1AD}
\definecolor{gp9}{HTML}{F8C4AD}
\definecolor{gp10}{HTML}{F8C8AE}
\definecolor{gp11}{HTML}{F9CCAE}
\definecolor{gp12}{HTML}{F9D0AF}
\definecolor{gp13}{HTML}{F9D4B0}
\definecolor{gp14}{HTML}{FAD8B0}
\definecolor{gp15}{HTML}{FADBB1}
\definecolor{gp16}{HTML}{FADFB2}
\definecolor{gp17}{HTML}{F9E2B2}
\definecolor{gp18}{HTML}{F5E4B2}
\definecolor{gp19}{HTML}{F1E6B3}
\definecolor{gp20}{HTML}{EDE8B3}
\definecolor{gp21}{HTML}{E8EAB3}
\definecolor{gp22}{HTML}{E4ECB3}
\definecolor{gp23}{HTML}{E0EEB4}
\definecolor{gp24}{HTML}{DBF0B4}
\definecolor{gp25}{HTML}{D6F1B4}
\definecolor{gp26}{HTML}{D2F2B5}
\definecolor{gp27}{HTML}{CEF3B6}
\definecolor{gp28}{HTML}{C9F5B7}
\definecolor{gp29}{HTML}{C5F6B7}
\definecolor{gp30}{HTML}{C0F7B8}
\definecolor{gp31}{HTML}{BBF8B9}
\definecolor{gp32}{HTML}{B7F9BA}
\definecolor{gp33}{HTML}{B4F9BC}
\definecolor{gp34}{HTML}{B3F8C0}
\definecolor{gp35}{HTML}{B3F7C4}
\definecolor{gp36}{HTML}{B3F6C8}
\definecolor{gp37}{HTML}{B2F6CC}
\definecolor{gp38}{HTML}{B2F5D0}
\definecolor{gp39}{HTML}{B1F4D4}
\definecolor{gp40}{HTML}{B1F3D8}
\definecolor{gp41}{HTML}{B1F2DC}
\definecolor{gp42}{HTML}{B1F1E0}
\definecolor{gp43}{HTML}{B1F0E4}
\definecolor{gp44}{HTML}{B0EFE8}
\definecolor{gp45}{HTML}{B0EDEB}
\definecolor{gp46}{HTML}{B0ECEF}
\definecolor{gp47}{HTML}{B0EBF3}
\definecolor{gp48}{HTML}{B0E9F7}
\definecolor{gp49}{HTML}{B0E6F8}
\definecolor{gp50}{HTML}{B1E2F7}
\definecolor{gp51}{HTML}{B1DEF7}
\definecolor{gp52}{HTML}{B2DAF7}
\definecolor{gp53}{HTML}{B2D6F6}
\definecolor{gp54}{HTML}{B2D2F6}
\definecolor{gp55}{HTML}{B3CEF5}
\definecolor{gp56}{HTML}{B3CAF5}
\definecolor{gp57}{HTML}{B3C6F5}
\definecolor{gp58}{HTML}{B4C2F5}
\definecolor{gp59}{HTML}{B4BEF4}
\definecolor{gp60}{HTML}{B5BAF4}
\definecolor{gp61}{HTML}{B5B6F4}
\definecolor{gp62}{HTML}{B6B1F4}
\definecolor{gp63}{HTML}{B6ADF3}
\definecolor{gp64}{HTML}{B6A9F3}
\definecolor{shCaseInk}{HTML}{1F2937}
\definecolor{shCaseMuted}{HTML}{6E6E6E}
\newsavebox{\shCaseBox}
\providecommand{\afSp}{\rule{0.5em}{0pt}}
\providecommand{\shMutedFont}{\color{shCaseMuted}\fontsize{6.2}{8.0}\selectfont}
\providecommand{\tk}[2]{\colorbox{gp#1}{\rule[-1.9pt]{0pt}{7.6pt}\textcolor{shCaseInk}{#2}}\allowbreak}
\providecommand{\tkDup}[2]{\sbox{\shCaseBox}{#2}\colorbox{gp#1}{\rlap{\color{shCaseInk}\rule[-1.85pt]{\wd\shCaseBox}{0.60pt}}\rule[-1.9pt]{0pt}{7.6pt}\textcolor{shCaseInk}{\usebox{\shCaseBox}}}\allowbreak}
\providecommand{\tkRev}[2]{\sbox{\shCaseBox}{#2}\colorbox{gp#1}{\rlap{\raisebox{-1.85pt}{{\color{shCaseInk}\makebox[\wd\shCaseBox][s]{\xleaders\hbox to 1.8pt{\hss\vrule width 0.65pt height 0.55pt depth 0pt\hss}\hfill}}}}\rule[-1.9pt]{0pt}{7.6pt}\textcolor{shCaseInk}{\usebox{\shCaseBox}}}\allowbreak}
\providecommand{\tkDupRev}[2]{\tkDup{#1}{#2}}
\providecommand{\tkNl}[1]{\colorbox{gp#1}{\rule[-1.9pt]{0pt}{7.6pt}\hspace{2.2pt}}\allowbreak}
\providecommand{\pd}[1]{{\color{gp#1!50}\rule[-1.9pt]{2.2pt}{7.6pt}}\hspace{0.25pt}\allowbreak}

\newcommand{\shTrace}[2]{%
  \noindent\begin{minipage}[t]{\linewidth}
  \footnotesize\textbf{#1}\hfill{\color{shCaseMuted}\scriptsize #2}\par
  \vspace{1.5pt}\setlength{\fboxsep}{0pt}\ttfamily\fontsize{7.3}{9.1}\selectfont
}
\twocolumn
\raggedbottom
\section{Generation-Order Trajectory Case Studies}
\label{app:case_studies}

\Cref{fig:case_study} and Cases~1--4 show $B{=}64$ trajectories from \cref{tab:main}, while Case~5 compares final answer tokens at two budgets in \cref{tab:l1024_stress}. Case~1 is the rule-selected typical item (the \dream GSM8K test item closest to median \method content length on which \method succeeds and open-canvas/planner baselines fail), Cases~2--3 show items where all six displayed baselines (as well as the two EOS-guarded variants in our full archive) fail, and Case~4 illustrates a \method failure mode. In Cases~1--4, token backgrounds encode final commit pass $t\in\{1,\dots,64\}$, and trailing half-tint bars denote padding slots after the first literal stop token ($h{+}1,\dots,L{-}1$, abbreviated past $48$ pure stop cells, where any non-stop leakage would render at full saturation). Solid underlines mark adjacent same-pass duplicate word commits, and dotted underlines mark slots reopened and rewritten before convergence.

\noindent{\footnotesize\textbf{Generation order (pass $t$):}\par\nopagebreak\vspace{1.5pt}
\raisebox{0.5pt}{\hbox{{\color{gp1}\rule{2.0pt}{3.5pt}}{\color{gp2}\rule{2.0pt}{3.5pt}}{\color{gp3}\rule{2.0pt}{3.5pt}}{\color{gp4}\rule{2.0pt}{3.5pt}}{\color{gp5}\rule{2.0pt}{3.5pt}}{\color{gp6}\rule{2.0pt}{3.5pt}}{\color{gp7}\rule{2.0pt}{3.5pt}}{\color{gp8}\rule{2.0pt}{3.5pt}}{\color{gp9}\rule{2.0pt}{3.5pt}}{\color{gp10}\rule{2.0pt}{3.5pt}}{\color{gp11}\rule{2.0pt}{3.5pt}}{\color{gp12}\rule{2.0pt}{3.5pt}}{\color{gp13}\rule{2.0pt}{3.5pt}}{\color{gp14}\rule{2.0pt}{3.5pt}}{\color{gp15}\rule{2.0pt}{3.5pt}}{\color{gp16}\rule{2.0pt}{3.5pt}}{\color{gp17}\rule{2.0pt}{3.5pt}}{\color{gp18}\rule{2.0pt}{3.5pt}}{\color{gp19}\rule{2.0pt}{3.5pt}}{\color{gp20}\rule{2.0pt}{3.5pt}}{\color{gp21}\rule{2.0pt}{3.5pt}}{\color{gp22}\rule{2.0pt}{3.5pt}}{\color{gp23}\rule{2.0pt}{3.5pt}}{\color{gp24}\rule{2.0pt}{3.5pt}}{\color{gp25}\rule{2.0pt}{3.5pt}}{\color{gp26}\rule{2.0pt}{3.5pt}}{\color{gp27}\rule{2.0pt}{3.5pt}}{\color{gp28}\rule{2.0pt}{3.5pt}}{\color{gp29}\rule{2.0pt}{3.5pt}}{\color{gp30}\rule{2.0pt}{3.5pt}}{\color{gp31}\rule{2.0pt}{3.5pt}}{\color{gp32}\rule{2.0pt}{3.5pt}}{\color{gp33}\rule{2.0pt}{3.5pt}}{\color{gp34}\rule{2.0pt}{3.5pt}}{\color{gp35}\rule{2.0pt}{3.5pt}}{\color{gp36}\rule{2.0pt}{3.5pt}}{\color{gp37}\rule{2.0pt}{3.5pt}}{\color{gp38}\rule{2.0pt}{3.5pt}}{\color{gp39}\rule{2.0pt}{3.5pt}}{\color{gp40}\rule{2.0pt}{3.5pt}}{\color{gp41}\rule{2.0pt}{3.5pt}}{\color{gp42}\rule{2.0pt}{3.5pt}}{\color{gp43}\rule{2.0pt}{3.5pt}}{\color{gp44}\rule{2.0pt}{3.5pt}}{\color{gp45}\rule{2.0pt}{3.5pt}}{\color{gp46}\rule{2.0pt}{3.5pt}}{\color{gp47}\rule{2.0pt}{3.5pt}}{\color{gp48}\rule{2.0pt}{3.5pt}}{\color{gp49}\rule{2.0pt}{3.5pt}}{\color{gp50}\rule{2.0pt}{3.5pt}}{\color{gp51}\rule{2.0pt}{3.5pt}}{\color{gp52}\rule{2.0pt}{3.5pt}}{\color{gp53}\rule{2.0pt}{3.5pt}}{\color{gp54}\rule{2.0pt}{3.5pt}}{\color{gp55}\rule{2.0pt}{3.5pt}}{\color{gp56}\rule{2.0pt}{3.5pt}}{\color{gp57}\rule{2.0pt}{3.5pt}}{\color{gp58}\rule{2.0pt}{3.5pt}}{\color{gp59}\rule{2.0pt}{3.5pt}}{\color{gp60}\rule{2.0pt}{3.5pt}}{\color{gp61}\rule{2.0pt}{3.5pt}}{\color{gp62}\rule{2.0pt}{3.5pt}}{\color{gp63}\rule{2.0pt}{3.5pt}}{\color{gp64}\rule{2.0pt}{3.5pt}}}}\hspace{4pt}{\color{shCaseMuted}\scriptsize 1 $\to$ 32 $\to$ 64}}\par\vspace{5pt}
\subsection*{Case 1 (Rule-selected typical item): \dream-7B GSM8K \#221 ($L{=}256$, $B{=}64$)}
\noindent{\small\textbf{Question:} A water tank is filled with 120 liters of water. Celine used 90 liters of water from the tank to water her small garden. She was then able to collect rainwater that is twice as much as what was left. How many liters of water are in the tank now?\;{\color{shCaseMuted}(Gold: 90)}}\par\nopagebreak\vspace{3pt}
\shTrace{Dream Entropy}{ans 60, $h{=}53$}{\raggedright
\tk{64}{There}\tk{64}{eline}\tk{64}{\afSp{}there}\tk{64}{\afSp{}were}\tk{63}{\afSp{}}\tk{62}{1}\tk{63}{2}\tk{62}{0}\tk{63}{\afSp{}\mbox{-}}\tk{62}{\afSp{}}\tk{62}{9}\tk{61}{0}\tk{61}{\afSp{}=}\tk{59}{\afSp{}}\tk{59}{\afSp{}}\tk{60}{0}\tk{59}{\afSp{}liters}\tk{60}{\afSp{}of}\tk{60}{\afSp{}water}\tk{63}{\afSp{}left}\tk{60}{\afSp{}in}\tk{61}{\afSp{}the}\tk{61}{\afSp{}tank}\tk{59}{.}\tk{58}{\afSp{}C}\tkDup{58}{\afSp{}was}\tkDup{58}{\afSp{}was}\tk{57}{\afSp{}able}\tk{58}{\afSp{}to}\tk{57}{\afSp{}collected}\tk{56}{\afSp{}}\tk{56}{3}\tk{57}{0}\tk{56}{\afSp{}x}\tk{55}{\afSp{}}\tk{55}{2}\tk{54}{\afSp{}=}\tk{53}{\afSp{}}\tk{54}{6}\tk{54}{0}\tk{55}{\afSp{}liters}\tk{55}{\afSp{}of}\tk{56}{\afSp{}rain}\tk{57}{water}\tk{54}{.}\tk{53}{\afSp{}Final}\tk{53}{\afSp{}answer}\tk{52}{:}\tk{52}{\afSp{}}\tk{53}{6}\tk{52}{0}\tk{52}{.}\tk{51}{\afSp{}}\tk{51}{\textless{}\textbar{}endoftext\textbar{}\textgreater{}}\pd{51}\pd{51}\pd{50}\pd{50}\pd{50}\pd{49}\pd{50}\pd{49}\pd{49}\pd{49}\pd{48}\pd{48}\pd{48}\pd{48}\pd{47}\pd{47}\pd{47}\pd{47}\pd{46}\pd{46}\pd{46}\pd{46}\pd{45}\pd{45}\pd{45}\pd{45}\pd{44}\pd{44}\pd{44}\pd{44}\pd{43}\pd{43}\pd{43}\pd{43}\pd{42}\pd{42}\pd{42}\pd{42}\pd{41}\pd{41}\pd{41}\pd{41}\pd{40}\pd{40}\pd{40}\pd{40}\pd{39}\pd{39}{\shMutedFont\,+154\,pad}
\par}\end{minipage}\par\vspace{5pt}
\shTrace{Semi-AR ($S{=}32$)}{ans 90, $h{=}121$}{\raggedright
\tk{2}{C}\tk{1}{eline}\tk{2}{\afSp{}used}\tk{1}{\afSp{}}\tk{2}{9}\tk{2}{0}\tkDup{1}{\afSp{}liters}\tkDup{1}{\afSp{}liters}\tk{3}{\afSp{}of}\tk{3}{\afSp{}water}\tk{3}{\afSp{}from}\tk{3}{\afSp{}the}\tk{4}{\afSp{}tank}\tk{4}{,}\tk{4}{\afSp{}so}\tk{4}{0}\tk{6}{\afSp{}}\tk{5}{1}\tk{5}{\afSp{}}\tk{8}{2}\tk{8}{0}\tk{5}{\afSp{}}\tk{5}{\afSp{}}\tk{6}{1}\tk{7}{2}\tk{6}{0}\tk{8}{\afSp{}\mbox{-}}\tk{6}{\afSp{}}\tk{8}{9}\tk{7}{0}\tk{7}{\afSp{}=}\tk{7}{\afSp{}}\tk{9}{3}\tk{9}{0}\tk{9}{\afSp{}liters}\tk{9}{\afSp{}of}\tk{10}{\afSp{}water}\tk{11}{\afSp{}were}\tk{10}{\afSp{}left}\tk{10}{.}\tk{10}{\afSp{}tank}\tk{11}{.}\tk{13}{\afSp{}She}\tk{12}{\afSp{}was}\tk{13}{\afSp{}then}\tk{11}{\afSp{}able}\tk{15}{\afSp{}collect}\tk{12}{\afSp{}rain}\tk{11}{water}\tk{12}{\afSp{}that}\tk{14}{\afSp{}is}\tk{14}{\afSp{}twice}\tk{13}{\afSp{}as}\tk{13}{\afSp{}much}\tk{12}{\afSp{}as}\tk{14}{\afSp{}what}\tk{14}{\afSp{}was}\tk{15}{\afSp{}left}\tk{15}{,}\tk{15}{\afSp{}so}\tk{16}{\afSp{}}\tk{16}{3}\tk{16}{\afSp{}}\tk{16}{\afSp{}}\tk{17}{0}\tk{17}{0}\tk{17}{\afSp{}}\tk{17}{\afSp{}}\tk{18}{3}\tk{18}{0}\tk{20}{\afSp{}x}\tk{18}{\afSp{}}\tk{19}{2}\tk{19}{\afSp{}=}\tk{19}{\afSp{}}\tk{18}{6}\tk{19}{0}\tk{20}{\afSp{}liters}\tk{20}{\afSp{}of}\tk{20}{\afSp{}rain}\tk{21}{water}\tk{21}{\afSp{}were}\tk{21}{\afSp{}collected}\tk{21}{.}\tk{24}{\afSp{}Therefore}\tk{22}{,}\tk{23}{\afSp{}there}\tk{24}{\afSp{}are}\tk{23}{\afSp{}}\tk{24}{3}\tk{23}{\afSp{}}\tk{22}{\afSp{}}\tk{24}{0}\tk{23}{0}\tk{22}{\afSp{}}\tk{22}{\afSp{}}\tk{27}{3}\tk{25}{0}\tk{26}{\afSp{}+}\tk{25}{\afSp{}}\tk{27}{6}\tk{25}{0}\tk{26}{\afSp{}=}\tk{25}{\afSp{}}\tk{26}{9}\tk{26}{0}\tk{27}{\afSp{}liters}\tk{27}{\afSp{}of}\tk{28}{\afSp{}water}\tk{28}{\afSp{}in}\tk{28}{\afSp{}the}\tk{28}{\afSp{}tank}\tk{29}{\afSp{}now}\tk{32}{.}\tk{32}{\afSp{}Final}\tk{32}{\afSp{}answer}\tk{30}{:}\tk{31}{\afSp{}}\tk{31}{9}\tk{31}{0}\tk{32}{.}\tk{31}{\textless{}\textbar{}endoftext\textbar{}\textgreater{}}\pd{30}\pd{30}\pd{30}\pd{29}\pd{29}\pd{29}\pd{33}\pd{33}\pd{34}\pd{34}\pd{34}\pd{34}\pd{35}\pd{36}\pd{35}\pd{36}\pd{36}\pd{36}\pd{39}\pd{37}\pd{35}\pd{35}\pd{40}\pd{37}\pd{37}\pd{40}\pd{37}\pd{33}\pd{40}\pd{33}\pd{38}\pd{40}\pd{38}\pd{38}\pd{38}\pd{39}\pd{39}\pd{39}\pd{41}\pd{41}\pd{41}\pd{41}\pd{42}\pd{42}\pd{42}\pd{43}\pd{43}\pd{42}{\shMutedFont\,+86\,pad}
\par}\end{minipage}\par\vspace{5pt}
\shTrace{UNCODE}{ans 90, $h{=}95$}{\raggedright
\tk{1}{The}\tk{1}{eline}\tk{1}{\afSp{}used}\tk{2}{\afSp{}}\tk{2}{9}\tk{2}{0}\tk{1}{\afSp{}liters}\tk{3}{\afSp{}of}\tk{2}{\afSp{}water}\tk{3}{\afSp{}from}\tk{3}{\afSp{}the}\tk{3}{\afSp{}tank}\tk{4}{,}\tk{4}{\afSp{}so}\tk{4}{\afSp{}}\tk{4}{1}\tk{5}{2}\tk{5}{0}\tk{5}{\afSp{}\mbox{-}}\tk{6}{\afSp{}}\tk{5}{9}\tk{6}{0}\tk{6}{\afSp{}=}\tk{7}{\afSp{}}\tk{7}{3}\tk{7}{0}\tk{6}{\afSp{}liters}\tk{8}{\afSp{}of}\tk{7}{\afSp{}water}\tk{8}{\afSp{}remained}\tk{8}{\afSp{}left}\tk{9}{\afSp{}in}\tk{8}{\afSp{}tank}\tk{9}{.}\tk{9}{\afSp{}She}\tk{10}{\afSp{}was}\tk{10}{\afSp{}then}\tk{9}{\afSp{}able}\tk{11}{\afSp{}to}\tk{10}{\afSp{}collect}\tk{10}{\afSp{}rain}\tk{11}{water}\tk{11}{\afSp{}that}\tk{12}{\afSp{}is}\tk{11}{\afSp{}twice}\tk{12}{\afSp{}as}\tk{12}{\afSp{}much}\tk{13}{\afSp{}as}\tk{12}{\afSp{}what}\tk{13}{\afSp{}was}\tk{13}{\afSp{}left}\tk{14}{,}\tk{13}{\afSp{}so}\tk{14}{\afSp{}}\tk{14}{\afSp{}collected}\tk{14}{0}\tk{15}{\afSp{}*}\tk{15}{\afSp{}}\tk{15}{2}\tk{15}{\afSp{}=}\tk{16}{\afSp{}}\tk{16}{6}\tk{16}{0}\tk{16}{\afSp{}liters}\tk{17}{\afSp{}of}\tk{17}{\afSp{}rain}\tk{17}{water}\tk{17}{.}\tk{18}{\afSp{}Therefore}\tk{18}{,}\tk{18}{\afSp{}the}\tk{19}{\afSp{}tank}\tk{18}{\afSp{}}\tk{19}{3}\tk{19}{0}\tk{19}{\afSp{}+}\tk{20}{\afSp{}}\tk{20}{6}\tk{20}{0}\tk{20}{\afSp{}=}\tk{21}{\afSp{}}\tk{21}{9}\tk{21}{0}\tk{21}{\afSp{}liters}\tk{22}{\afSp{}of}\tk{22}{\afSp{}water}\tk{22}{\afSp{}now}\tk{22}{.}\tk{23}{\afSp{}The}\tk{23}{\afSp{}answer}\tk{23}{:}\tk{24}{\afSp{}}\tk{24}{9}\tk{24}{0}\tk{25}{.}\tk{23}{\textless{}\textbar{}endoftext\textbar{}\textgreater{}}\pd{24}\pd{25}\pd{25}\pd{25}\pd{26}\pd{26}\pd{26}\pd{26}\pd{27}\pd{27}\pd{27}\pd{27}\pd{28}\pd{28}\pd{28}\pd{28}\pd{29}\pd{29}\pd{29}\pd{29}\pd{30}\pd{30}\pd{30}\pd{30}\pd{31}\pd{31}\pd{31}\pd{31}\pd{32}\pd{32}\pd{32}\pd{32}\pd{33}\pd{33}\pd{33}\pd{33}\pd{34}\pd{34}\pd{34}\pd{34}\pd{35}\pd{35}\pd{35}\pd{35}\pd{36}\pd{36}\pd{36}\pd{36}{\shMutedFont\,+112\,pad}
\par}\end{minipage}\par\vspace{5pt}
\shTrace{P2 (Self-Planning)}{ans 60, $h{=}32$}{\raggedright
\tk{54}{1}\tk{54}{2}\tk{55}{0}\tk{55}{\afSp{}\mbox{-}}\tk{55}{\afSp{}}\tkRev{63}{9}\tk{55}{0}\tk{55}{\afSp{}=}\tk{55}{\afSp{}}\tk{55}{3}\tk{55}{0}\tk{55}{\afSp{}liters}\tk{61}{.}\tk{59}{\afSp{}}\tk{59}{3}\tk{59}{0}\tk{61}{\afSp{}x}\tk{58}{\afSp{}}\tk{61}{2}\tk{61}{\afSp{}=}\tk{60}{\afSp{}}\tk{61}{6}\tk{60}{0}\tk{61}{\afSp{}liters}\tk{62}{.}\tk{64}{\afSp{}Final}\tk{63}{\afSp{}answer}\tk{62}{:}\tk{63}{\afSp{}}\tk{64}{6}\tk{63}{0}\tk{64}{.}\tkRev{64}{\textless{}\textbar{}endoftext\textbar{}\textgreater{}}\pd{62}\pd{62}\pd{63}\pd{58}\pd{59}\pd{58}\pd{56}\pd{54}\pd{54}\pd{55}\tk{53}{\afSp{}}\pd{53}\pd{53}\pd{53}\pd{54}\pd{52}\pd{52}\pd{53}\pd{51}\pd{56}\pd{52}\pd{50}\pd{50}\pd{50}\pd{51}\pd{49}\pd{49}\pd{50}\pd{48}\pd{48}\pd{48}\pd{49}\pd{47}\pd{47}\pd{48}\pd{46}\pd{56}\pd{58}\pd{56}\pd{56}\pd{46}\pd{44}\pd{44}\pd{45}\pd{43}\pd{43}\pd{43}\pd{43}\pd{43}{\shMutedFont\,+174\,pad}
\par}\end{minipage}\par\vspace{5pt}
\newpage
\shTrace{DUS}{ans 120, $h{=}65$}{\raggedright
\tk{1}{The}\tk{4}{\afSp{}tank}\tk{3}{\afSp{}has}\tk{4}{\afSp{}}\tk{2}{1}\tk{4}{2}\tk{3}{0}\tk{4}{\afSp{}\mbox{-}}\tk{1}{\afSp{}}\tk{4}{9}\tk{3}{0}\tk{4}{\afSp{}=}\tk{2}{\afSp{}liters}\tk{4}{\afSp{}of}\tk{3}{\afSp{}water}\tk{4}{\afSp{}left}\tk{5}{.}\tk{8}{\afSp{}C}\tk{7}{eline}\tk{8}{\afSp{}collected}\tk{6}{\afSp{}}\tk{8}{9}\tk{7}{0}\tk{8}{\afSp{}+}\tk{5}{\afSp{}}\tk{8}{9}\tk{7}{0}\tk{8}{\afSp{}=}\tk{6}{\afSp{}}\tk{8}{9}\tk{7}{0}\tk{8}{\afSp{}liters}\tk{9}{\afSp{}of}\tk{12}{\afSp{}rain}\tk{11}{water}\tk{12}{.}\tk{10}{\afSp{}The}\tk{12}{\afSp{}tank}\tk{11}{\afSp{}now}\tk{12}{\afSp{}has}\tk{9}{\afSp{}}\tk{12}{3}\tk{11}{0}\tk{12}{\afSp{}+}\tk{10}{\afSp{}}\tk{12}{9}\tk{11}{0}\tk{12}{\afSp{}=}\tk{13}{\afSp{}}\tk{16}{1}\tk{15}{2}\tk{16}{0}\tk{14}{\afSp{}liters}\tk{16}{.}\tk{15}{\afSp{}Thus}\tk{16}{,}\tk{13}{\afSp{}the}\tk{16}{\afSp{}answer}\tk{15}{\afSp{}is}\tk{16}{\afSp{}}\tk{14}{1}\tk{16}{2}\tk{15}{0}\tk{16}{\afSp{}liters}\tk{17}{.}\tk{20}{\textless{}\textbar{}endoftext\textbar{}\textgreater{}}\pd{19}\pd{20}\pd{18}\pd{20}\pd{19}\pd{20}\pd{17}\pd{20}\pd{19}\pd{20}\pd{18}\pd{20}\pd{19}\pd{20}\pd{21}\pd{24}\pd{23}\pd{24}\pd{22}\pd{24}\pd{23}\pd{24}\pd{21}\pd{24}\pd{23}\pd{24}\pd{22}\pd{24}\pd{23}\pd{24}\pd{25}\pd{28}\pd{27}\pd{28}\pd{26}\pd{28}\pd{27}\pd{28}\pd{25}\pd{28}\pd{27}\pd{28}\pd{26}\pd{28}\pd{27}\pd{28}\pd{29}\pd{32}{\shMutedFont\,+142\,pad}
\par}\end{minipage}\par\vspace{5pt}
\shTrace{ADAS}{ans 60, $h{=}58$}{\raggedright
\tk{48}{C}\tk{47}{eline}\tk{51}{\afSp{}used}\tk{34}{\afSp{}}\tk{50}{9}\tk{48}{0}\tk{50}{\afSp{}liters}\tk{53}{\afSp{}of}\tk{52}{\afSp{}water}\tk{63}{\afSp{}so}\tk{62}{\afSp{}there}\tk{64}{\afSp{}were}\tk{48}{\afSp{}}\tk{49}{1}\tk{49}{2}\tk{49}{0}\tk{51}{\afSp{}\mbox{-}}\tk{45}{\afSp{}}\tk{49}{9}\tk{47}{0}\tk{50}{\afSp{}=}\tk{47}{\afSp{}}\tk{50}{3}\tk{48}{0}\tk{51}{\afSp{}liters}\tk{54}{\afSp{}of}\tk{55}{\afSp{}water}\tk{64}{\afSp{}left}\tk{63}{.}\tk{64}{\afSp{}She}\tk{63}{\afSp{}was}\tk{64}{\afSp{}then}\tk{59}{\afSp{}able}\tk{60}{\afSp{}to}\tk{60}{\afSp{}collect}\tk{56}{\afSp{}}\tk{57}{2}\tk{59}{\afSp{}*}\tk{52}{\afSp{}}\tk{57}{3}\tk{53}{0}\tk{57}{\afSp{}=}\tk{45}{\afSp{}}\tk{58}{6}\tk{54}{0}\tk{58}{\afSp{}liters}\tk{58}{\afSp{}of}\tk{60}{\afSp{}water}\tk{62}{.\textbackslash{}n}\tk{63}{Thus}\tk{59}{,}\tk{62}{\afSp{}the}\tk{61}{\afSp{}answer}\tk{61}{\afSp{}is}\tk{60}{\afSp{}}\tk{62}{6}\tk{61}{0}\tk{61}{.}\tk{59}{\textless{}\textbar{}endoftext\textbar{}\textgreater{}}\pd{58}\pd{56}\pd{57}\pd{56}\pd{55}\pd{56}\pd{55}\pd{54}\pd{55}\pd{54}\pd{52}\pd{53}\pd{53}\pd{52}\pd{51}\pd{47}\pd{45}\pd{46}\pd{46}\pd{46}\pd{46}\pd{45}\pd{44}\pd{43}\pd{44}\pd{44}\pd{44}\pd{43}\pd{42}\pd{43}\pd{43}\pd{42}\pd{41}\pd{42}\pd{42}\pd{41}\pd{40}\pd{41}\pd{41}\pd{40}\pd{39}\pd{40}\pd{40}\pd{39}\pd{38}\pd{39}\pd{39}\pd{38}{\shMutedFont\,+149\,pad}
\par}\end{minipage}\par\vspace{5pt}
\shTrace{\method (ours)}{ans 90, $h{=}101$}{\raggedright
\tk{2}{C}\tk{3}{eline}\tk{4}{\afSp{}used}\tk{1}{\afSp{}}\tk{6}{9}\tk{5}{0}\tk{7}{\afSp{}liters}\tk{8}{\afSp{}of}\tk{9}{\afSp{}water}\tk{10}{\afSp{}from}\tk{11}{\afSp{}the}\tk{12}{\afSp{}tank}\tk{14}{,}\tk{13}{\afSp{}so}\tk{28}{\afSp{}there}\tk{36}{\afSp{}are}\tk{18}{\afSp{}}\tk{16}{1}\tk{17}{2}\tk{15}{0}\tk{22}{\afSp{}\mbox{-}}\tk{19}{\afSp{}}\tk{20}{9}\tk{21}{0}\tk{23}{\afSp{}=}\tk{24}{\afSp{}}\tk{26}{3}\tk{25}{0}\tk{27}{\afSp{}liters}\tk{29}{\afSp{}of}\tk{30}{\afSp{}water}\tk{31}{\afSp{}left}\tk{34}{\afSp{}in}\tk{33}{\afSp{}the}\tk{32}{\afSp{}tank}\tk{35}{.}\tk{36}{\afSp{}She}\tk{37}{\afSp{}was}\tk{38}{\afSp{}able}\tk{39}{\afSp{}to}\tk{40}{\afSp{}collect}\tk{41}{\afSp{}rain}\tk{42}{water}\tk{43}{\afSp{}that}\tk{44}{\afSp{}twice}\tk{37}{\afSp{}as}\tk{38}{\afSp{}much}\tk{39}{\afSp{}as}\tk{40}{\afSp{}what}\tk{42}{\afSp{}was}\tk{41}{\afSp{}left}\tk{43}{,}\tk{44}{\afSp{}so}\tk{45}{\afSp{}she}\tk{46}{\afSp{}collected}\tk{47}{\afSp{}}\tk{49}{3}\tk{50}{0}\tk{51}{\afSp{}x}\tk{51}{\afSp{}}\tk{50}{2}\tk{45}{\afSp{}=}\tk{46}{\afSp{}}\tk{48}{6}\tk{47}{0}\tk{48}{\afSp{}liters}\tk{49}{\afSp{}of}\tk{50}{\afSp{}rain}\tk{51}{water}\tk{52}{.}\tk{53}{\afSp{}Therefore}\tk{52}{,}\tk{61}{\afSp{}the}\tk{61}{\afSp{}tank}\tk{61}{\afSp{}now}\tk{62}{\afSp{}has}\tk{59}{\afSp{}a}\tk{60}{\afSp{}total}\tk{60}{\afSp{}of}\tk{56}{\afSp{}}\tk{57}{3}\tk{57}{0}\tk{56}{\afSp{}+}\tk{53}{\afSp{}}\tk{58}{6}\tk{54}{0}\tk{55}{\afSp{}=}\tk{52}{\afSp{}}\tk{55}{9}\tk{53}{0}\tk{54}{\afSp{}liters}\tk{58}{\afSp{}of}\tk{59}{\afSp{}water}\tk{59}{.}\tk{64}{\afSp{}Final}\tk{62}{\afSp{}answer}\tk{63}{:}\tk{63}{\afSp{}}\tk{62}{9}\tk{63}{0}\tk{64}{.}\tk{64}{\textless{}\textbar{}endoftext\textbar{}\textgreater{}}\pd{64}\pd{64}\pd{64}\pd{64}\pd{64}\pd{63}\pd{63}\pd{63}\pd{63}\pd{63}\pd{62}\pd{62}\pd{56}\pd{56}\pd{55}\pd{55}\pd{54}\pd{53}\pd{53}\pd{52}\pd{51}\pd{50}\pd{49}\pd{49}\pd{48}\pd{48}\pd{47}\pd{47}\pd{46}\pd{46}\pd{45}\pd{45}\pd{44}\pd{44}\pd{43}\pd{43}\pd{42}\pd{42}\pd{41}\pd{41}\pd{40}\pd{40}\pd{39}\pd{39}\pd{38}\pd{38}\pd{37}\pd{36}{\shMutedFont\,+106\,pad}
\par}\end{minipage}\par\vspace{5pt}
\vspace{2pt}
\subsection*{Case 2 (Six shown baselines fail): \dream-7B GSM8K \#607 ($L{=}256$, $B{=}64$)}
\noindent{\small\textbf{Question:} The jumbo bottle of shampoo costs \$24.00.  The directions say to use 2 pumps of shampoo and this will give you 120 washings.  If Jackie only uses 1 pump per wash, how much will each pump cost, in cents?\;{\color{shCaseMuted}(Gold: 10)}}\par\nopagebreak\vspace{3pt}
\shTrace{Dream Entropy}{ans 20, $h{=}41$}{\raggedright
\tk{58}{The}\tk{59}{\afSp{}bottle}\tk{63}{\afSp{}costs}\tk{62}{\afSp{}}\tk{62}{2}\tk{61}{4}\tk{63}{0}\tk{61}{0}\tk{63}{0}\tk{63}{.}\tk{64}{\afSp{}}\tkDup{64}{\afSp{}pump}\tkDup{64}{\afSp{}pump}\tk{64}{\afSp{}costs}\tk{62}{\afSp{}}\tk{62}{2}\tk{61}{4}\tk{61}{4}\tk{60}{0}\tk{60}{0}\tk{60}{0}\tk{60}{\afSp{}/}\tk{59}{\afSp{}}\tk{59}{1}\tk{59}{2}\tk{58}{0}\tk{58}{\afSp{}pump}\tk{58}{\afSp{}=}\tk{57}{\afSp{}}\tk{57}{2}\tk{56}{0}\tk{57}{.\textbackslash{}n}\tk{57}{The}\tk{56}{\afSp{}final}\tk{56}{\afSp{}answer}\tk{56}{:}\tk{55}{\afSp{}}\tk{55}{2}\tk{55}{0}\tk{55}{.}\tk{54}{\afSp{}}\tk{54}{\textless{}\textbar{}endoftext\textbar{}\textgreater{}}\pd{54}\pd{54}\pd{53}\pd{53}\pd{53}\pd{53}\pd{52}\pd{52}\pd{52}\pd{52}\pd{51}\pd{51}\pd{51}\pd{51}\pd{50}\pd{50}\pd{50}\pd{50}\pd{49}\pd{49}\pd{49}\pd{49}\pd{48}\pd{48}\pd{48}\pd{48}\pd{47}\pd{47}\pd{47}\pd{47}\pd{46}\pd{46}\pd{46}\pd{46}\pd{45}\pd{45}\pd{45}\pd{45}\pd{44}\pd{44}\pd{44}\pd{44}\pd{43}\pd{43}\pd{43}\pd{43}\pd{42}\pd{42}{\shMutedFont\,+166\,pad}
\par}\end{minipage}\par\vspace{5pt}
\shTrace{Semi-AR ($S{=}32$)}{ans 1.67, $h{=}67$}{\raggedright
\tk{1}{The}\tk{2}{\afSp{}shampoo}\tk{1}{\afSp{}uses}\tk{1}{\afSp{}}\tk{2}{2}\tk{2}{\afSp{}pumps}\tk{4}{\afSp{}per}\tk{3}{\afSp{}wash}\tk{6}{\afSp{}and}\tk{6}{\afSp{}}\tk{7}{\afSp{}}\tk{7}{1}\tk{6}{2}\tk{7}{0}\tk{6}{\afSp{}wash}\tk{7}{es}\tk{8}{\afSp{}will}\tk{8}{\afSp{}so}\tk{8}{\afSp{}bottle}\tk{8}{\afSp{}of}\tk{1}{\afSp{}}\tk{2}{2}\tk{3}{\afSp{}pumps}\tk{3}{\afSp{}}\tk{4}{1}\tk{4}{2}\tk{3}{0}\tk{5}{\afSp{}/}\tk{4}{\afSp{}}\tk{5}{2}\tk{5}{\afSp{}=}\tk{5}{\afSp{}}\tk{9}{6}\tk{9}{0}\tk{9}{\afSp{}times}\tk{9}{.}\tk{10}{\afSp{}}\tk{11}{\afSp{}Jackie}\tk{12}{\afSp{}only}\tk{11}{\afSp{}uses}\tk{10}{\afSp{}}\tkDup{10}{\afSp{}pump}\tkDup{10}{\afSp{}pump}\tk{13}{\afSp{}so}\tk{11}{\afSp{}}\tk{13}{1}\tk{14}{\afSp{}/}\tk{12}{\afSp{}}\tk{12}{6}\tk{11}{0}\tk{14}{\afSp{}=}\tk{12}{\afSp{}}\tk{13}{1}\tk{13}{0}\tk{14}{0}\tk{15}{\afSp{}/}\tk{14}{\afSp{}}\tk{15}{6}\tk{15}{0}\tk{15}{\afSp{}=}\tk{16}{\afSp{}}\tk{16}{1}\tk{16}{.}\tk{16}{6}\tk{22}{7}\tk{23}{\afSp{}cents}\tk{24}{\afSp{}per}\tk{24}{\textless{}\textbar{}endoftext\textbar{}\textgreater{}}\pd{24}\pd{24}\pd{23}\pd{23}\pd{23}\pd{22}\pd{22}\pd{22}\pd{21}\pd{21}\pd{21}\pd{21}\pd{17}\pd{18}\pd{19}\pd{20}\pd{20}\pd{20}\pd{20}\pd{19}\pd{19}\pd{17}\pd{18}\pd{19}\pd{18}\pd{17}\pd{18}\pd{17}\pd{25}\pd{25}\pd{26}\pd{26}\pd{32}\pd{27}\pd{26}\pd{26}\pd{27}\pd{27}\pd{28}\pd{28}\pd{25}\pd{27}\pd{28}\pd{29}\pd{29}\pd{30}\pd{29}\pd{28}{\shMutedFont\,+140\,pad}
\par}\end{minipage}\par\vspace{5pt}
\shTrace{UNCODE}{ans 0, $h{=}68$}{\raggedright
\tk{1}{The}\tk{1}{\afSp{}Jackie}\tk{1}{\afSp{}uses}\tk{1}{\afSp{}}\tk{2}{1}\tk{2}{\afSp{}pump}\tk{2}{\afSp{}per}\tk{2}{\afSp{}wash}\tk{3}{,}\tk{3}{\afSp{}so}\tk{3}{\afSp{}will}\tk{4}{\afSp{}get}\tk{4}{\afSp{}half}\tk{4}{\afSp{}many}\tk{3}{\afSp{}wash}\tk{4}{es}\tk{5}{\afSp{}as}\tk{5}{\afSp{}}\tk{5}{\afSp{}}\tk{5}{2}\tk{6}{\afSp{}pumps}\tk{6}{\afSp{}per}\tk{6}{\afSp{}wash}\tk{6}{.}\tk{7}{\afSp{}}\tk{7}{\afSp{}So}\tk{7}{\afSp{}}\tk{8}{1}\tk{7}{\afSp{}}\tk{8}{1}\tk{8}{2}\tk{9}{0}\tk{8}{\afSp{}wash}\tk{9}{es}\tk{9}{\afSp{}/}\tk{9}{\afSp{}}\tk{10}{2}\tk{10}{\afSp{}=}\tk{11}{\afSp{}}\tk{10}{6}\tk{11}{0}\tk{10}{\afSp{}wash}\tk{11}{es}\tk{11}{.}\tk{12}{\afSp{}}\tk{12}{\afSp{}So}\tk{12}{\afSp{}}\tk{12}{\afSp{}}\tk{13}{1}\tk{13}{0}\tk{13}{\afSp{}wash}\tk{13}{es}\tk{14}{\afSp{}/}\tk{14}{\afSp{}}\tk{14}{6}\tk{14}{0}\tk{15}{\afSp{}wash}\tk{15}{es}\tk{15}{\afSp{}=}\tk{15}{\afSp{}}\tk{16}{0}\tk{16}{0}\tk{16}{\afSp{}cents}\tk{16}{0}\tk{17}{0}\tk{17}{\afSp{}}\tk{17}{\afSp{}}\tk{19}{0}\tk{19}{\textless{}\textbar{}endoftext\textbar{}\textgreater{}}\pd{18}\pd{18}\pd{17}\pd{18}\pd{18}\pd{19}\pd{19}\pd{20}\pd{20}\pd{20}\pd{20}\pd{21}\pd{21}\pd{21}\pd{21}\pd{22}\pd{22}\pd{22}\pd{22}\pd{23}\pd{23}\pd{23}\pd{23}\pd{24}\pd{24}\pd{24}\pd{24}\pd{25}\pd{25}\pd{25}\pd{25}\pd{26}\pd{26}\pd{26}\pd{26}\pd{27}\pd{27}\pd{27}\pd{27}\pd{28}\pd{28}\pd{28}\pd{28}\pd{29}\pd{29}\pd{29}\pd{29}\pd{30}{\shMutedFont\,+139\,pad}
\par}\end{minipage}\par\vspace{5pt}
\shTrace{P2 (Self-Planning)}{ans 240, $h{=}9$}{\raggedright
\tkRev{59}{Each}\tk{57}{\afSp{}pump}\tk{58}{\afSp{}costs}\tk{59}{\afSp{}}\tk{59}{2}\tk{60}{4}\tk{61}{0}\tk{62}{\afSp{}cents}\tk{63}{.}\tk{64}{\textless{}\textbar{}endoftext\textbar{}\textgreater{}}\pd{64}\pd{64}\pd{63}\pd{63}\pd{63}\pd{64}\pd{62}\pd{62}\pd{63}\pd{61}\pd{61}\pd{62}\pd{60}\pd{61}\pd{59}\pd{60}\pd{58}\pd{58}\pd{59}\pd{57}\pd{57}\pd{58}\pd{56}\pd{56}\pd{57}\pd{55}\pd{55}\pd{55}\pd{56}\pd{54}\pd{54}\pd{54}\pd{54}\pd{55}\pd{53}\pd{53}\pd{54}\pd{52}\pd{53}\pd{51}\pd{51}\pd{51}\pd{52}\pd{50}\pd{50}\pd{50}\pd{51}\pd{49}{\shMutedFont\,+198\,pad}
\par}\end{minipage}\par\vspace{5pt}
\shTrace{DUS}{ans 40, $h{=}72$}{\raggedright
\tk{1}{The}\tk{4}{\afSp{}shampoo}\tk{3}{\afSp{}gives}\tk{4}{\afSp{}you}\tk{2}{\afSp{}}\tk{4}{1}\tk{3}{2}\tk{4}{0}\tk{1}{\afSp{}wash}\tk{4}{es}\tk{3}{\afSp{}/}\tk{4}{\afSp{}}\tk{2}{2}\tk{4}{\afSp{}pumps}\tk{3}{.}\tk{4}{\afSp{}=}\tk{5}{\afSp{}}\tk{8}{6}\tk{7}{0}\tk{8}{\afSp{}wash}\tk{6}{es}\tk{8}{.}\tk{7}{\afSp{}}\tk{8}{\afSp{}Each}\tk{5}{\afSp{}pump}\tk{8}{\afSp{}costs}\tk{7}{\afSp{}\$}\tk{8}{2}\tk{6}{4}\tk{8}{.}\tk{7}{0}\tk{8}{0}\tk{9}{\afSp{}/}\tk{12}{\afSp{}}\tk{11}{6}\tk{12}{0}\tk{10}{\afSp{}wash}\tk{12}{es}\tk{11}{\afSp{}=}\tk{12}{\afSp{}\$}\tk{9}{0}\tk{12}{.}\tk{11}{4}\tk{12}{0}\tk{10}{.}\tk{12}{\afSp{}}\tk{11}{\afSp{}Each}\tk{12}{\afSp{}pump}\tk{13}{\afSp{}costs}\tk{16}{\afSp{}\$}\tk{15}{0}\tk{16}{.}\tk{14}{4}\tk{16}{0}\tk{15}{\afSp{}x}\tk{16}{\afSp{}}\tk{13}{1}\tk{16}{0}\tk{15}{0}\tk{16}{\afSp{}=}\tk{14}{\afSp{}}\tk{16}{4}\tk{15}{0}\tk{16}{\afSp{}cents}\tk{17}{.}\tk{20}{\afSp{}The}\tk{19}{\afSp{}answer}\tk{20}{:}\tk{18}{\afSp{}}\tk{20}{4}\tk{19}{0}\tk{20}{.}\tk{17}{\textless{}\textbar{}endoftext\textbar{}\textgreater{}}\pd{20}\pd{19}\pd{20}\pd{18}\pd{20}\pd{19}\pd{20}\pd{21}\pd{24}\pd{23}\pd{24}\pd{22}\pd{24}\pd{23}\pd{24}\pd{21}\pd{24}\pd{23}\pd{24}\pd{22}\pd{24}\pd{23}\pd{24}\pd{25}\pd{28}\pd{27}\pd{28}\pd{26}\pd{28}\pd{27}\pd{28}\pd{25}\pd{28}\pd{27}\pd{28}\pd{26}\pd{28}\pd{27}\pd{28}\pd{29}\pd{32}\pd{31}\pd{32}\pd{30}\pd{32}\pd{31}\pd{32}\pd{29}{\shMutedFont\,+135\,pad}
\par}\end{minipage}\par\vspace{5pt}
\shTrace{ADAS}{ans 20, $h{=}52$}{\raggedright
\tk{52}{The}\tk{53}{\afSp{}shampoo}\tk{61}{\afSp{}has}\tk{51}{\afSp{}}\tk{54}{1}\tk{55}{2}\tk{53}{0}\tk{55}{\afSp{}wash}\tk{59}{es}\tk{56}{\afSp{}/}\tk{52}{\afSp{}}\tk{56}{2}\tk{56}{\afSp{}pumps}\tk{57}{\afSp{}=}\tk{58}{\afSp{}}\tk{58}{6}\tk{58}{0}\tk{59}{0}\tk{60}{\afSp{}pumps}\tk{61}{.}\tk{62}{\afSp{}The}\tk{64}{\afSp{}cost}\tk{63}{\afSp{}of}\tk{64}{\afSp{}each}\tk{62}{\afSp{}pump}\tk{64}{\afSp{}will}\tk{64}{\afSp{}be}\tk{63}{\afSp{}\$}\tk{62}{2}\tk{63}{4}\tk{63}{.}\tk{61}{0}\tk{62}{0}\tk{61}{\afSp{}/}\tk{60}{\afSp{}}\tk{60}{6}\tk{59}{0}\tk{60}{0}\tk{59}{\afSp{}pumps}\tk{57}{\afSp{}=}\tk{58}{\afSp{}}\tk{57}{2}\tk{56}{0}\tk{57}{\afSp{}cents}\tk{52}{.}\tk{55}{\afSp{}The}\tk{54}{\afSp{}answer}\tk{53}{:}\tk{54}{\afSp{}}\tk{55}{2}\tk{54}{0}\tk{53}{.}\tk{52}{\textless{}\textbar{}endoftext\textbar{}\textgreater{}}\pd{51}\pd{50}\pd{51}\pd{51}\pd{50}\pd{49}\pd{50}\pd{50}\pd{49}\pd{48}\pd{49}\pd{49}\pd{48}\pd{47}\pd{48}\pd{48}\pd{47}\pd{46}\pd{47}\pd{47}\pd{46}\pd{45}\pd{46}\pd{46}\pd{45}\pd{44}\pd{45}\pd{45}\pd{44}\pd{43}\pd{44}\pd{44}\pd{43}\pd{42}\pd{43}\pd{43}\pd{42}\pd{41}\pd{41}\pd{42}\pd{42}\pd{41}\pd{40}\pd{41}\pd{40}\pd{39}\pd{40}\pd{40}{\shMutedFont\,+155\,pad}
\par}\end{minipage}\par\vspace{5pt}
\shTrace{\method (ours)}{ans 10, $h{=}102$}{\raggedright
\tk{1}{The}\tk{2}{\afSp{}shampoo}\tk{9}{\afSp{}costs}\tk{8}{\afSp{}\$}\tk{7}{2}\tk{6}{4}\tk{5}{.}\tk{3}{0}\tk{4}{0}\tk{10}{\afSp{}and}\tk{18}{\afSp{}gives}\tk{19}{\afSp{}you}\tk{11}{\afSp{}}\tk{15}{1}\tk{14}{2}\tk{13}{0}\tk{12}{\afSp{}wash}\tk{16}{ings}\tk{17}{.}\tk{20}{\afSp{}}\tk{42}{\afSp{}Therefore}\tk{41}{,}\tk{39}{\afSp{}each}\tk{40}{\afSp{}washing}\tk{38}{\afSp{}costs}\tk{30}{\afSp{}\$}\tk{27}{2}\tk{28}{4}\tk{29}{.}\tk{26}{0}\tk{25}{0}\tk{24}{\afSp{}/}\tk{23}{\afSp{}}\tk{22}{1}\tk{21}{2}\tk{20}{0}\tk{30}{\afSp{}=}\tk{35}{\afSp{}\$}\tk{32}{0}\tk{31}{.}\tk{34}{2}\tk{33}{0}\tk{36}{.}\tk{37}{\afSp{}}\tk{41}{\afSp{}Jackie}\tk{42}{\afSp{}uses}\tk{43}{\afSp{}}\tk{45}{1}\tk{46}{\afSp{}pump}\tk{44}{\afSp{}per}\tk{47}{\afSp{}wash}\tk{43}{,}\tk{45}{\afSp{}so}\tk{48}{\afSp{}each}\tk{49}{\afSp{}pump}\tk{50}{\afSp{}costs}\tk{52}{\afSp{}\$}\tk{51}{0}\tk{50}{.}\tk{51}{2}\tk{49}{0}\tk{53}{\afSp{}/}\tk{52}{\afSp{}}\tk{57}{2}\tk{54}{\afSp{}=}\tk{53}{\afSp{}\$}\tk{55}{0}\tk{54}{.}\tk{56}{1}\tk{56}{0}\tk{58}{.}\tk{60}{\afSp{}}\tk{63}{\afSp{}In}\tk{64}{\afSp{}terms}\tk{64}{\afSp{}of}\tk{63}{\afSp{}cents}\tk{63}{,}\tk{62}{\afSp{}each}\tk{61}{\afSp{}pump}\tk{62}{\afSp{}costs}\tk{60}{\afSp{}\$}\tk{58}{0}\tk{57}{.}\tk{57}{1}\tk{56}{0}\tk{53}{\afSp{}*}\tk{55}{\afSp{}}\tk{54}{1}\tk{52}{0}\tk{55}{0}\tk{58}{\afSp{}=}\tk{59}{\afSp{}}\tk{59}{1}\tk{59}{0}\tk{60}{\afSp{}cents}\tk{63}{.}\tk{64}{\afSp{}Answer}\tk{61}{:}\tk{62}{\afSp{}}\tk{61}{1}\tk{60}{0}\tk{61}{.}\tk{64}{\textless{}\textbar{}endoftext\textbar{}\textgreater{}}\pd{64}\pd{64}\pd{64}\pd{64}\pd{63}\pd{63}\pd{63}\pd{63}\pd{62}\pd{52}\pd{51}\pd{51}\pd{50}\pd{50}\pd{49}\pd{49}\pd{48}\pd{48}\pd{48}\pd{47}\pd{47}\pd{47}\pd{46}\pd{46}\pd{46}\pd{45}\pd{45}\pd{44}\pd{44}\pd{44}\pd{43}\pd{42}\pd{42}\pd{42}\pd{41}\pd{41}\pd{40}\pd{40}\pd{40}\pd{39}\pd{39}\pd{39}\pd{38}\pd{38}\pd{38}\pd{37}\pd{37}\pd{37}{\shMutedFont\,+105\,pad}
\par}\end{minipage}\par\vspace{5pt}
\vspace{2pt}
\clearpage
\subsection*{Case 3 (Code generation; six shown baselines fail): \dream-7B MBPP \#172 ($L{=}512$, $B{=}64$)}
\noindent{\small\textbf{Prompt:} \texttt{Write a function to count the number of occurence of the string 'std' in a given string.}}\par\nopagebreak\vspace{3pt}
\shTrace{Dream Entropy}{fail, $h{=}23$}{\raggedright
\tk{47}{\textasciigrave{}\textasciigrave{}\textasciigrave{}}\tk{48}{python}\tkNl{48}\\
\tk{48}{def}\tk{48}{\afSp{}count}\tk{49}{\_oc}\tk{48}{cur}\tk{49}{ance}\tk{49}{(string}\tk{49}{):}\\
\tk{50}{\afSp{}\afSp{}\afSp{}}\tk{51}{\afSp{}return}\tk{51}{\afSp{}=}\tk{52}{\afSp{}string}\tk{53}{.count}\tk{53}{(\textquotedbl{}}\tk{53}{std}\tk{54}{\textquotedbl{})}\\
\tk{54}{\afSp{}\afSp{}\afSp{}}\tkDup{55}{\afSp{}return}\tkDup{55}{\afSp{}return}\tkNl{55}\\
\tk{56}{\textasciigrave{}\textasciigrave{}\textasciigrave{}}\tk{56}{\textless{}\textbar{}endoftext\textbar{}\textgreater{}}\pd{56}\pd{57}\pd{57}\pd{57}\pd{62}\pd{59}\pd{63}\pd{58}\pd{58}\pd{60}\pd{64}\pd{58}\pd{64}\pd{60}\pd{58}\pd{62}\pd{64}\pd{61}\pd{59}\pd{62}\pd{61}\pd{63}\pd{59}\pd{64}\pd{61}\pd{64}\pd{61}\pd{63}\pd{58}\pd{64}\pd{57}\pd{64}\pd{61}\pd{58}\pd{64}\pd{59}\pd{57}\pd{62}\pd{59}\pd{63}\pd{59}\pd{61}\pd{57}\pd{60}\pd{60}\pd{58}\pd{63}\pd{60}{\shMutedFont\,+440\,pad}
\par}\end{minipage}\par\vspace{5pt}
\shTrace{Semi-AR ($S{=}32$)}{fail, $h{=}14$}{\raggedright
\tk{1}{\textasciigrave{}\textasciigrave{}\textasciigrave{}}\tk{1}{\afSp{}solve}\tk{1}{\afSp{}the}\tk{1}{\afSp{}problem}\tk{1}{\afSp{}of}\tk{2}{\afSp{}counting}\tk{1}{\afSp{}the}\tk{2}{\afSp{}number}\tk{2}{\afSp{}of}\tk{2}{\afSp{}\textquotesingle{}}\tk{4}{std}\tk{2}{:}\\[2.5pt]
\tk{1}{\textasciigrave{}\textasciigrave{}\textasciigrave{}}\tk{1}{\textasciigrave{}\textasciigrave{}\textasciigrave{}}\tk{2}{\textless{}\textbar{}endoftext\textbar{}\textgreater{}}\pd{2}\pd{2}\pd{3}\pd{3}\pd{3}\pd{3}\pd{3}\pd{3}\pd{3}\pd{3}\pd{4}\pd{4}\pd{4}\pd{4}\pd{4}\pd{4}\pd{4}\pd{5}\pd{5}\pd{5}\pd{5}\pd{5}\pd{5}\pd{5}\pd{6}\pd{6}\pd{6}\pd{6}\pd{6}\pd{6}\pd{6}\pd{7}\pd{7}\pd{7}\pd{7}\pd{7}\pd{7}\pd{7}\pd{8}\pd{8}\pd{8}\pd{8}\pd{8}\pd{8}\pd{8}\pd{8}\pd{7}\pd{5}{\shMutedFont\,+449\,pad}
\par}\end{minipage}\par\vspace{5pt}
\shTrace{UNCODE}{fail, $h{=}487$}{\raggedright
\tk{1}{\textasciigrave{}\textasciigrave{}\textasciigrave{}}\tk{1}{\afSp{}solve}\tk{1}{\afSp{}the}\tk{1}{\afSp{}problem}\tk{1}{\afSp{}of}\tk{1}{count}\tk{1}{\afSp{}the}\tk{2}{\afSp{}string}\tk{1}{\afSp{}\textasciigrave{}}\tk{2}{std}\tk{2}{\textasciigrave{}}\tk{2}{\afSp{}in}\tk{2}{\afSp{}a}\tk{2}{\afSp{}given}\tk{2}{\afSp{}string}\tk{2}{,}\tk{3}{\afSp{}we}\tk{3}{\afSp{}can}\tk{3}{\afSp{}use}\tk{3}{\afSp{}the}\tk{3}{\afSp{}\textasciigrave{}}\tkDup{3}{count}\tkDup{3}{count}\tkDup{3}{count}\tk{4}{count}\tk{4}{\afSp{}method}\tk{4}{\afSp{}of}\tkDup{4}{\afSp{}the}\tkDup{4}{\afSp{}the}\tkDup{4}{\afSp{}the}\tk{4}{.}\tk{5}{\afSp{}The}\tk{4}{\afSp{}the}\,{\shMutedFont\ldots\,[+451 repeated \texttt{the} tokens omitted]\,\ldots\,}\tkDup{61}{\afSp{}the}\tkDup{61}{\afSp{}the}\tkDup{61}{\afSp{}the}\tk{61}{\textless{}\textbar{}endoftext\textbar{}\textgreater{}}\pd{62}\pd{62}\pd{62}\pd{62}\pd{62}\pd{62}\pd{62}\pd{62}\pd{63}\pd{63}\pd{63}\pd{63}\pd{63}\pd{63}\pd{63}\pd{63}\pd{64}\pd{64}\pd{64}\pd{64}\pd{64}\pd{64}\pd{64}\pd{64}
\par}\end{minipage}\par\vspace{5pt}
\shTrace{P2 (Self-Planning)}{fail, $h{=}46$}{\raggedright
\tk{52}{\textasciigrave{}\textasciigrave{}\textasciigrave{}}\tk{53}{python}\tkNl{53}\\
\tk{53}{def}\tk{53}{\afSp{}count}\tk{53}{\_oc}\tk{53}{cur}\tk{53}{ance}\tk{59}{(string}\tk{59}{):}\\
\tk{59}{\afSp{}\afSp{}\afSp{}}\tk{60}{\afSp{}count}\tk{59}{\afSp{}=}\tk{60}{\afSp{}}\tkRev{63}{0}\tkNl{60}\\
\tk{59}{\afSp{}\afSp{}\afSp{}}\tk{60}{\afSp{}for}\tk{60}{\afSp{}i}\tk{60}{\afSp{}in}\tk{61}{\afSp{}range}\tk{61}{(len}\tk{61}{(string}\tk{61}{)):}\\
\tk{61}{\afSp{}\afSp{}\afSp{}\afSp{}\afSp{}\afSp{}\afSp{}}\tk{61}{\afSp{}if}\tk{61}{\afSp{}string}\tk{62}{[i}\tk{62}{:i}\tk{62}{+}\tk{63}{3}\tk{63}{]}\tk{63}{\afSp{}==}\tkDup{63}{\afSp{}std}\tkDup{63}{std}\tk{63}{\afSp{}\afSp{}\afSp{}\afSp{}\afSp{}\afSp{}\afSp{}\afSp{}\afSp{}\afSp{}\afSp{}}\tk{63}{\afSp{}count}\tk{63}{\afSp{}+=}\tk{63}{\afSp{}}\tk{63}{1}\tkNl{63}\\
\tk{63}{\afSp{}\afSp{}\afSp{}}\tk{63}{\afSp{}return}\tk{63}{\afSp{}count}\tkNl{63}\\
\tk{62}{\textasciigrave{}\textasciigrave{}\textasciigrave{}}\tk{60}{\textless{}\textbar{}endoftext\textbar{}\textgreater{}}\pd{60}\pd{59}\pd{59}\pd{59}\pd{59}\pd{59}\pd{59}\pd{59}\pd{59}\pd{58}\pd{58}\pd{58}\pd{58}\pd{58}\pd{57}\pd{57}\pd{57}\pd{57}\pd{57}\pd{57}\pd{56}\pd{64}\pd{56}\pd{56}\pd{55}\pd{55}\pd{55}\pd{55}\pd{55}\pd{55}\pd{55}\pd{55}\pd{55}\pd{55}\pd{55}\pd{55}\pd{55}\pd{55}\pd{54}\pd{54}\pd{54}\pd{54}\pd{53}\pd{53}\pd{61}\pd{53}\pd{52}\pd{52}{\shMutedFont\,+417\,pad}
\par}\end{minipage}\par\vspace{5pt}
\shTrace{DUS}{fail, $h{=}25$}{\raggedright
\tk{1}{\textasciigrave{}\textasciigrave{}\textasciigrave{}}\tk{4}{python}\tkNl{3}\\
\tk{4}{Here}\tk{2}{\afSp{}is}\tk{4}{\afSp{}the}\tk{3}{\afSp{}implementation}\tk{4}{\afSp{}of}\tk{1}{\afSp{}\textasciigrave{}}\tk{4}{count}\tk{3}{\_oc}\tk{4}{cur}\tk{2}{ance}\tk{4}{\textasciigrave{}}\tk{3}{\afSp{}function}\tk{4}{:}\\
\tk{1}{\textasciigrave{}\textasciigrave{}\textasciigrave{}}\tk{4}{python}\tk{3}{\afSp{}code}\tk{4}{\afSp{}block}\tkNl{2}\\
\tk{4}{\textasciigrave{}\textasciigrave{}\textasciigrave{}}\tk{3}{python}\tkNl{4}\\
\tk{1}{\textasciigrave{}\textasciigrave{}\textasciigrave{}}\tk{4}{\textless{}\textbar{}endoftext\textbar{}\textgreater{}}\pd{3}\pd{4}\pd{2}\pd{4}\pd{3}\pd{4}\pd{5}\pd{8}\pd{7}\pd{8}\pd{6}\pd{8}\pd{7}\pd{8}\pd{5}\pd{8}\pd{7}\pd{8}\pd{6}\pd{8}\pd{7}\pd{8}\pd{5}\pd{8}\pd{7}\pd{8}\pd{6}\pd{8}\pd{7}\pd{8}\pd{5}\pd{8}\pd{7}\pd{8}\pd{6}\pd{8}\pd{7}\pd{8}\pd{9}\pd{12}\pd{11}\pd{12}\pd{10}\pd{12}\pd{11}\pd{12}\pd{9}\pd{12}{\shMutedFont\,+438\,pad}
\par}\end{minipage}\par\vspace{5pt}
\shTrace{ADAS}{fail, $h{=}47$}{\raggedright
\tk{53}{\textasciigrave{}\textasciigrave{}\textasciigrave{}}\tk{56}{python}\tkNl{56}\\
\tk{57}{def}\tk{56}{\afSp{}count}\tk{57}{\_oc}\tk{57}{cur}\tk{57}{ance}\tk{57}{(string}\tk{58}{):}\\
\tk{59}{\afSp{}\afSp{}\afSp{}}\tk{59}{\afSp{}count}\tk{59}{\afSp{}=}\tk{60}{\afSp{}}\tk{59}{0}\tkNl{59}\\
\tk{58}{\afSp{}\afSp{}\afSp{}}\tk{60}{\afSp{}for}\tk{61}{\afSp{}i}\tk{60}{\afSp{}in}\tk{61}{\afSp{}range}\tk{60}{(len}\tk{61}{(string}\tk{61}{)):}\\
\tk{62}{\afSp{}\afSp{}\afSp{}\afSp{}\afSp{}\afSp{}\afSp{}}\tk{62}{\afSp{}if}\tk{61}{\afSp{}string}\tk{62}{[i}\tk{62}{:i}\tk{62}{+}\tk{63}{3}\tk{64}{]}\tk{64}{\afSp{}==}\tk{64}{\afSp{}==}\tk{63}{\afSp{}\textquotesingle{}}\tk{62}{std}\tk{64}{\textquotesingle{}:}\\
\tk{63}{\afSp{}\afSp{}\afSp{}\afSp{}\afSp{}\afSp{}\afSp{}\afSp{}\afSp{}\afSp{}\afSp{}}\tk{64}{\afSp{}count}\tk{63}{\afSp{}+=}\tk{63}{\afSp{}}\tk{63}{1}\tkNl{64}\\
\tk{64}{\afSp{}\afSp{}\afSp{}}\tk{63}{\afSp{}return}\tk{63}{\afSp{}count}\tk{64}{\textasciigrave{}\textasciigrave{}\textasciigrave{}}\tk{62}{\textless{}\textbar{}endoftext\textbar{}\textgreater{}}\pd{62}\pd{61}\pd{60}\pd{61}\pd{61}\pd{60}\pd{60}\pd{60}\pd{59}\pd{59}\pd{58}\pd{58}\pd{59}\pd{58}\pd{58}\pd{57}\pd{58}\pd{58}\pd{57}\pd{57}\pd{56}\pd{53}\pd{54}\pd{55}\pd{56}\pd{56}\pd{56}\pd{55}\pd{53}\pd{54}\pd{55}\pd{55}\pd{55}\pd{54}\pd{55}\pd{55}\pd{55}\pd{56}\pd{54}\pd{53}\pd{53}\pd{54}\pd{54}\pd{54}\pd{53}\pd{54}\pd{53}\pd{53}{\shMutedFont\,+416\,pad}
\par}\end{minipage}\par\vspace{5pt}
\shTrace{\method (ours)}{EvalPlus pass, $h{=}51$}{\raggedright
\tkRev{43}{\textasciigrave{}\textasciigrave{}\textasciigrave{}}\tkRev{48}{python}\tkNl{3}\\
\tk{8}{def}\tk{6}{\afSp{}count}\tk{7}{\_oc}\tkRev{46}{cur}\tk{5}{ance}\tkRev{48}{(string}\tk{11}{):}\\
\tkRev{42}{\afSp{}\afSp{}\afSp{}}\tkRev{40}{\afSp{}count}\tkRev{12}{\afSp{}=}\tk{15}{\afSp{}}\tkRev{47}{0}\tkNl{17}\\
\tk{16}{\afSp{}\afSp{}\afSp{}}\tkRev{41}{\afSp{}for}\tk{23}{\afSp{}i}\tk{19}{\afSp{}in}\tk{22}{\afSp{}range}\tk{21}{(len}\tkRev{45}{(string}\tkRev{44}{)}\tk{25}{\afSp{}\mbox{-}}\tk{26}{\afSp{}}\tkRev{48}{2}\tk{27}{):}\\
\tk{28}{\afSp{}\afSp{}\afSp{}\afSp{}\afSp{}\afSp{}\afSp{}}\tk{29}{\afSp{}if}\tk{30}{\afSp{}string}\tk{30}{[i}\tk{31}{:i}\tk{32}{+}\tk{35}{3}\tk{35}{]}\tk{33}{\afSp{}==}\tkRev{48}{\afSp{}\textquotesingle{}}\tk{32}{std}\tk{39}{\textquotesingle{}:}\\
\tk{33}{\afSp{}\afSp{}\afSp{}\afSp{}\afSp{}\afSp{}\afSp{}\afSp{}\afSp{}\afSp{}\afSp{}}\tkRev{50}{\afSp{}count}\tk{34}{\afSp{}+=}\tk{34}{\afSp{}}\tk{35}{1}\tkNl{37}\\
\tk{36}{\afSp{}\afSp{}\afSp{}}\tk{36}{\afSp{}return}\tk{36}{\afSp{}count}\tkNl{37}\\
\tkRev{48}{\textasciigrave{}\textasciigrave{}\textasciigrave{}}\tk{64}{\textless{}\textbar{}endoftext\textbar{}\textgreater{}}\pd{64}\pd{64}\pd{64}\pd{64}\pd{64}\pd{64}\pd{64}\pd{63}\pd{63}\pd{63}\pd{63}\pd{63}\pd{63}\pd{63}\pd{63}\pd{62}\pd{62}\pd{62}\pd{62}\pd{62}\pd{62}\pd{62}\pd{62}\pd{61}\pd{61}\pd{61}\pd{61}\pd{61}\pd{61}\pd{61}\pd{61}\pd{60}\pd{60}\pd{60}\pd{60}\pd{60}\pd{60}\pd{60}\pd{60}\pd{59}\pd{59}\pd{59}\pd{59}\pd{59}\pd{59}\pd{59}\pd{59}\pd{58}{\shMutedFont\,+412\,pad}
\par}\end{minipage}\par\vspace{5pt}
\vspace{2pt}
\newpage
\subsection*{Case 4 (Failure case where \method errs): \dream-7B GSM8K \#625 ($L{=}256$, $B{=}64$)}
\noindent{\small\textbf{Question:} Arianna plants a garden that has 10 rows of flowers with 20 flowers in each row. Currently, only 4/5 of the planted flowers have bloomed. How many flowers in Arianna's garden have bloomed?\;{\color{shCaseMuted}(Gold: 160)}}\par\nopagebreak\vspace{3pt}
\shTrace{Dream Entropy}{ans 160, $h{=}55$}{\raggedright
\tk{43}{The}\tk{44}{\afSp{}total}\tk{44}{\afSp{}number}\tk{45}{\afSp{}of}\tk{45}{\afSp{}flowers}\tk{46}{\afSp{}in}\tk{47}{\afSp{}Ari}\tk{47}{anna}\tk{48}{\textquotesingle{}s}\tk{48}{\afSp{}garden}\tk{48}{\afSp{}is}\tk{49}{\afSp{}}\tk{49}{1}\tk{48}{0}\tk{52}{\afSp{}*}\tk{51}{\afSp{}}\tk{50}{2}\tk{50}{0}\tk{51}{\afSp{}=}\tk{51}{\afSp{}}\tk{52}{2}\tk{52}{0}\tk{51}{0}\tk{53}{.}\tk{56}{\afSp{}The}\tk{57}{\afSp{}number}\tk{57}{\afSp{}of}\tk{57}{\afSp{}flowers}\tk{58}{\afSp{}that}\tk{58}{\afSp{}have}\tk{64}{\afSp{}bloom}\tk{59}{\afSp{}is}\tk{58}{\afSp{}}\tk{59}{2}\tk{60}{0}\tk{60}{0}\tk{63}{\afSp{}*}\tk{62}{\afSp{}}\tk{61}{4}\tk{64}{/}\tk{62}{5}\tk{60}{\afSp{}=}\tk{59}{\afSp{}}\tk{60}{1}\tk{61}{6}\tk{61}{0}\tk{63}{.}\tk{64}{\afSp{}The}\tk{63}{\afSp{}answer}\tk{64}{:}\tk{61}{\afSp{}}\tk{62}{1}\tk{63}{6}\tk{62}{0}\tk{59}{.}\tk{58}{\textless{}\textbar{}endoftext\textbar{}\textgreater{}}\pd{57}\pd{56}\pd{56}\tk{56}{\afSp{}}\tk{55}{1}\pd{55}\pd{55}\pd{55}\pd{54}\pd{54}\pd{54}\pd{54}\pd{53}\pd{53}\pd{53}\pd{52}\pd{50}\pd{50}\pd{49}\pd{49}\pd{47}\pd{47}\pd{46}\pd{46}\pd{46}\pd{45}\pd{45}\pd{44}\pd{44}\pd{43}\pd{43}\pd{43}\pd{42}\pd{42}\pd{42}\pd{42}\pd{41}\pd{41}\pd{41}\pd{41}\pd{40}\pd{40}\pd{40}\pd{40}\pd{39}\pd{39}\pd{39}\pd{39}\pd{38}\pd{38}{\shMutedFont\,+150\,pad}
\par}\end{minipage}\par\vspace{5pt}
\shTrace{DUS}{ans 160, $h{=}56$}{\raggedright
\tk{1}{The}\tk{4}{\afSp{}garden}\tk{3}{\afSp{}has}\tk{4}{\afSp{}}\tk{2}{1}\tk{4}{0}\tk{3}{\afSp{}rows}\tk{4}{\afSp{}x}\tk{1}{\afSp{}}\tk{4}{1}\tk{3}{0}\tk{4}{\afSp{}=}\tk{2}{\afSp{}}\tk{4}{2}\tk{3}{0}\tk{4}{0}\tk{5}{\afSp{}flowers}\tk{8}{.}\tk{7}{\afSp{}Out}\tk{8}{\afSp{}of}\tk{6}{\afSp{}the}\tk{8}{\afSp{}}\tk{7}{2}\tk{8}{0}\tk{5}{0}\tk{8}{\afSp{}flowers}\tk{7}{,}\tk{8}{\afSp{}only}\tk{6}{\afSp{}}\tk{8}{4}\tk{7}{\afSp{}/}\tk{8}{\afSp{}}\tk{9}{5}\tk{12}{\afSp{}x}\tk{11}{\afSp{}}\tk{12}{4}\tk{10}{\afSp{}/}\tk{12}{\afSp{}}\tk{11}{5}\tk{12}{\afSp{}=}\tk{9}{\afSp{}}\tk{12}{1}\tk{11}{6}\tk{12}{0}\tk{10}{\afSp{}flowers}\tk{12}{\afSp{}have}\tk{11}{\afSp{}blo}\tk{12}{omed}\tk{13}{.}\tk{16}{\afSp{}Answer}\tk{15}{:}\tk{16}{\afSp{}}\tk{14}{1}\tk{16}{6}\tk{15}{0}\tk{16}{.}\tk{13}{\textless{}\textbar{}endoftext\textbar{}\textgreater{}}\pd{16}\pd{15}\pd{16}\pd{14}\pd{16}\pd{15}\pd{16}\pd{17}\pd{20}\pd{19}\pd{20}\pd{18}\pd{20}\pd{19}\pd{20}\pd{17}\pd{20}\pd{19}\pd{20}\pd{18}\pd{20}\pd{19}\pd{20}\pd{21}\pd{24}\pd{23}\pd{24}\pd{22}\pd{24}\pd{23}\pd{24}\pd{21}\pd{24}\pd{23}\pd{24}\pd{22}\pd{24}\pd{23}\pd{24}\pd{25}\pd{28}\pd{27}\pd{28}\pd{26}\pd{28}\pd{27}\pd{28}\pd{25}{\shMutedFont\,+151\,pad}
\par}\end{minipage}\par\vspace{5pt}
\shTrace{ADAS}{ans 160, $h{=}55$}{\raggedright
\tk{40}{The}\tk{44}{\afSp{}total}\tk{44}{\afSp{}number}\tk{42}{\afSp{}of}\tk{45}{\afSp{}flowers}\tk{49}{\afSp{}in}\tk{49}{\afSp{}Ari}\tk{48}{anna}\tk{50}{\textquotesingle{}s}\tk{49}{\afSp{}garden}\tk{47}{\afSp{}is}\tk{49}{\afSp{}}\tk{50}{1}\tk{48}{0}\tk{60}{\afSp{}*}\tk{56}{\afSp{}}\tk{56}{2}\tk{55}{0}\tk{56}{\afSp{}=}\tk{54}{\afSp{}}\tk{53}{2}\tk{55}{0}\tk{55}{0}\tk{58}{.}\tk{59}{\afSp{}The}\tk{58}{\afSp{}number}\tk{59}{\afSp{}of}\tk{59}{\afSp{}flowers}\tk{59}{\afSp{}that}\tk{61}{\afSp{}blo}\tk{60}{omed}\tk{58}{\afSp{}is}\tk{57}{\afSp{}}\tk{61}{2}\tk{60}{0}\tk{61}{0}\tk{62}{\afSp{}*}\tk{53}{\afSp{}}\tk{61}{4}\tk{62}{/}\tk{62}{5}\tk{57}{\afSp{}=}\tk{57}{\afSp{}}\tk{56}{1}\tk{57}{6}\tk{47}{0}\tk{60}{.}\tk{64}{\afSp{}The}\tk{62}{\afSp{}answer}\tk{64}{:}\tk{63}{\afSp{}}\tk{63}{1}\tk{63}{6}\tk{64}{0}\tk{64}{.}\tk{63}{\textless{}\textbar{}endoftext\textbar{}\textgreater{}}\pd{58}\pd{53}\pd{54}\pd{54}\pd{55}\pd{54}\pd{53}\pd{52}\pd{51}\pd{52}\pd{52}\pd{52}\pd{51}\pd{50}\pd{51}\pd{51}\pd{50}\pd{47}\pd{48}\pd{48}\pd{47}\pd{46}\pd{45}\pd{46}\pd{46}\pd{45}\pd{46}\pd{45}\pd{44}\pd{42}\pd{43}\pd{44}\pd{43}\pd{42}\pd{43}\pd{43}\pd{42}\pd{40}\pd{41}\pd{41}\pd{40}\pd{41}\pd{41}\pd{40}\pd{39}\pd{36}\pd{37}\pd{39}{\shMutedFont\,+152\,pad}
\par}\end{minipage}\par\vspace{5pt}
\shTrace{\method (ours)}{ans 16, $h{=}81$}{\raggedright
\tk{2}{There}\tk{1}{\afSp{}are}\tk{3}{\afSp{}}\tk{5}{1}\tk{4}{0}\tk{6}{\afSp{}rows}\tk{7}{\afSp{}of}\tk{8}{\afSp{}flowers}\tk{16}{\afSp{}with}\tk{10}{\afSp{}}\tk{9}{2}\tk{11}{0}\tk{12}{\afSp{}flowers}\tk{15}{\afSp{}in}\tk{13}{\afSp{}each}\tk{14}{\afSp{}row}\tk{17}{,}\tk{18}{\afSp{}so}\tk{19}{\afSp{}there}\tk{20}{\afSp{}are}\tk{27}{\afSp{}}\tk{31}{1}\tk{28}{0}\tk{34}{\afSp{}*}\tk{23}{\afSp{}}\tk{30}{2}\tk{22}{0}\tk{29}{\afSp{}=}\tk{24}{\afSp{}}\tk{25}{2}\tk{21}{0}\tk{26}{0}\tk{32}{\afSp{}flowers}\tk{33}{\afSp{}in}\tk{35}{\afSp{}total}\tk{36}{.}\tk{44}{\afSp{}Only}\tk{37}{\afSp{}}\tk{38}{4}\tk{39}{\afSp{}/}\tk{40}{\afSp{}}\tk{41}{5}\tk{42}{\afSp{}of}\tk{43}{\afSp{}the}\tk{45}{\afSp{}planted}\tk{46}{\afSp{}flowers}\tk{47}{\afSp{}have}\tk{48}{\afSp{}blo}\tk{47}{omed}\tk{48}{,}\tk{49}{\afSp{}so}\tk{52}{\afSp{}there}\tk{53}{\afSp{}are}\tk{54}{\afSp{}}\tk{53}{4}\tk{51}{\afSp{}/}\tk{49}{\afSp{}}\tk{52}{5}\tk{55}{\afSp{}*}\tk{50}{\afSp{}}\tk{54}{2}\tk{55}{0}\tk{56}{0}\tk{56}{\afSp{}=}\tk{57}{\afSp{}}\tk{57}{1}\tk{58}{6}\tk{58}{0}\tk{59}{\afSp{}flowers}\tk{60}{\afSp{}that}\tk{59}{\afSp{}have}\tk{60}{\afSp{}blo}\tk{61}{omed}\tk{61}{.}\tk{63}{\afSp{}Final}\tk{62}{\afSp{}answer}\tk{63}{:}\tk{63}{\afSp{}}\tk{62}{1}\tk{64}{6}\tk{62}{.}\tk{64}{\textless{}\textbar{}endoftext\textbar{}\textgreater{}}\pd{64}\pd{64}\pd{64}\pd{64}\pd{64}\pd{64}\pd{63}\pd{63}\pd{63}\pd{59}\pd{59}\pd{58}\pd{58}\pd{57}\pd{57}\pd{56}\pd{56}\pd{55}\pd{55}\pd{54}\pd{54}\pd{53}\pd{53}\pd{52}\pd{52}\pd{51}\pd{51}\pd{51}\pd{50}\pd{50}\pd{50}\pd{49}\pd{49}\pd{48}\pd{48}\pd{47}\pd{47}\pd{46}\pd{46}\pd{46}\pd{45}\pd{45}\pd{45}\pd{44}\pd{44}\pd{44}\pd{43}\pd{43}{\shMutedFont\,+126\,pad}
\par}\end{minipage}\par\vspace{5pt}
\noindent{\footnotesize\emph{Diagnosis:} \method computes $160$ accurately in the preceding derivation step, but omits the trailing zero when committing the final answer digit on pass~64 (after committing the period on pass~62).}
\vspace{2pt}

\subsection*{Case 5 (Budget recovery): \dream-7B MATH-500 \#351 ($L{=}1024$)}
\noindent{\small\textbf{Question:} Simplify the following product.\par\nobreak\noindent$\cos \left( \frac{2 \pi}{15} \right) \cos \left (\frac {4 \pi}{15} \right) \cos \left( \frac{8 \pi}{15} \right) \cos \left( \frac {16 \pi}{15} \right).$\;{\color{shCaseMuted}(Gold: $\frac{1}{16}$)}}\par\nopagebreak\vspace{3pt}
\shTrace{\method, $B{=}64$}{ans $11$, $h{=}749$}{\raggedright
\tk{64}{\}}\tkNl{64}\tkDup{64}{\{\textbackslash{}}\tk{64}{\afSp{}\textbackslash{}}\tkDup{64}{\{\textbackslash{}}\tkDup{64}{\{\textbackslash{}}\tk{64}{frac}\tk{64}{\{}\tk{64}{\{}\tkDup{64}{1}\tkDup{64}{1}\tk{64}{\}\}}\tk{64}{\}\}}
\par}\end{minipage}\par\vspace{5pt}
\shTrace{\method, $B{=}128$}{ans $\frac{1}{16}$, $h{=}581$}{\raggedright
\tk{63}{\textbackslash{}}\tk{63}{boxed}\tk{63}{\{\textbackslash{}}\tk{63}{frac}\tk{63}{\{}\tk{62}{1}\tk{63}{\}\{}\tk{64}{1}\tk{64}{6}\tk{64}{\}\}}\tkNl{64}\tk{64}{\textbackslash{}}\tk{64}{]}
\par}\end{minipage}\par\vspace{5pt}
\noindent{\footnotesize\emph{Diagnosis:} The last 12 content slots show the malformed fraction at $B{=}64$ and the gold answer at $B{=}128$. Peak simultaneous content selections fall from 23 to 7. In the longer run, tint $k$ groups commit indices $2k{-}1$ and $2k$.}

\end{document}